\documentclass{striding}
\usepackage{microtype}
\usepackage{listings}
\usepackage{tabularx}

\definecolor{codebg}{HTML}{F6F8FB}
\definecolor{codebgalt}{HTML}{FFFFFF}
\definecolor{codeborder}{HTML}{C6D8E8}
\definecolor{codehdrbg}{HTML}{EDF3F8}
\definecolor{codekw}{HTML}{684E0F}
\definecolor{codefn}{HTML}{225773}
\definecolor{codestr}{HTML}{124E3F}
\definecolor{codecmt}{HTML}{5B6D7A}
\definecolor{codeobj}{HTML}{17212B}
\definecolor{codenum}{HTML}{8796A2}
\definecolor{pillbg}{HTML}{E3ECF5}
\definecolor{pillfg}{HTML}{17212B}
\definecolor{apiborder}{HTML}{80ACD5}
\definecolor{apihdrbg}{HTML}{E7F0F8}
\definecolor{apihdrfg}{HTML}{27486E}
\definecolor{apibadgebg}{HTML}{D4E5F4}
\definecolor{apibadgefg}{HTML}{27486E}
\definecolor{diffoldborder}{HTML}{C6D1D8}
\definecolor{diffoldhdrbg}{HTML}{F2F5F7}
\definecolor{diffoldhdrfg}{HTML}{33414D}
\definecolor{diffoldbg}{HTML}{E2E9EE}
\definecolor{diffoldfg}{HTML}{465865}
\definecolor{diffoldrow}{HTML}{F3F6F8}
\definecolor{diffoldbar}{HTML}{728794}
\definecolor{diffnewborder}{HTML}{A5C0CE}
\definecolor{diffnewhdrbg}{HTML}{EAF2F7}
\definecolor{diffnewhdrfg}{HTML}{16364A}
\definecolor{diffnewbg}{HTML}{CFE4DD}
\definecolor{diffnewfg}{HTML}{174C3E}
\definecolor{diffnewrow}{HTML}{EDF4FB}
\definecolor{diffnewcoderow}{HTML}{F4ECD8}
\definecolor{diffnewbar}{HTML}{9B782A}

\newcommand{\extbadge}[3]{\smash{\raisebox{0.4pt}{\tcbox[on line, boxsep=0pt, left=4.5pt, right=4.5pt, top=1.7pt, bottom=1.7pt, arc=2.5pt, boxrule=0pt, colback=#1, colupper=#2, fontupper=\sffamily\fontsize{6.5}{8}\selectfont\bfseries]{#3}}}}

\newcommand{\robocall}[1]{\textbf{robo.}\textcolor{codefn}{\textbf{#1}}}

\newcommand{\ckw}[1]{\textcolor{codekw}{\textbf{#1}}}
\newcommand{\cstr}[1]{\textcolor{codestr}{#1}}

\newcommand{\cind}{\hspace*{1.8em}}

\newcommand{\apirow}[1]{\par\noindent\hbox to \linewidth{\rule[-3.6pt]{0pt}{12.0pt}{\ttfamily\scriptsize\color{codeobj}#1}\hss}}
\newcommand{\cellrow}[3]{\par\noindent\hbox to \linewidth{\makebox[12pt][r]{\ttfamily\scriptsize\color{codenum}#1}\hspace{7pt}\rule[-3.8pt]{0pt}{12.6pt}{\ttfamily\footnotesize\color{codeobj}#2}\hfill{\ttfamily\scriptsize\color{codecmt}#3}}}
\newcommand{\coderow}[1]{\par\noindent\hbox to \linewidth{\hspace{12.4pt}\rule[-3.5pt]{0pt}{11.8pt}{\ttfamily\scriptsize\color{codeobj}#1}\hss}}
\newcommand{\coderowold}[1]{\par\noindent{\setlength{\fboxsep}{0pt}\colorbox{diffoldrow}{\hbox to \linewidth{{\color{diffoldbar}\vrule width 2.4pt}\makebox[10pt][c]{\ttfamily\scriptsize\bfseries\color{diffoldbar}-}\rule[-3.5pt]{0pt}{11.8pt}{\ttfamily\scriptsize\color{codeobj}#1}\hss}}}}
\newcommand{\coderownew}[1]{\par\noindent{\setlength{\fboxsep}{0pt}\colorbox{diffnewcoderow}{\hbox to \linewidth{{\color{diffnewbar}\vrule width 2.4pt}\makebox[10pt][c]{\ttfamily\scriptsize\bfseries\color{diffnewbar}+}\rule[-3.5pt]{0pt}{11.8pt}{\ttfamily\scriptsize\color{codeobj}#1}\hss}}}}

\tcbset{
  lentoraster/.style={
    raster columns=2,
    raster equal height=rows,
    raster column skip=3.2mm,
    raster before skip=5pt,
    raster after skip=5pt,
  },
  lentoapiblue/.style={
    enhanced,
    colback=codebg,
    colframe=apiborder,
    colbacktitle=apihdrbg,
    coltitle=apihdrfg,
    fonttitle=\sffamily\footnotesize\bfseries,
    boxrule=0.65pt,
    arc=1.6mm,
    top=4pt, bottom=4pt, left=6.5pt, right=6.5pt,
    toptitle=3.5pt, bottomtitle=3.5pt,
    titlerule=0.5pt,
    titlerule style={apiborder},
    before upper={\setlength{\parskip}{0pt}\offinterlineskip},
  },
  lentoapislate/.style={
    enhanced,
    colback=codebg,
    colframe=codeborder,
    colbacktitle=codehdrbg,
    coltitle=codeobj,
    fonttitle=\sffamily\footnotesize\bfseries,
    boxrule=0.65pt,
    arc=1.6mm,
    top=4pt, bottom=4pt, left=6.5pt, right=6.5pt,
    toptitle=3.5pt, bottomtitle=3.5pt,
    titlerule=0.5pt,
    titlerule style={codeborder},
    before upper={\setlength{\parskip}{0pt}\offinterlineskip},
  },
  lentocell/.style={
    enhanced,
    colback=codebg,
    colframe=codeborder,
    borderline west={2.6pt}{0pt}{paperaccent},
    colbacktitle=codehdrbg,
    coltitle=apihdrfg,
    fonttitle=\sffamily\footnotesize\bfseries,
    boxrule=0.65pt,
    arc=1.6mm,
    top=4pt, bottom=4pt, left=7pt, right=8pt,
    toptitle=3.5pt, bottomtitle=3.5pt,
    titlerule=0.5pt,
    titlerule style={codeborder},
    before skip=6pt, after skip=6pt,
    before upper={\setlength{\parskip}{0pt}\offinterlineskip},
  },
  lentodiffold/.style={
    enhanced,
    colback=codebgalt,
    colframe=diffoldborder,
    colbacktitle=diffoldhdrbg,
    coltitle=diffoldhdrfg,
    fonttitle=\sffamily\footnotesize\bfseries,
    boxrule=0.65pt,
    arc=1.6mm,
    top=3.5pt, bottom=3.5pt, left=0pt, right=0pt,
    toptitle=3.5pt, bottomtitle=3.5pt,
    lefttitle=6.5pt, righttitle=6.5pt,
    titlerule=0.5pt,
    titlerule style={diffoldborder},
    before upper={\setlength{\parskip}{0pt}\offinterlineskip},
  },
  lentodiffnew/.style={
    enhanced,
    colback=codebgalt,
    colframe=diffnewborder,
    colbacktitle=diffnewhdrbg,
    coltitle=diffnewhdrfg,
    fonttitle=\sffamily\footnotesize\bfseries,
    boxrule=0.65pt,
    arc=1.6mm,
    top=3.5pt, bottom=3.5pt, left=0pt, right=0pt,
    toptitle=3.5pt, bottomtitle=3.5pt,
    lefttitle=6.5pt, righttitle=6.5pt,
    titlerule=0.5pt,
    titlerule style={diffnewborder},
    before upper={\setlength{\parskip}{0pt}\offinterlineskip},
  },
}

\newtcolorbox{codebox}[2][]{%
  enhanced,
  colback=codebg,
  colframe=codeborder,
  borderline west={2.4pt}{0pt}{paperaccent},
  colbacktitle=codehdrbg,
  coltitle=apihdrfg,
  fonttitle=\sffamily\footnotesize\bfseries,
  title={#2},
  boxrule=0.65pt,
  arc=1.6mm,
  top=4pt, bottom=4pt, left=7pt, right=7pt,
  toptitle=3.5pt, bottomtitle=3.5pt,
  titlerule=0.5pt,
  titlerule style={codeborder},
  before skip=6pt, after skip=6pt,
  #1
}

\title{Lento 1.0: Unlocking Real-time Generalist Robot-Use Agents via Minimal-Complete Interfaces}
\author{%
  Yixian Zhang\textsuperscript{1,2,*},
  Yi Nie\textsuperscript{1,2,*},
  Zuojun Li\textsuperscript{1,2,*},
  Huanming Zhang\textsuperscript{1,*},
  Jing Wei\textsuperscript{1,*},
  Zhipeng Hu\textsuperscript{1,2},
  Wenbo Li\textsuperscript{1,2},
  Jiakai Zhou\textsuperscript{1},
  Ke Cheng\textsuperscript{1},
  Xu Fu\textsuperscript{3},
  Zhijun Chen\textsuperscript{3},
  Chunyang Zhu\textsuperscript{3},
  Xin Xu\textsuperscript{1},
  Jiaji Rao\textsuperscript{1,2},
  Xi Luo\textsuperscript{1},
  Lei Ke\textsuperscript{3},
  Wenhao Tang\textsuperscript{1,2},
  Qiuyi Gu\textsuperscript{1,2},
  Xu Chen\textsuperscript{3}, 
  Rui Ao\textsuperscript{3}, 
  Kangyu Li\textsuperscript{3}, 
  Minhang Huang\textsuperscript{2},
  Chao Chen\textsuperscript{2},
  Yuzhuo Miao\textsuperscript{1},
  Jialin Zhang\textsuperscript{3},
  Baodong Wu\textsuperscript{3},
  Quanlu Zhang\textsuperscript{3},
  Boxun Li\textsuperscript{3},
  Wenbo Ding\textsuperscript{1},
  Yu Wang\textsuperscript{1},
  Feng Gao\textsuperscript{2},
  Chao Yu\textsuperscript{1,\ensuremath{\dagger}}%
}

\affiliations{%
  \textsuperscript{1}Tsinghua University\quad
  \textsuperscript{2}Striding AI\quad
  \textsuperscript{3}Infinigence
}

\authornotes{%
  \textsuperscript{*}Equal contribution\quad
  \textsuperscript{\ensuremath{\dagger}}Corresponding author%
}
\headerlogo{%
  \raisebox{-0.50\height}{\includegraphics[height=8.4mm]{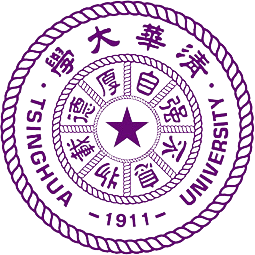}}%
  \hspace{3.2mm}{\color{black!22}\rule[-3.1mm]{0.55pt}{6.2mm}}\hspace{3.2mm}%
  \raisebox{-0.585\height}{\includegraphics[width=25.5mm,trim=449.1bp 75.8bp 0bp 99.2bp,clip]{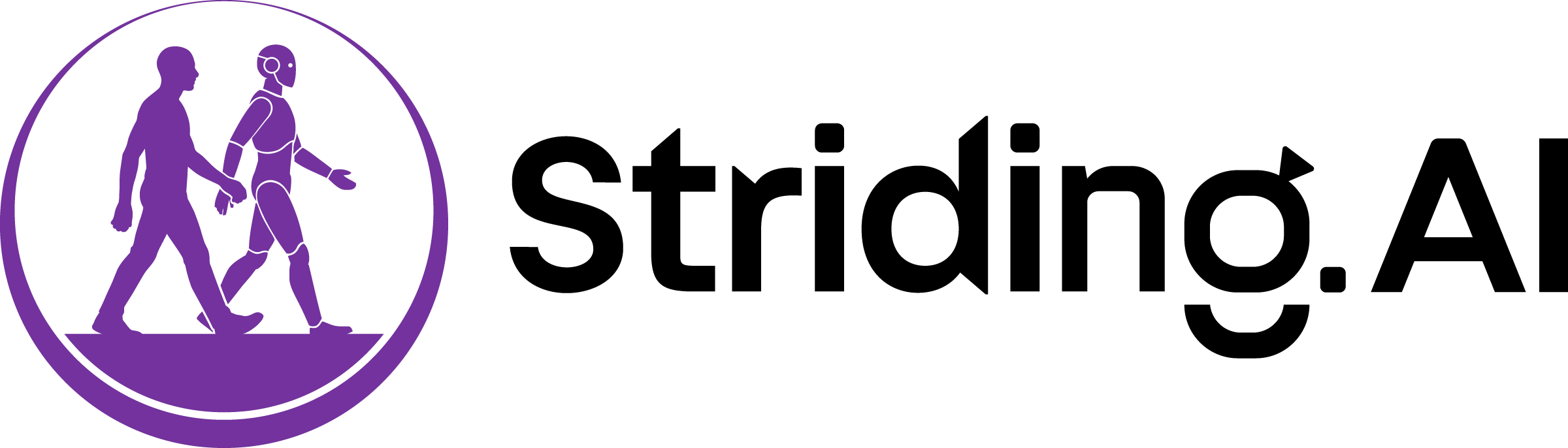}}%
  \hspace{3.2mm}{\color{black!22}\rule[-3.1mm]{0.55pt}{6.2mm}}\hspace{3.2mm}%
  \raisebox{-0.51\height}{\includegraphics[height=8.6mm]{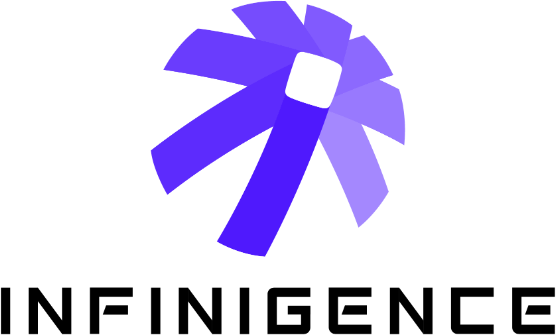}}%
}
\projecturl{https://lento-1.github.io}
\codeurl{https://github.com/RLinf/RPent}
\paperdate{December 14, 2026}
\renewcommand{\papertitleplain}{Lento 1.0: Unlocking Real-time Generalist Robot-Use Agents via Minimal-Complete Interfaces}
\renewcommand{\paperauthorsplain}{Yixian Zhang*, Yi Nie*, Zuojun Li*, Huanming Zhang*, Jing Wei*, Zhipeng Hu, Wenbo Li, Jiakai Zhou, Ke Cheng, Xu Fu, Zhijun Chen, Chunyang Zhu, Xin Xu, Jiaji Rao, Xi Luo, Lei Ke, Wenhao Tang, Qiuyi Gu, Xu Chen, Rui Ao, Kangyu Li, Minhang Huang, Chao Chen, Yuzhuo Miao, Jialin Zhang, Baodong Wu, Quanlu Zhang, Boxun Li, Wenbo Ding, Yu Wang, Feng Gao, Chao Yu+}
\renewcommand{\paperkeywords}{robot-use agents, agent-robot interface, RUAInfer, vision-language models, embodied AI, cloud-edge overlap}
\abstracttext{
Robot-use agents (RUAs) built on large proprietary vision-language models (VLMs) generalize beyond specialist visuomotor policies, yet remain too slow for real-time physical control. 
This latency stems from remote API serving, verbose chain-of-thought (CoT) code, and growing visual histories.
By contrast, compact open-weight VLMs run far faster, yet lag sharply on physical manipulation. Direct training over unconstrained coding interfaces further obscures what interface structure and capabilities drive generalist control.
To address this, we study the action-and-feedback layer between a VLM and robot hardware, termed the \textbf{Agent-Robot Interface (ARI)}.
By varying the ARI, we uncover a fundamental bias-variance trade-off. Missing primitives or closed-loop feedback cause approximation bias, whereas redundant APIs and unconstrained coding inflate finite-data learning variance.
Balancing both terms, we identify \textbf{an inverted-U effect of ARIs} that favors a Minimal-Complete ARI (Min ARI) regime near expressivity saturation.
Within this regime, manipulation reduces to core primitives governed by semantic-spatial grounding, 3D relative motion, and closed-loop self-correction.
Because these core capabilities generalize across environments and embodiments, centering control on them enables zero-shot transfer to both unseen benchmarks and physical robots. 
Guided by these findings, we introduce \textbf{Lento 1.0}, an open-weight RUA built on Qwen3.8-27B at a concrete Min ARI via pure-simulation closed-loop trajectory SFT.
Trained on roughly 6.6k trajectories without RL or real-robot data, Lento internalizes all three capabilities without explicit CoT over compact structured inputs and outputs.
At runtime, we pair Lento with \textbf{RUAInfer}, combining multi-model cloud acceleration and collaborative cloud-edge acceleration to minimize turn-to-turn latency.
Across eight simulation benchmarks spanning four seen and six zero-shot unseen splits, six general multimodal benchmarks, and three physical robots, Lento outperforms open-weight RUAs and surpasses GPT-6 Astra on average across simulation benchmarks while preserving general knowledge.
In particular, zero-shot physical trials span cluttered manipulation, disturbance recovery, and unseen tasks such as Sudoku. Together, Lento and RUAInfer achieve 0.89\,s network-excluded real-world end-to-end latency, over 10$\times$ faster than GPT-6 Astra.
}

\begin{document}
\maketitle
\begin{figure}[!htb]
  \centering
  \includegraphics[width=\linewidth]{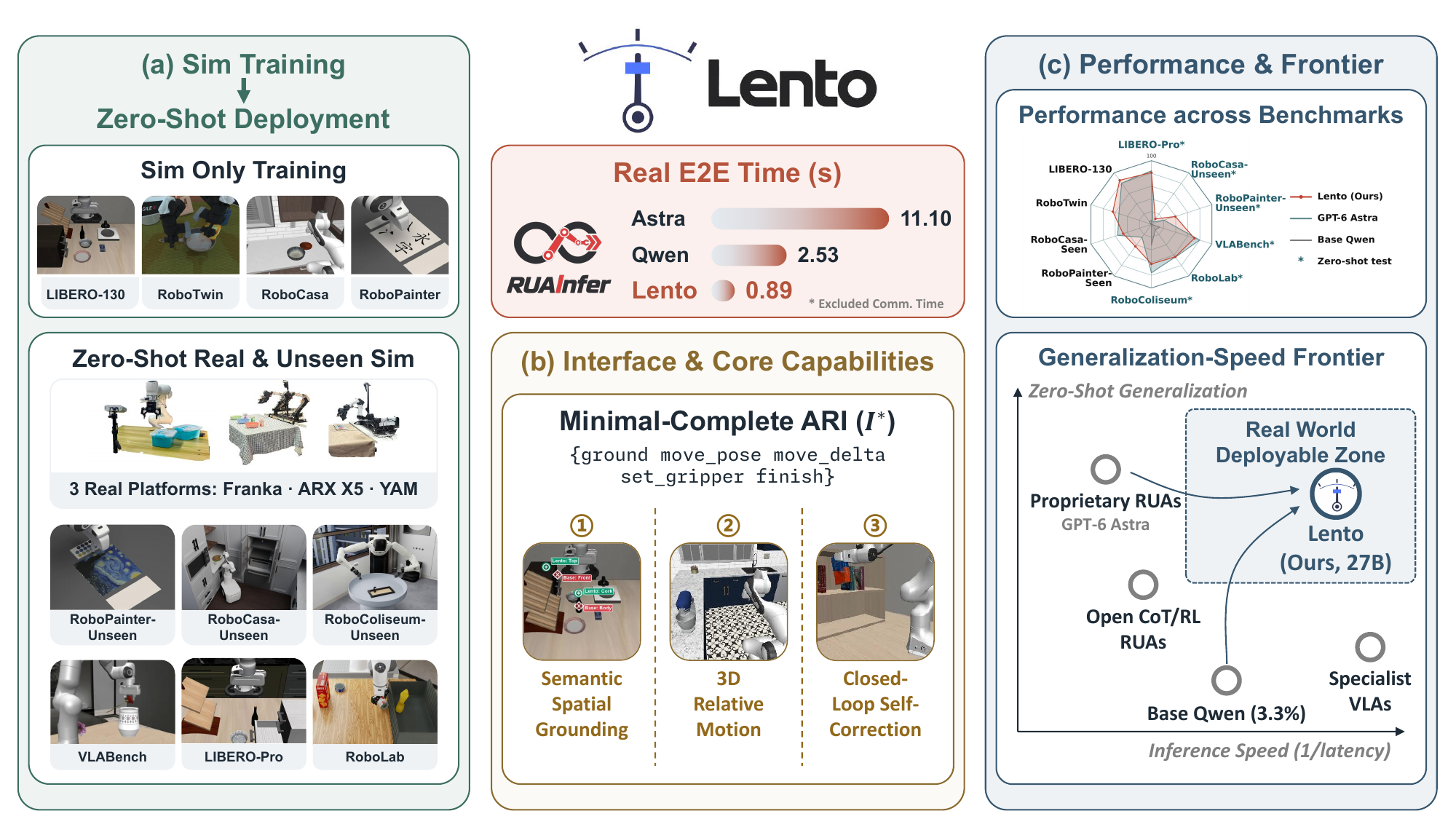}
  \caption{\textbf{Overview of Lento 1.0.} 
  (a)~Trained purely in simulation across four benchmark sources, Lento transfers zero-shot to six unseen simulation splits and three physical robots (Franka, ARX X5, and YAM). (b)~Operating at the Minimal-Complete Agent-Robot Interface (Min ARI, $\mathcal{I}^\star$), Lento internalizes three core manipulation capabilities into a CoT-free 27B VLM policy and pairs with RUAInfer for sub-second network-excluded real-world E2E latency ($>10\times$ faster than GPT-6 Astra; Table~\ref{tab:real_world}). (c)~Across all ten seen and unseen splits, Lento leads open-weight RUAs and surpasses GPT-6 Astra on average while advancing into the real-world deployable regime.
  }
  \label{fig:overview}
\end{figure}
\section{Introduction}
\label{sec:intro}

Generalist robotic manipulation requires policies that generalize broadly while acting in real time. Specialist vision-language-action (VLA) models run fast on physical hardware~\citep{zitkovich2023rt2,zawalski2025ecot}, but often break down when layouts, objects, or instructions shift~\citep{zhou2025liberopro}. By contrast, robot-use agents (RUAs) built on large proprietary vision-language models (VLMs) such as GPT-6 Astra~\citep{gpt6astra} follow open-ended instructions and transfer reliably across environments~\citep{isola2026rua}, yet 
incur multi-second turn latencies from remote API serving, verbose chain-of-thought (CoT) code generation~\citep{liang2023code,tang2026pear}, and accumulating visual histories~\citep{yao2023react,qin2025uitars}. Compact open-weight VLMs such as Qwen~\citep{bai2025qwen3vl,qwen2026qwen35} offer much lower serving cost, but still struggle on physical manipulation. Moreover, prior SFT and multi-turn RL pipelines train these models over unconstrained coding toolkits~\citep{yi2026vlmsnativeactionmodels,fan2026captain,pikus2026zap,tang2026pear}, leaving unclear which interface structures and capabilities actually drive generalist control.

\begin{figure}[t]
\centering
\includegraphics[width=\linewidth]{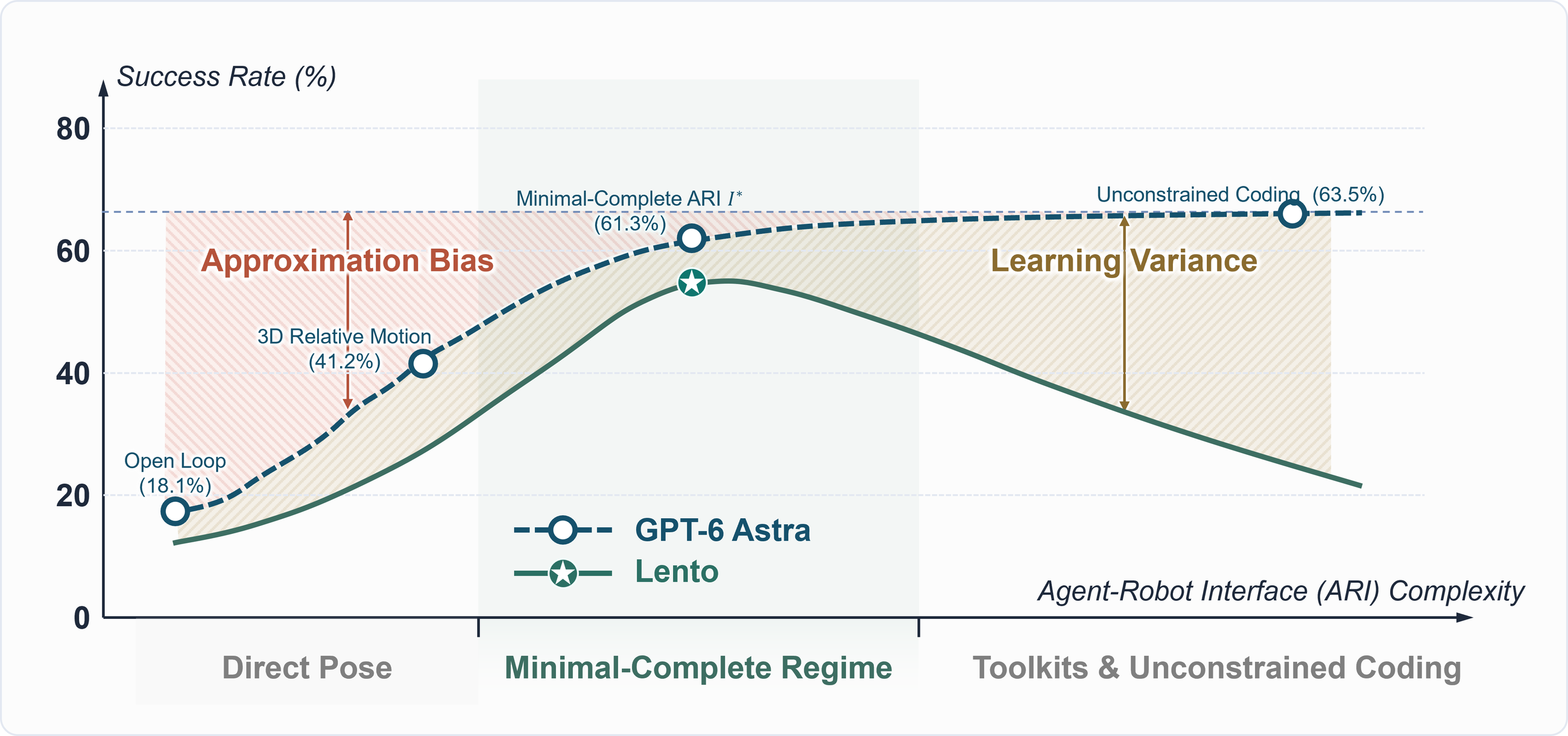}
\caption{\textbf{The Inverted-U Effect of Agent-Robot Interfaces (ARIs).} 
Dashed curve: empirical weighted success rate of zero-shot GPT-6 Astra across LIBERO-Pro, RoboTwin, and RoboCasa (Figure~\ref{fig:ari_ablation}a) as ARI expressivity increases. Solid curve: conceptual finite-data performance of a compact SFT policy (verified on LIBERO-only SFT in Table~\ref{tab:ablations}). Below the Minimal-Complete ARI (Min ARI) regime, omitting grounded reaching or multi-turn feedback induces severe approximation bias; beyond it, redundant toolkits and unconstrained coding yield negligible ceiling gain while inflating learning variance, favoring our instantiation $\mathcal{I}^\star$.
}
\label{fig:intro_inverted_u}
\end{figure}

To address this, we examine the action-and-feedback layer connecting a VLM to robot hardware, which we refer to as the Agent-Robot Interface (ARI) by analogy to Agent-Computer Interfaces (ACIs) in software agents~\citep{yang2024sweagent}. 
Sweeping the ARI along increasing expressive freedom uncovers a fundamental bias-variance trade-off (Figure~\ref{fig:intro_inverted_u}). In the under-expressive regime, where essential primitives such as grounded reaching are omitted or multi-turn feedback is disabled, even GPT-6 Astra degrades sharply due to \textbf{approximation bias}. Expanding the interface removes this bias until performance enters a Minimal-Complete ARI (Min ARI) regime near expressivity saturation. Within this regime, we instantiate a concrete cross-embodiment interface $\mathcal{I}^\star$, referred to simply as the Min ARI $\mathcal{I}^\star$. Beyond this regime, adding redundant APIs and unconstrained coding yields negligible ceiling gain yet multiplies equivalent code forms for the same physical action~\citep{holtzman2021surface}, inflating \textbf{finite-data learning variance} for compact VLMs. Together, these opposing forces produce an inverted-U effect favoring the Min ARI regime. Under $\mathcal{I}^\star$, manipulation reduces to a small set of core primitives governed by three core capabilities that explain why compact open-weight VLMs lag behind proprietary models:
(1) semantic-spatial grounding, (2) 3D relative motion, and (3) closed-loop self-correction. Because these core capabilities generalize across environments and embodiments, centering control on them enables zero-shot transfer from seen simulation tasks to both unseen benchmarks and physical robots.

Guided by these findings, we introduce \textbf{Lento 1.0}, an open-weight real-time RUA built at this Min ARI ($\mathcal{I}^\star$) (Figure~\ref{fig:overview}), which we refer to simply as Lento throughout this report. Without redundant APIs or unconstrained coding, every training trajectory targets the three core capabilities over canonical Python cells. 
Concretely, we initialize Lento from the open-weight Qwen3.8-27B VLM, referred to as Base Qwen prior to post-training, and train it purely in simulation via SFT on roughly 6.6k verified closed-loop interaction trajectories that retain authentic failure-to-recovery transitions.
Concentrated supervision on these core capabilities yields broad generalization across unseen benchmarks and zero-shot physical deployment while preserving pretrained world knowledge.

Beyond focused, sample-efficient learning, operating at $\mathcal{I}^\star$ also
unlocks practical real-time deployment. 
Guided by what the three core
capabilities require, we customize both the input and output formats of Lento.
On the input side, each turn takes only the latest visual observations with a compact semantic map and structured execution receipts. On the output side,
without explicit CoT, Lento emits only short, canonical Python cells,
while remaining compatible with future RL and adaptive reasoning. 
Yet turning short canonical cells into real-time physical control still faces two runtime demands. Between actions, the system must minimize inter-action latency from the end of one motion to the start of the next. During execution, it must also react promptly to unexpected physical disturbances. We therefore introduce \textbf{RUAInfer}, an open-source embodied serving and execution system that addresses both demands across two coordinated layers. First, cloud acceleration jointly speeds up policy generation, in-motion monitoring, and visual perception through mid-motion stops, prefix context management, and multi-model co-acceleration. Second, cloud-edge acceleration streamlines robot-cloud communication via pre-settling overlap to reduce waiting time between actions. We release the multi-model inference serving runtime in the \texttt{RUAInfer} repository\footnote{\url{https://github.com/RLinf/RUAInfer}} and the cloud-edge overlap runtime in the \texttt{RLark} repository.\footnote{\url{https://github.com/RLinf/RLark}}
Together, these mechanisms achieve 0.57\,s median simulation inter-action latency and 0.89\,s network-excluded real-world end-to-end (E2E) latency for responsive physical control.

We evaluate Lento across eight simulation benchmarks spanning ten splits, six general multimodal benchmarks, and three physical robots, where it outperforms open-weight RUAs and surpasses GPT-6 Astra on average across simulation benchmarks at over 10$\times$ speedup. Equally important, Lento brings a general-purpose VLM's preserved multimodal competence into physical action, enabling a base model that previously could not control real hardware to perform whiteboard writing and solve unseen world-knowledge tasks such as Sudoku directly on a robot. Below we summarize our release highlights, with complete specifications in the Model Card (Appendix~\ref{app:model_card}).

\paragraph{Lento 1.0 Release Highlights.}
\begin{itemize}
\item \textbf{The Inverted-U Effect of Agent-Robot Interfaces.} 
Defining the
  ARI by analogy to ACIs~\citep{yang2024sweagent}, we identify an inverted-U
  bias-variance trade-off favoring a Min ARI regime near expressivity
  saturation, instantiated by our cross-embodiment interface $\mathcal{I}^\star$,
  where manipulation reduces to semantic-spatial grounding, 3D relative motion,
  and closed-loop self-correction.
\item \textbf{Capability-Aligned Pure-Simulation SFT at $\mathcal{I}^\star$.}
  We train Lento's CoT-free Qwen3.8-27B policy purely in simulation on 6,584 curated closed-loop trajectories without RL or real-robot demonstrations. Specifically, we strengthen learning of the three core capabilities through natural-language semantic queries routed via MolmoPoint, canonicalized relative primitives, and closed-loop recovery supervision, while using frozen-ViT LoRA to preserve pretrained world knowledge.
\item \textbf{RUAInfer Serving and Real-Time Closed-Loop Runtime.}
  Guided by $\mathcal{I}^\star$'s compact semantic map, structured execution
  receipts, and short CoT-free canonical Python cells, we introduce RUAInfer to
  coordinate policy, Observer, grounding, and segmentation as one ensemble over
  a shared observation buffer, session-level interrupt and KV cache eviction
  control, unified role discovery, and hardware-validated GPU co-location.
  Combined with prefix context management, in-motion monitoring, and
  cloud-edge overlap, Lento achieves 0.57\,s median simulation inter-action
  latency and 0.89\,s network-excluded real-world E2E latency at over
  10$\times$ speedup.
\item \textbf{Broad Generalization and Zero-Shot Real-Robot Deployment.} 
Across eight simulation benchmarks spanning four seen and six zero-shot unseen splits, six general multimodal benchmarks, and three physical platforms, namely single-arm Franka, bimanual ARX X5, and bimanual YAM ABC Box, Lento outperforms open-weight RUAs and surpasses GPT-6 Astra on average in simulation while handling cluttered manipulation, disturbance recovery, whiteboard writing, and unseen world-knowledge tasks such as Sudoku and letter-block spelling.
\end{itemize}

\section{Agent-Robot Interfaces and Core Capabilities}
\label{sec:anatomy}

Before training a compact open-weight policy, we probe large proprietary RUAs such as GPT-6 Astra~\citep{gpt6astra} to determine what interface structure and model capabilities their generalization actually relies on, and where compact open-weight VLMs fall short. By analogy to Agent-Computer Interfaces (ACIs) in software agents~\citep{yang2024sweagent}, we refer to the action-and-feedback layer connecting a VLM policy to physical hardware as the \textbf{Agent-Robot Interface (ARI)}. Below, we characterize the inverted-U effect of ARIs through a bias-variance decomposition, specify our Minimal-Complete ARI (Min ARI, $\mathcal{I}^\star$), and isolate the three core capabilities separating compact open-weight VLMs from proprietary RUAs such as GPT-6 Astra.

\subsection{The Inverted-U Effect and the Minimal-Complete Agent-Robot Interface}
\label{sec:interface}

\paragraph{Bias-Variance Decomposition Across Agent-Robot Interfaces.} An RUA interacts with physical hardware through an Agent-Robot Interface (ARI) $\mathcal{I}$ that defines its core primitives and code format, inducing a realizable policy class $\Pi_{\mathcal{I}}$. Let $J^\star$ denote the task success rate of an unconstrained oracle policy, and let $\hat{\pi}_{\mathcal{I},\mathcal{D}} \in \Pi_{\mathcal{I}}$ denote a compact VLM policy learned from a fixed dataset $\mathcal{D}$ of $N = |\mathcal{D}|$ interaction trajectories. Following standard statistical learning principles~\citep{goodfellow2016deep,shalev2014understanding}, test-time suboptimality decomposes into two competing terms:
\begin{equation}
J^\star - J(\hat{\pi}_{\mathcal{I},\mathcal{D}}) = \underbrace{\Big(J^\star - \sup_{\pi \in \Pi_{\mathcal{I}}} J(\pi)\vphantom{J(\hat{\pi}_{\mathcal{I},\mathcal{D}})}\Big)}_{\text{Approximation Bias}\vphantom{\text{(Learning) } \le O\big(\sqrt{\mathcal{C}(\Pi_{\mathcal{I}})/N}\big)}} \;+\; \underbrace{\Big(\sup_{\pi \in \Pi_{\mathcal{I}}} J(\pi) - J(\hat{\pi}_{\mathcal{I},\mathcal{D}})\vphantom{J^\star}\Big)}_{\text{Estimation Error (Learning Variance) } \le O\big(\sqrt{\mathcal{C}(\Pi_{\mathcal{I}})/N}\big)}.
\label{eq:approx_est}
\end{equation}
Here, $\mathcal{C}(\Pi_{\mathcal{I}})$ measures the effective complexity of $\Pi_{\mathcal{I}}$. Formally, Eq.~\eqref{eq:approx_est} is the classical approximation-estimation decomposition~\citep{shalev2014understanding}; we refer to these two competing terms intuitively as approximation bias and learning variance. The first term is set purely by what $\mathcal{I}$ can express, while the second captures finite-data learnability: under a fixed budget of $N$ trajectories, expanding $\mathcal{C}(\Pi_{\mathcal{I}})$ makes learning harder and degrades generalization.

\begin{figure}[t]
\centering
\includegraphics[width=\linewidth]{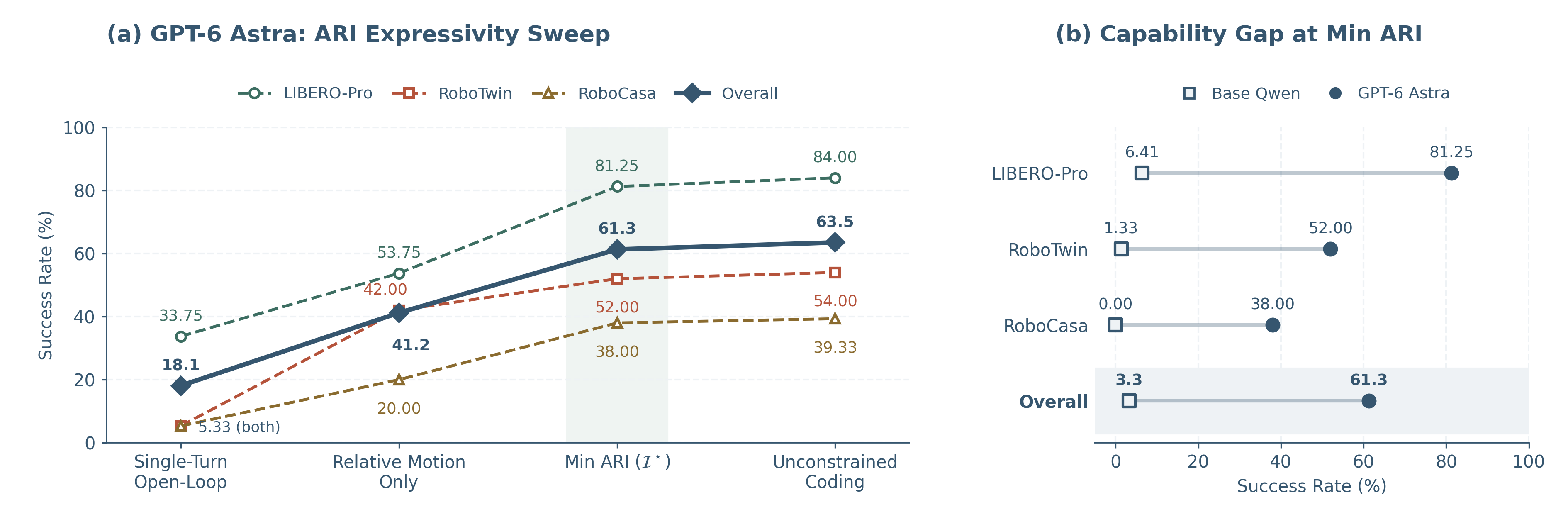}
\caption{
\textbf{ARI expressivity sweep and capability-gap diagnosis (three seeds).} \textbf{(a)}~Zero-shot GPT-6 Astra across progressively richer ARIs on LIBERO-Pro, RoboTwin, and RoboCasa (weighted overall with weights 0.45, 0.275, and 0.275). Min ARI ($\mathcal{I}^\star$) retains nearly the full unconstrained ceiling (61.3\% vs.\ 63.5\%), whereas disabling grounded reaching (\texttt{move\_pose}) or multi-turn feedback severely degrades performance. \textbf{(b)}~At the identical $\mathcal{I}^\star$, zero-shot Base Qwen lags sharply behind GPT-6 Astra (3.3\% vs.\ 61.3\% overall), isolating model-side capability bottlenecks (protocol in Appendix~\ref{app:eval}).
}
\label{fig:ari_ablation}
\end{figure}

In tool- and code-using RUAs, varying the ARI $\mathcal{I}$ in Eq.~\eqref{eq:approx_est} gives rise to an inverted-U effect across ARIs (Figure~\ref{fig:intro_inverted_u}), extending the minimal ACI insight~\citep{yang2024sweagent} from digital software environments to physical robotics. To ground Eq.~\eqref{eq:approx_est} empirically, we evaluate zero-shot GPT-6 Astra across LIBERO-Pro, RoboTwin, and RoboCasa to proxy $J^\star$ under unconstrained coding and $\sup_{\pi \in \Pi_{\mathcal{I}}} J(\pi)$ under progressively contracted ARIs (Figure~\ref{fig:ari_ablation}a, summarized in Figure~\ref{fig:intro_inverted_u}). 
Although zero-shot GPT-6 Astra is not a strict theoretical upper bound on $\sup_{\pi \in \Pi_{\mathcal{I}}} J(\pi)$ and in-distribution SFT can surpass it on specific suites (Section~\ref{sec:exp_main}), its trend directly exposes interface expressivity. Specifically, moving down the interface complexity axis from unconstrained coding at 63.5\% into the Min ARI regime, instantiated by our five-primitive interface $\mathcal{I}^\star$ at 61.3\%, retains nearly its full manipulation ceiling with minimal approximation bias. Contracting further below $\mathcal{I}^\star$ by omitting grounded reaching at 41.2\% or disabling multi-turn closed-loop feedback at 18.1\% enters an approximation-bias regime where even frontier models break down.

Conversely, retaining redundant APIs and unconstrained coding above $\mathcal{I}^\star$ brings negligible ceiling gain for GPT-6 Astra, yet allows the same physical motion to be written in many different ways, such as overlapping tool calls, custom coordinate math, or ad-hoc control loops. Splitting finite supervision across these competing code realizations~\citep{holtzman2021surface} inflates $\mathcal{C}(\Pi_{\mathcal{I}})$ and drives up learning variance for compact VLMs. 
Along this spectrum (Figure~\ref{fig:intro_inverted_u}, bottom), existing RUAs adopt different ARIs, from direct pose control~\citep{tang2026pear,hu2026roma,li2026motormind} to richer toolkits and coding workspaces~\citep{liu2026guava,fan2026captain,lu2026aspire,zhang2026waa,chu2026openrua}, reflecting distinct bias-variance trade-offs under different model scales and training budgets. Because ARI design spans discrete choices of primitive granularity and feedback schemas, this minimal-complete sweet spot forms an operating regime rather than a unique point. We therefore do not claim that $\mathcal{I}^\star$ is universally optimal across all general-purpose models or settings; rather, for training a compact VLM from finite SFT data with direct CoT-free inference, selecting $\mathcal{I}^\star$ within this Min ARI regime provides a practical, well-grounded operating point that balances expressivity and learnability.

\begin{figure}[t]
\centering
\includegraphics[width=\linewidth]{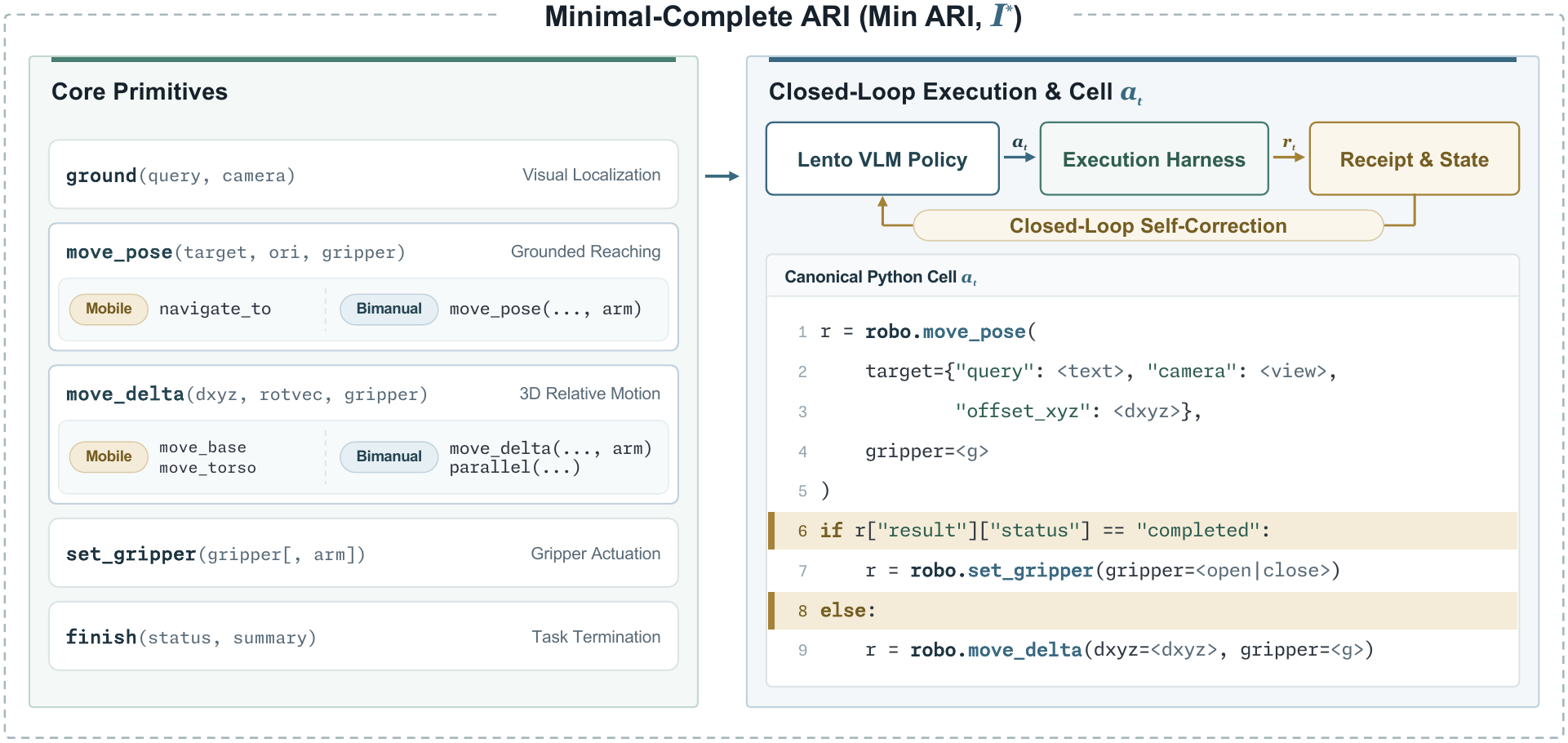}
\caption{
\textbf{Minimal-Complete Agent-Robot Interface (Min ARI, $\mathcal{I}^\star$) and Canonical Python Cell Execution.} Left: $\mathcal{I}^\star$ comprises five shared manipulation primitives extended to mobile and bimanual embodiments without adding new capability types. Right: each turn, the VLM policy emits one canonical Python cell $a_t$ whose execution returns structured receipts $r_t$ and updated state, driving within-cell branching or next-turn closed-loop self-correction.
}
\label{fig:interface}
\end{figure}

\paragraph{Specifying the Minimal-Complete ARI ($\mathcal{I}^\star$).} Concretely, $\mathcal{I}^\star$ comprises five core primitives shared across parallel-jaw manipulators (Figure~\ref{fig:interface}, left): visual localization (\texttt{ground}), grounded reaching (\texttt{move\_pose}), 3D relative motion (\texttt{move\_delta}), gripper actuation (\texttt{set\_gripper}), and task termination (\texttt{finish}). 
In \texttt{ground} and \texttt{move\_pose}, natural-language semantic queries are resolved into 3D coordinates via a frozen pointing model, MolmoPoint~\citep{deitke2025molmo}, as detailed in Section~\ref{sec:online_sft}.
For bimanual and wheeled mobile robots, $\mathcal{I}^\star$ binds the same grounded-reaching and relative-motion capabilities to the extra degrees of freedom via embodiment extensions: an \texttt{arm} selector, 
together with \texttt{parallel} for synchronized execution,
and base-torso counterparts (\texttt{navigate\_to}, \texttt{move\_base}, \texttt{move\_torso}), without adding new capability types.

Across all supported platforms, a unified closed-loop execution harness runs $\mathcal{I}^\star$ over structured execution receipts (Figure~\ref{fig:interface}, right; Appendix~\ref{app:interface}). At each turn $t$, the VLM policy emits one short, canonical Python cell $a_t$ composed exclusively from $\mathcal{I}^\star$, issuing either a single primitive call or a brief programmatic sequence (using lightweight conditionals or local helpers over $\mathcal{I}^\star$) that inspects the returned execution receipts, such as checking \texttt{r["result"]["status"] == "completed"} or pose and gripper feedback before chaining the next motion. Whenever an intermediate motion fails or the task remains incomplete, control returns to the policy at turn $t+1$. Formally, each episode unfolds as a sequence of decision turns $\tau = \{(h_t, a_t)\}_{t=1}^T$, where the causal input context $h_t$ at turn $t$ is:
\begin{equation}
h_t = \Big[\ell,\; (a_1, r_1),\; \dots,\; (a_{t-1}, r_{t-1}),\; s_t,\; o_t^{\mathrm{img}}\Big].
\label{eq:causal_context}
\end{equation}
Here, $\ell$ denotes the task instruction and compact ARI specification, $\{(a_k, r_k)\}_{k=1}^{t-1}$ records prior Python cells and their structured execution receipts, $s_t$ packs current robot proprioception and a compact semantic map, and $o_t^{\mathrm{img}}$ denotes the current multi-view RGB observations.

\subsection{Isolating Three Core Capabilities at the Min ARI}
\label{sec:gap}

With $\mathcal{I}^\star$ and its closed-loop context $h_t$ fixed, we deploy zero-shot general-purpose VLMs such as Base Qwen~\citep{bai2025qwen3vl,qwen2026qwen35} under the exact same interface (Figure~\ref{fig:ari_ablation}b). Despite generating syntactically valid $\mathcal{I}^\star$ calls, Base Qwen achieves only 3.3\% overall success compared with 61.3\% for GPT-6 Astra under the identical ARI. Holding the primitive vocabulary, causal context, and structured execution receipts strictly identical isolates this gap to three core model-side capabilities:

\paragraph{Semantic-Spatial Grounding.} Effective manipulation requires linking the task instruction and live visual observations to the exact spatial target the robot should act on next. Without grounded reaching (\texttt{move\_pose}), executing trajectories solely through incremental 3D relative displacements degrades accuracy even when \texttt{ground} remains available (41.2\% under Relative-Motion-Only in Figure~\ref{fig:ari_ablation}a). Although general-purpose VLMs can recognize objects in a scene, they struggle to translate visual recognition into physical action: zero-shot models often fail to determine where the arm should move at the current manipulation stage (e.g., which object part, grasp region, or placement site to target), or predict imprecise coordinates under clutter and layout shifts.

\paragraph{3D Relative Motion for Spatial Understanding.} Semantic-spatial grounding alone cannot resolve physical interactions that lack a pixel-pointing shortcut, such as contact-rich insertion, articulated pulling, coordinated bimanual manipulation, and mobile base-torso repositioning around obstacles. These behaviors all require calibrated 3D translations, rotations, and coordinated actuation inferred directly from multi-view images and robot state. Zero-shot general-purpose VLMs exhibit weak 3D geometric perception, frequently issuing uncalibrated displacement magnitudes, flipped motion axes, or misaligned arm and base poses.

\paragraph{Closed-Loop Verification and Self-Correction.} Beyond single-step perception and motion prediction, general-purpose VLMs lack intrinsic closed-loop verification and self-correction. Although every model receives the exact same causal context $h_t$ and structured execution receipts $r_t$, physical execution routinely diverges from programmatic intent due to perception noise, kinematic limits, and contact slip. An effective RUA must treat every motion as provisional, verify whether updated observations and execution receipts match its goal, and backtrack or retry when needed~\citep{huang2023inner,shinn2023reflexion,chen2024selfdebug}. While single-turn open-loop execution degrades sharply even for GPT-6 Astra (18.1\% in Figure~\ref{fig:ari_ablation}a), providing multi-turn closed-loop feedback alone does not rescue zero-shot open-weight VLMs, which routinely assume scripted actions succeeded or repeat failed commands without adjustment~\citep{huang2024cannot,kumar2025score,gandhi2025cognitive}.

\paragraph{Why These Core Capabilities Enable Zero-Shot Transfer.} Factoring control through $\mathcal{I}^\star$ does more than curb finite-data learning variance: it also supports zero-shot transfer across both unseen simulation benchmarks and physical robots. End-to-end specialist VLAs such as OpenVLA~\citep{kim2025openvla} and $\pi_{0.5}$~\citep{black2025pi05} map raw pixels directly to robot-specific motor commands, often memorizing training trajectories and degrading sharply when object layouts, task goals, or hardware embodiments shift~\citep{zhou2025liberopro}. In contrast, the three core capabilities isolated under $\mathcal{I}^\star$ transfer across environments and embodiments: semantic-spatial grounding anchors targets via pretrained 2D visual representations, 3D relative motion predicts physical Cartesian displacements (in meters and radians) from 2D RGB views rather than robot-specific joint commands, and closed-loop self-correction adapts online to structured execution receipts and live visual feedback. Concentrating supervision on this transferable core allows policies trained purely on seen simulation tasks to generalize directly to unseen benchmarks and physical hardware.

\section{Lento 1.0 Performance: Generalization and Physical Deployment}
\label{sec:experiments}
\label{sec:exp_setup}

Building on the ARI analysis in Section~\ref{sec:anatomy}, we develop \textbf{Lento 1.0} by training an open-weight Qwen3.8-27B VLM at the Min ARI $\mathcal{I}^\star$ with CoT-free inference. 
Before digging into details, we want to show Lento's end-to-end capabilities across simulation, general multimodal benchmarks, and physical robots. Our evaluation spans eight simulation benchmarks across four seen and six zero-shot unseen splits over three seeds, six general multimodal benchmarks, and zero-shot deployments on single-arm Franka, bimanual ARX X5, and bimanual YAM ABC Box. Throughout, we compare against prior open-weight SFT and RL RUAs alongside same-harness zero-shot Base Qwen at $\mathcal{I}^\star$ and unconstrained GPT-6 Astra at low reasoning effort. Training and serving methods follow in Sections~\ref{sec:training} and~\ref{sec:acceleration}, with complete protocols in Appendix~\ref{app:eval}.

\subsection{Simulation Benchmarks and Zero-Shot Generalization}
\label{sec:exp_main}

\begin{table}[t]
\centering
\caption{\textbf{Overall simulation performance across eight benchmarks and ten splits (three seeds).} We compare the best published open-weight SFT and RL RUAs (\textbf{Prior Open RUAs (Best)}) against same-harness evaluations of zero-shot Base Qwen at $\mathcal{I}^\star$, unconstrained GPT-6 Astra at low reasoning effort, and \textbf{Lento} at $\mathcal{I}^\star$. \textbf{Prior Open RUAs (Best)} takes the pointwise best score among PEAR~\citep{tang2026pear}, CaPtain~\citep{fan2026captain}, RoMA~\citep{hu2026roma}, MotorMind~\citep{li2026motormind}, and Guava~\citep{liu2026guava}, with per-model breakdowns in Table~\ref{tab:app_open_ruas} of Appendix~\ref{app:eval}. For LIBERO-130, prior open-weight RUAs do not report all 130 tasks and PEAR's 74.4\% is evaluated on the 40-task LIBERO subset. Here \texttt{/} denotes unsupported embodiments or inapplicable full-suite averages and \texttt{--} denotes unreported evaluations.}
\label{tab:main_results}
{\small
\setlength{\tabcolsep}{6.0pt}
\setlength{\extrarowheight}{1.5pt}
\renewcommand{\arraystretch}{1.16}
\setlength{\aboverulesep}{0pt}
\setlength{\belowrulesep}{0pt}
\resizebox{\textwidth}{!}{%
\begin{tabular}{lllccc>{\columncolor{diffnewrow}}c}
\toprule
 & & & & \multicolumn{3}{c}{\textbf{Same Evaluation Harness (3 Seeds)}} \\
\cmidrule(lr){5-7}
\textbf{Benchmark} & \textbf{Embodiment} & \textbf{Metric} &
\begin{tabular}[c]{@{}c@{}}\textbf{Prior Open}\\\textbf{RUAs (Best)}\end{tabular} &
\begin{tabular}[c]{@{}c@{}}\textbf{Base}\\\textbf{Qwen}\end{tabular} &
\begin{tabular}[c]{@{}c@{}}\textbf{GPT-6}\\\textbf{Astra}\end{tabular} &
\begin{tabular}[c]{@{}c@{}}\textbf{Lento}\\\textbf{(Ours)}\end{tabular} \\
\cmidrule(lr){1-3}\cmidrule(lr){4-4}\cmidrule(lr){5-7}
\multicolumn{3}{l}{\footnotesize\textcolor{codecmt}{\textit{Interface (ARI)}}} &
{\footnotesize Varies} & {\footnotesize Min ARI ($\mathcal{I}^\star$)} & {\footnotesize Unconstrained} & {\footnotesize\textbf{Min ARI ($\mathcal{I}^\star$)}} \\
\multicolumn{3}{l}{\footnotesize\textcolor{codecmt}{\textit{Reasoning (CoT)}}} &
{\footnotesize Yes} & {\footnotesize No} & {\footnotesize Yes (Low)} & {\footnotesize\textbf{No}} \\
\midrule
\rowcolor{codehdrbg}
\multicolumn{7}{l}{\textbf{Seen Benchmarks} {\footnotesize\textcolor{codecmt}{(In-Distribution, Held-Out Test Episodes)}}} \\
LIBERO-130 & Single-arm tabletop & SR (\%) & 74.4~{\scriptsize\textcolor{codecmt}{(PEAR)}} & 5.38 & 80.00 & \textbf{85.38} \\
RoboTwin & Bimanual tabletop & SR (\%) & 22.6~{\scriptsize\textcolor{codecmt}{(CaPtain)}} & 1.33 & 54.00 & \textbf{64.00} \\
RoboCasa-Seen & Wheeled mobile kitchen & SR (\%) & / & 0.00 & \textbf{55.88} & 47.06 \\
RoboPainter-Seen & 3D brush trajectory & Mean IoU & / & 0.00 & 25.25 & \textbf{42.97} \\
\midrule
\rowcolor{codehdrbg}
\multicolumn{7}{l}{\textbf{Unseen Benchmarks} {\footnotesize\textcolor{codecmt}{(Zero-Shot Out-of-Distribution Generalization)}}} \\
LIBERO-Pro & Single-arm perturbed & SR (\%) & 68.6~{\scriptsize\textcolor{codecmt}{(CaPtain)}} & 6.41 & \textbf{84.00} & 81.25 \\
RoboCasa-Unseen & Wheeled mobile OOD & SR (\%) & / & 0.00 & 4.17 & \textbf{10.42} \\
RoboPainter-Unseen & 3D brush (Caoshu \& oil) & Mean IoU & / & 0.00 & 20.94 & \textbf{39.38} \\
VLABench & 4-camera single-arm & SR (\%) & -- & 14.00 & \textbf{79.80} & 71.00 \\
RoboLab & DROID single-arm & SR (\%) & 39.3~{\scriptsize\textcolor{codecmt}{(RoMA)}} & 10.56 & \textbf{63.89} & 63.30 \\
RoboColiseum & Bimanual humanoid & Score & / & 32.75 & \textbf{76.10} & 62.36 \\
\midrule
\textbf{Seen Average} & {\footnotesize\textcolor{codecmt}{4 in-distribution splits}} & Unified (\%) & / & 1.68 & 53.78 & \textbf{59.85} \\
\textbf{Unseen Average} & {\footnotesize\textcolor{codecmt}{6 zero-shot OOD splits}} & Unified (\%) & / & 10.62 & \textbf{54.82} & 54.62 \\
\rowcolor{apihdrbg}
\textbf{Average} & {\footnotesize\textcolor{codecmt}{All 10 evaluation splits}} & Unified (\%) & / & 7.04 & 54.40 & \cellcolor{diffnewbg}\textbf{56.71} \\
\bottomrule
\end{tabular}%
}
}
\end{table}
Table~\ref{tab:main_results} reports overall simulation performance across all eight benchmarks. Under the same harness, we compare Lento and zero-shot Base Qwen at $\mathcal{I}^\star$ against unconstrained GPT-6 Astra across single-arm, bimanual, and wheeled mobile tasks, alongside the best published open-weight RUAs. Across all ten splits, Lento lifts Base Qwen from 7.04\% to 56.71\% on average, surpassing unconstrained GPT-6 Astra at 54.40\%.

\paragraph{In-Distribution Performance and Open-Weight RUA Comparison.} 
On the four seen benchmarks, Lento averages 59.85\% compared with 53.78\% for unconstrained GPT-6 Astra.
In particular, it surpasses unconstrained GPT-6 Astra on LIBERO-130~\citep{liu2023libero} at 85.38\% versus 80.00\%, bimanual RoboTwin~\citep{mu2025robotwin} at 64.00\% versus 54.00\%, and RoboPainter-Seen~\citep{wang2026efe} at 42.97 versus 25.25, while reaching 47.06\% on wheeled mobile RoboCasa-Seen~\citep{nasiriany2024robocasa}. Compared with prior open-weight RUAs that rely on chain-of-thought reasoning or RL, such as PEAR~\citep{tang2026pear}, CaPtain~\citep{fan2026captain}, RoMA~\citep{hu2026roma}, MotorMind~\citep{li2026motormind}, and Guava~\citep{liu2026guava}, Lento leads on full LIBERO-130 at 85.38\% versus PEAR's 74.4\% on the 40-task subset and on perturbed LIBERO-Pro~\citep{zhou2025liberopro} at 81.25\% versus 68.6\% with direct CoT-free inference. Individual baseline numbers and protocols are detailed in Appendix~\ref{app:eval}.

\paragraph{Zero-Shot Generalization to Unseen Benchmarks.} Beyond in-distribution tasks, Lento transfers zero-shot across the six unseen splits with an average of 54.62\%, nearly matching GPT-6 Astra at 54.82\%.
It achieves 81.25\% on LIBERO-Pro, 71.00\% on VLABench~\citep{zhang2025vlabench}, 63.30\% on RoboLab~\citep{yang2026robolab}, and 62.36\% on RoboColiseum~\citep{yin2026robocoliseum,huang2026robocoliseum}.
Lento outperforms GPT-6 Astra on RoboPainter-Unseen at 39.38 versus 20.94, while both models remain low on RoboCasa-Unseen at 10.42\% versus 4.17\%.
By contrast, prior open-weight RUAs are largely confined to single-arm manipulation and degrade sharply when scenes or embodiments shift, scoring at most 39.3\% on unseen RoboLab and 22.6\% on bimanual RoboTwin. Centering control on the three core capabilities at $\mathcal{I}^\star$ enables Lento to generalize across unseen task families, simulators, and robot morphologies.

\subsection{Core Capability Breakdown Against GPT-6 Astra}
\label{sec:exp_capability_gap}

Task-level benchmark scores show that Lento surpasses unconstrained GPT-6 Astra on average across seen and unseen suites. To see where these gains come from, we break performance down across the three core capabilities diagnosed in Section~\ref{sec:gap}. Table~\ref{tab:capability_gap} compares zero-shot Base Qwen and Lento at $\mathcal{I}^\star$ against proprietary GPT-6 Astra on three normalized 0 to 100\% metrics, with full definitions and per-benchmark results in Appendix~\ref{app:eval}. Zero-shot Base Qwen struggles on every axis despite emitting valid Python syntax, whereas Lento improves sharply across all three capabilities.

\begin{table}[t]
\centering
\caption{Capability-level breakdown across the three core capabilities, comparing zero-shot Base Qwen and Lento at $\mathcal{I}^\star$ against proprietary GPT-6 Astra on unified 0 to 100\% diagnostic metrics. Target Grounding Accuracy is evaluated on the pick-and-place suites LIBERO and LIBERO-Pro, averaging 62.56\% on LIBERO and 58.06\% on LIBERO-Pro for Lento. Complete definitions and per-benchmark breakdowns appear in Appendix~\ref{app:eval}.}
\label{tab:capability_gap}
{\small
\setlength{\tabcolsep}{6.0pt}
\setlength{\extrarowheight}{1.5pt}
\renewcommand{\arraystretch}{1.16}
\setlength{\aboverulesep}{0pt}
\setlength{\belowrulesep}{0pt}
\begin{tabularx}{\textwidth}{l>{\centering\arraybackslash}X>{\centering\arraybackslash}X>{\centering\arraybackslash}X}
\toprule
\textbf{Model} & \begin{tabular}[c]{@{}c@{}}\textbf{Target Grounding}\\\textbf{Accuracy (\%)}\end{tabular} & \begin{tabular}[c]{@{}c@{}}\textbf{Relative-Motion-Only}\\\textbf{Success Rate (\%)}\end{tabular} & \begin{tabular}[c]{@{}c@{}}\textbf{Recovered}\\\textbf{Success Rate (\%)}\end{tabular} \\
\midrule
Base Qwen (Zero-Shot) & 21.07 & 0.79 & 10.28 \\
\rowcolor{diffnewrow}
\textbf{Lento (Ours)} & 60.31 & 39.35 & \textbf{49.42} \\
GPT-6 Astra & \textbf{78.83} & \textbf{51.21} & 47.31 \\
\bottomrule
\end{tabularx}%
}
\end{table}

\begin{figure}[t]
\centering
\includegraphics[width=\linewidth]{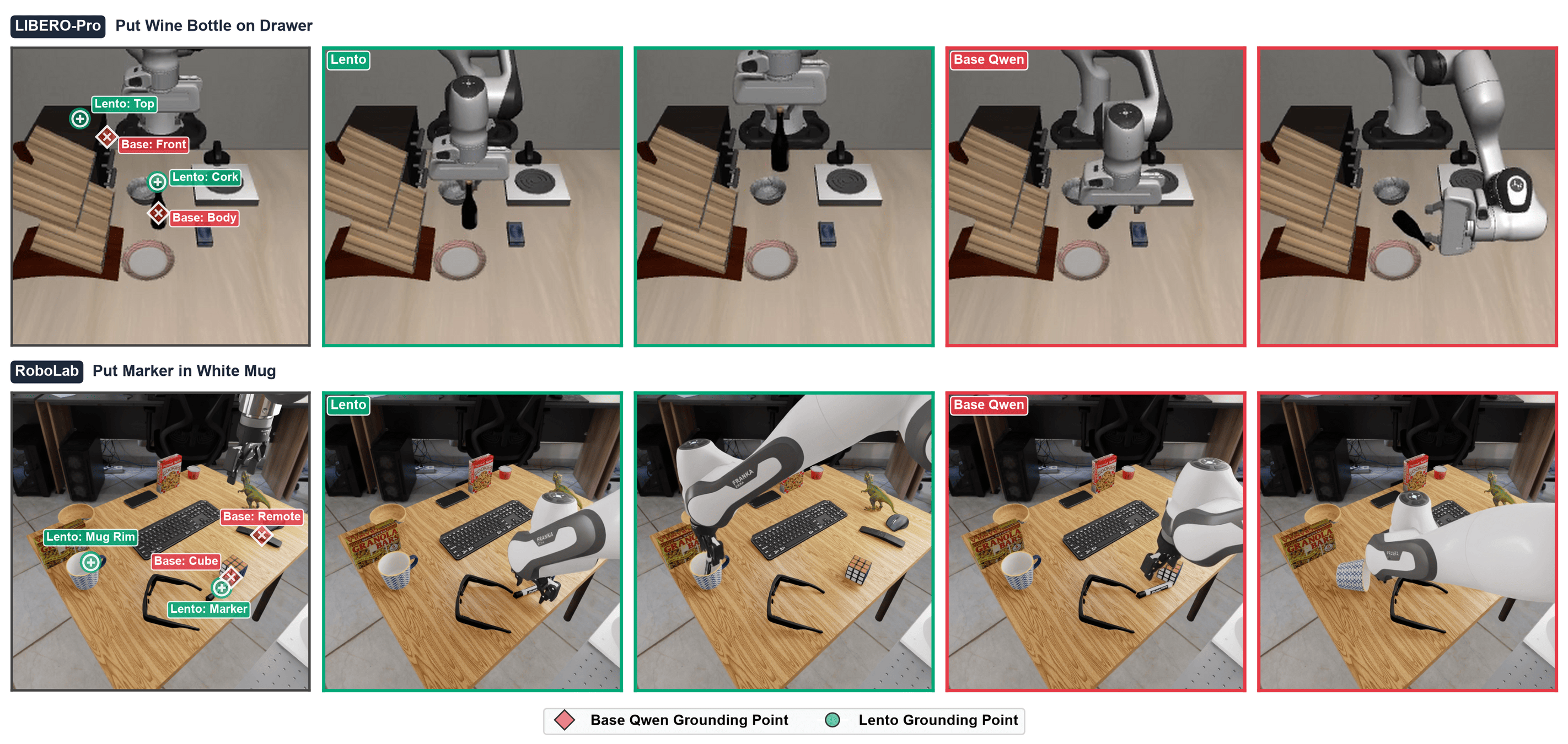}
\caption{\textbf{Qualitative comparison of target grounding between Base Qwen and Lento.} 
The first column overlays predicted targets from both models, columns 2 and 3 show Lento rollouts with green borders, and columns 4 and 5 show Base Qwen failures with red borders.
Top: on perturbed LIBERO-Pro, Put Wine Bottle on Drawer, Base Qwen targets the bottle body and drawer front and topples the bottle, whereas Lento shifts grounding to the bottle cork and drawer top for a clean grasp. Bottom: on zero-shot RoboLab, Put Marker in White Mug, Base Qwen mislocalizes onto distractors such as the cube and remote, whereas Lento accurately pinpoints the marker and mug rim to complete pick-and-place.}
\label{fig:grounding_qual}
\end{figure}

\paragraph{Semantic-Spatial Grounding.} Manipulation begins with locating the right object part or placement site in the scene. In the first column of Table~\ref{tab:capability_gap}, \textbf{Target Grounding Accuracy} measures whether target localization and follow-through control successfully grasp and lift the queried object on LIBERO and LIBERO-Pro. Zero-shot Base Qwen reaches only 21.07\%, often aiming at unstable grasp regions or nearby distractors. Routing natural-language queries through MolmoPoint raises Lento to 60.31\% overall, reaching 62.56\% on LIBERO and 58.06\% on LIBERO-Pro. As shown in Figure~\ref{fig:grounding_qual}, Lento redirects grounding away from distractors and unstable surfaces onto task-critical grasp parts across both perturbed and unseen scenes. Still, Lento trails GPT-6 Astra at 78.83\%, reflecting finer grasp-pose alignment during lifting.

\begin{figure}[t]
\centering
\begingroup
\setlength{\tabcolsep}{1.5pt}
\renewcommand{\arraystretch}{0}
\begin{tabular}{@{}ccccc@{}}
  \includegraphics[width=0.192\linewidth]{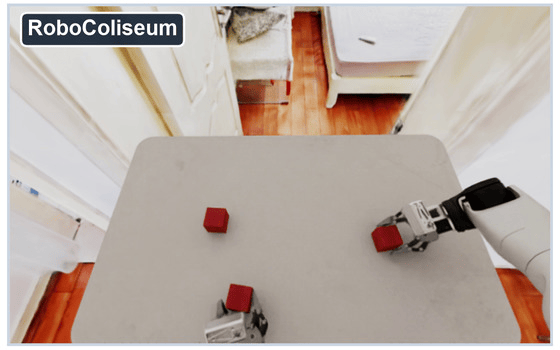} &
  \includegraphics[width=0.192\linewidth]{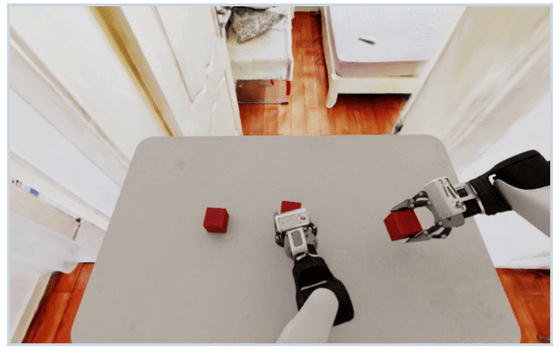} &
  \includegraphics[width=0.192\linewidth]{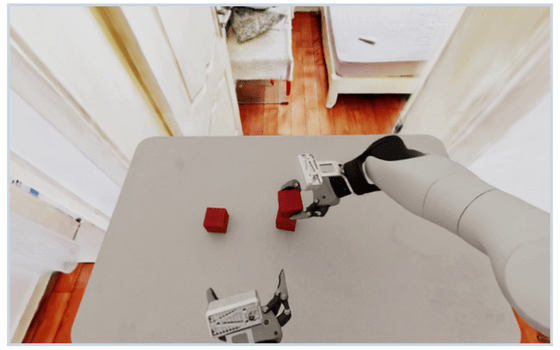} &
  \includegraphics[width=0.192\linewidth]{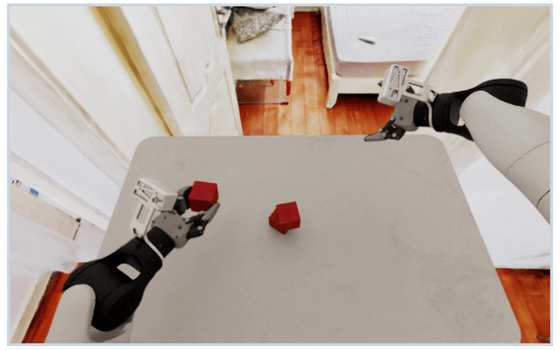} &
  \includegraphics[width=0.192\linewidth]{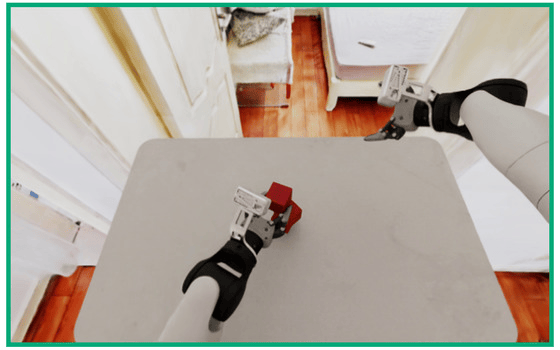} \\[3pt]
  \includegraphics[width=0.192\linewidth]{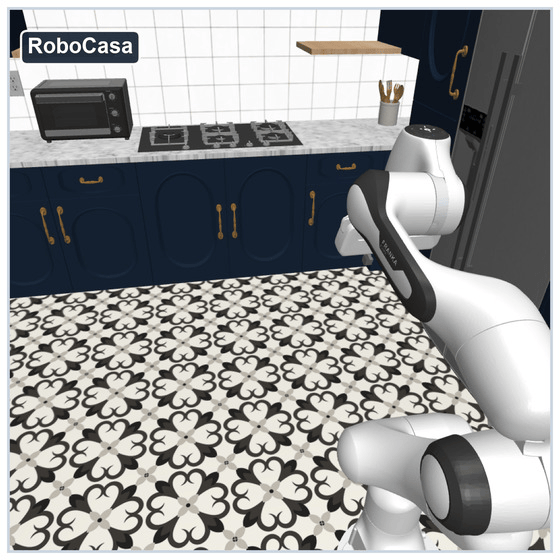} &
  \includegraphics[width=0.192\linewidth]{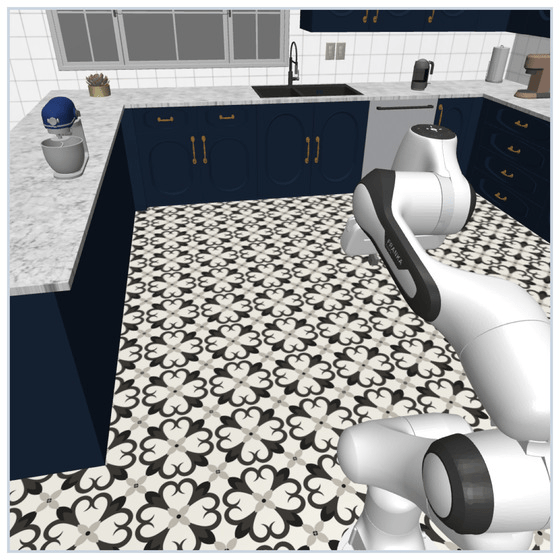} &
  \includegraphics[width=0.192\linewidth]{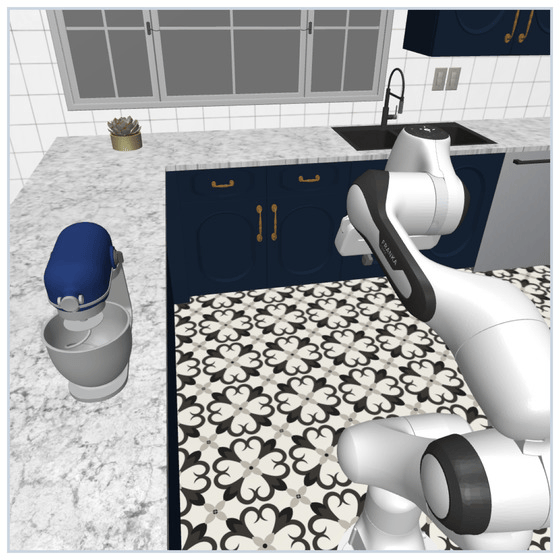} &
  \includegraphics[width=0.192\linewidth]{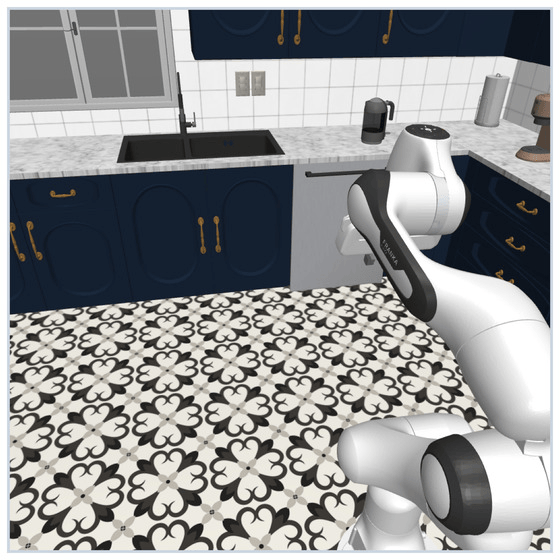} &
  \includegraphics[width=0.192\linewidth]{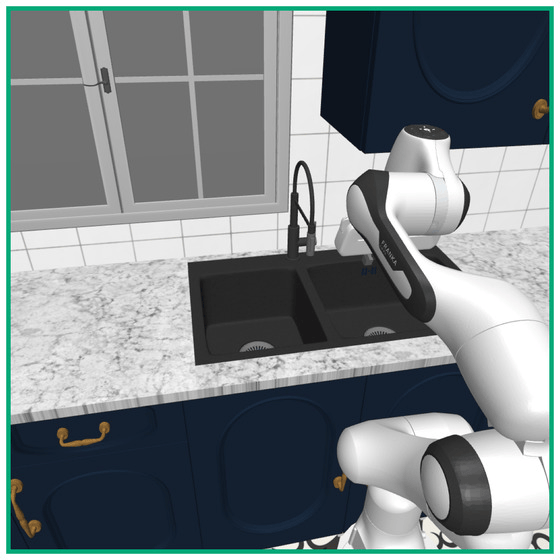}
\end{tabular}
\endgroup
\caption{\textbf{Qualitative rollouts of 3D relative motion under Lento.} Top: on zero-shot RoboColiseum, Lento coordinates both humanoid arms via relative 3D displacements to stack three red cubes into a tower. Bottom: on RoboCasa, Lento chains relative base rotations and translations to navigate around the kitchen corner directly to the sink. Time progresses left to right, with green borders marking task completion.}
\label{fig:rel_motion_qual}
\end{figure}

\paragraph{3D Relative Motion.} Once a target is localized, contact-rich alignment, bimanual coordination, and mobile navigation still require calibrated 3D motion without a pixel-pointing shortcut. To isolate this capability, the second column reports \textbf{Relative-Motion-Only Success Rate} across all eight benchmarks (Table~\ref{tab:app_rel_motion}). Following Figure~\ref{fig:ari_ablation}a, we disable \texttt{move\_pose} while retaining \texttt{ground}, so all physical motion relies on relative primitives (\texttt{move\_delta}, \texttt{move\_base}, and \texttt{move\_torso}) and gripper actions. Without grounded reaching, zero-shot Base Qwen collapses to 0.79\%, whereas canonicalized 3D displacement supervision lifts Lento to 39.35\%. Figure~\ref{fig:rel_motion_qual} illustrates these gains on coordinated bimanual stacking in RoboColiseum and mobile kitchen navigation in RoboCasa. Even so, a clear gap remains to GPT-6 Astra at 51.21\%, pinpointing foundation-level 3D spatial perception from 2D views as the primary bottleneck for open-weight models.

\begin{figure}[t]
\centering
\begingroup
\setlength{\tabcolsep}{1.5pt}
\renewcommand{\arraystretch}{0}
\begin{tabular}{@{}ccccc@{}}
  \includegraphics[width=0.192\linewidth]{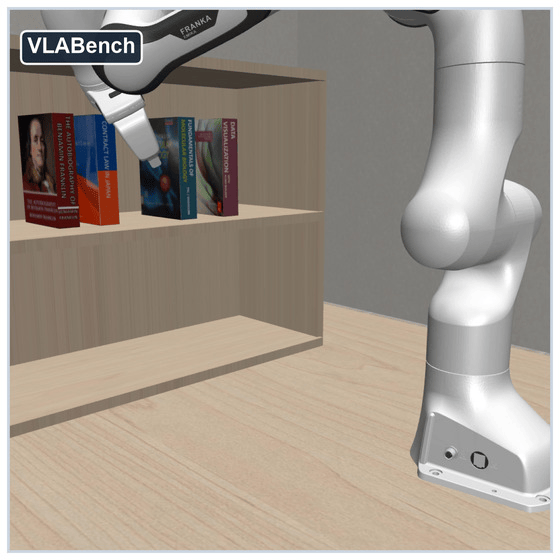} &
  \includegraphics[width=0.192\linewidth]{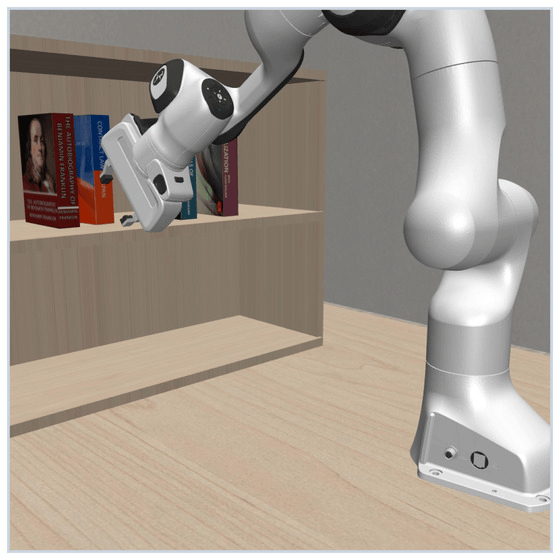} &
  \includegraphics[width=0.192\linewidth]{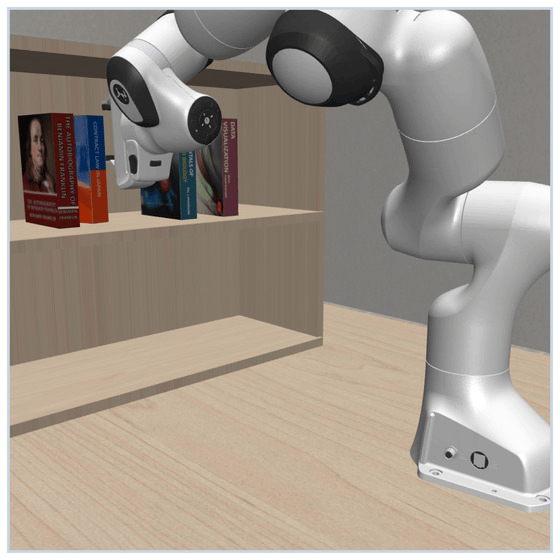} &
  \includegraphics[width=0.192\linewidth]{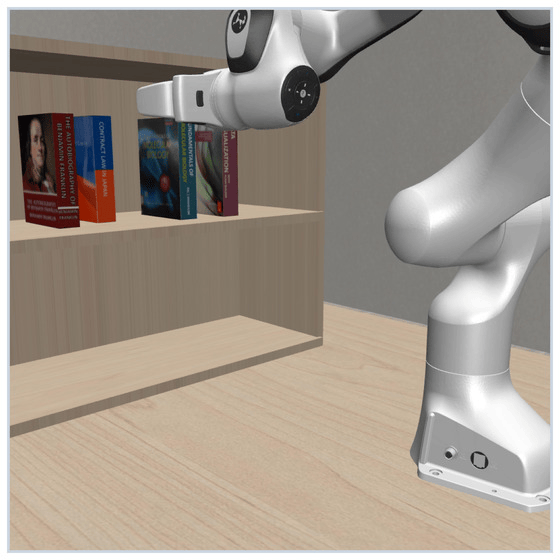} &
  \includegraphics[width=0.192\linewidth]{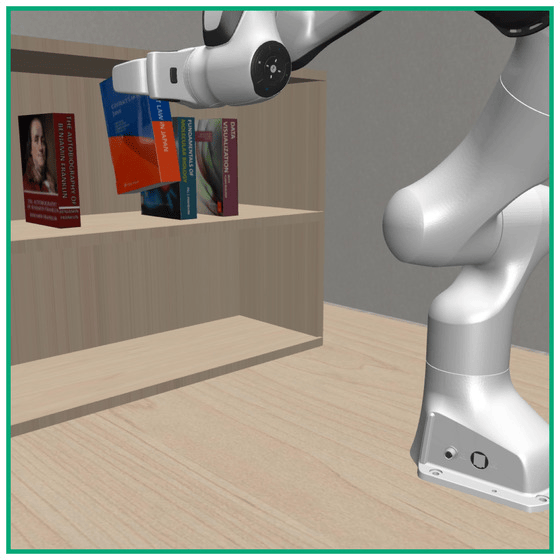} \\[3pt]
  \includegraphics[width=0.192\linewidth]{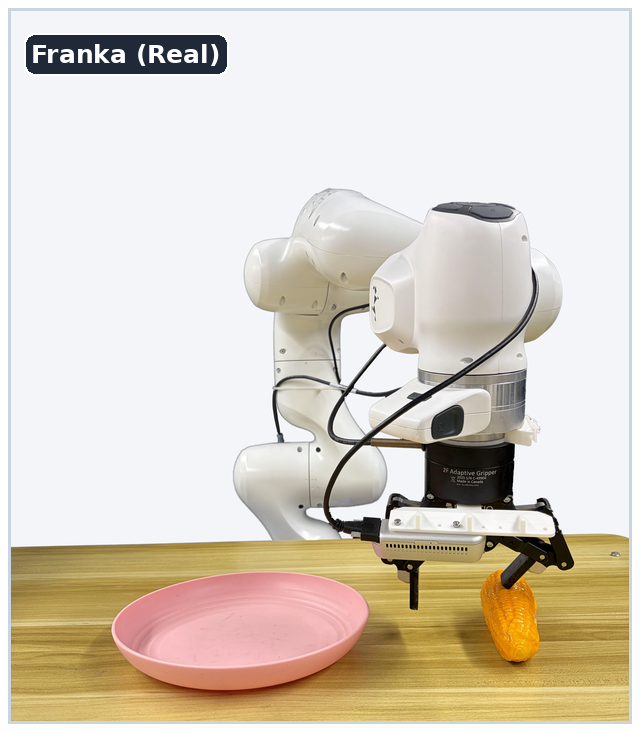} &
  \includegraphics[width=0.192\linewidth]{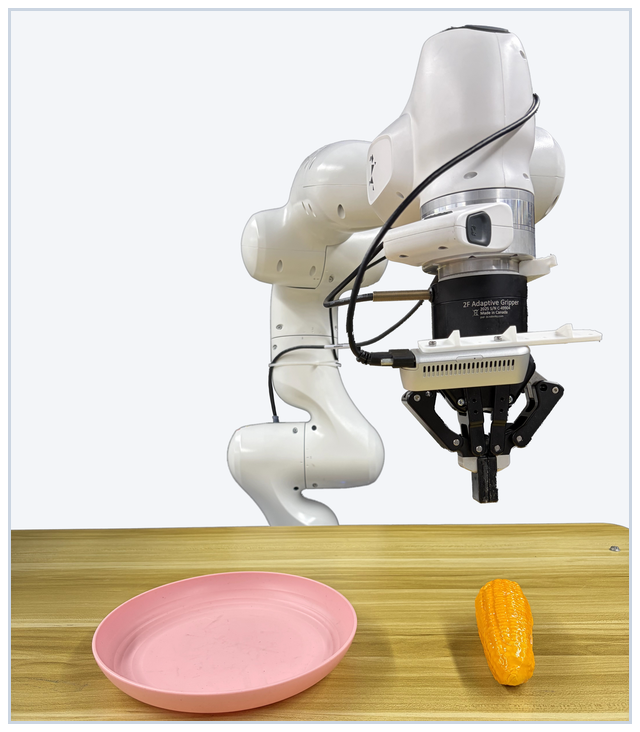} &
  \includegraphics[width=0.192\linewidth]{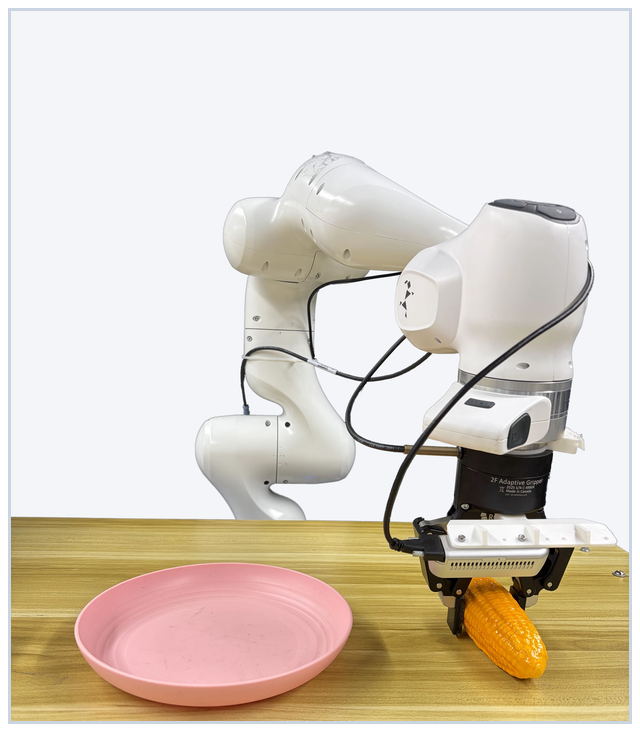} &
  \includegraphics[width=0.192\linewidth]{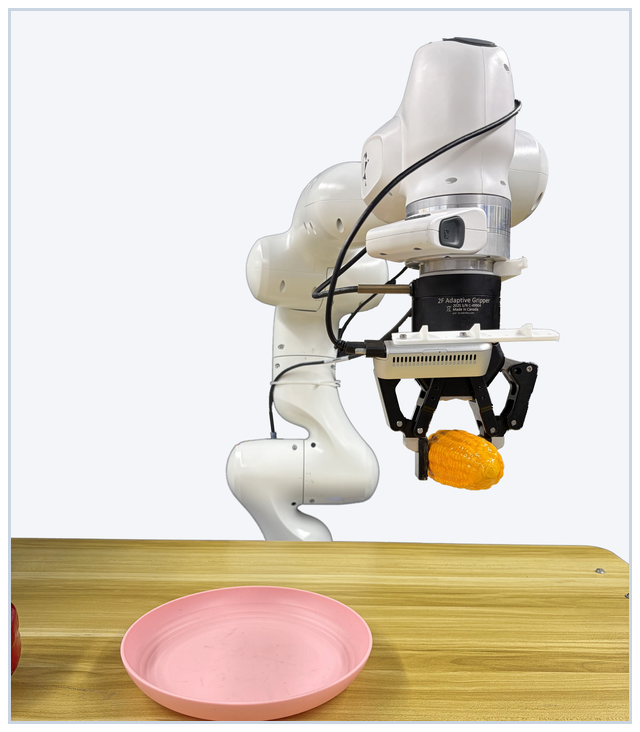} &
  \includegraphics[width=0.192\linewidth]{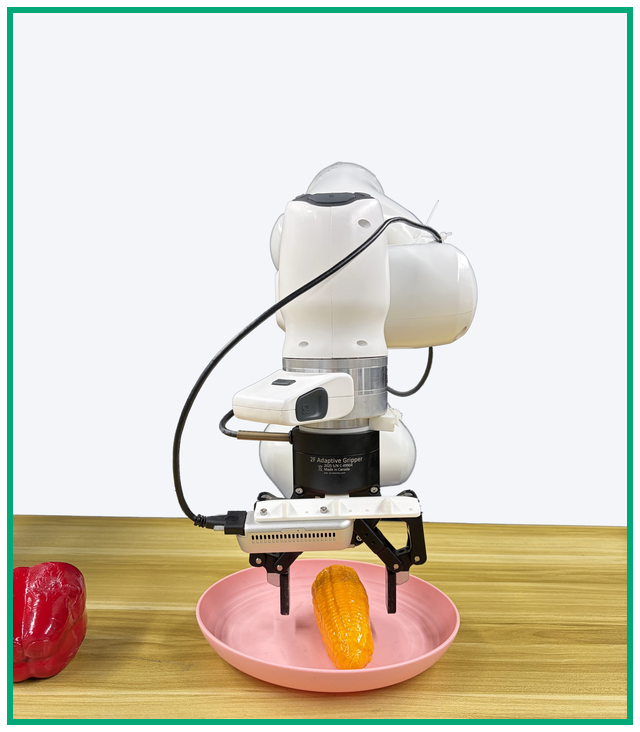}
\end{tabular}
\endgroup
\caption{\textbf{Qualitative rollouts of closed-loop verification and self-correction under Lento.} Top: on zero-shot VLABench, after an initial oblique approach misses the target book on a tight shelf, Lento retracts, reorients the gripper horizontally, and extracts the book cleanly. Bottom: on zero-shot physical Franka, after an off-center grasp misses the corn cob, Lento retracts empty-handed, shifts to center the gripper around the corn, lifts it cleanly, and places it onto the pink plate. Time progresses left to right, with green borders marking task completion.}
\label{fig:recovery_qual}
\end{figure}

\paragraph{Closed-Loop Verification and Self-Correction.} Imperfect grounding and 3D motion make physical execution errors inevitable, turning closed-loop self-correction into a decisive capability. The third column therefore reports \textbf{Recovered Success Rate}, the fraction of episodes in which an intermediate execution fails yet the policy adjusts and ultimately completes the task (Table~\ref{tab:app_recovery_proxy}). Zero-shot Base Qwen recovers in just 10.28\% of episodes, typically ignoring failed steps or repeating ineffective motions. By supervising authentic failure-to-recovery transitions, closed-loop trajectory SFT lifts Lento to 49.42\%. Notably, this surpasses GPT-6 Astra at 47.31\% using direct CoT-free inference. Figure~\ref{fig:recovery_qual} illustrates this online recovery across both zero-shot VLABench and physical Franka hardware. Taken together, strong semantic-spatial grounding and closed-loop self-correction compensate for residual single-step 3D motion errors, explaining why Lento matches or surpasses GPT-6 Astra at the full-task level.

\subsection{General Multimodal Capability Retention}
\label{sec:exp_general}

\begin{figure}[t]
\centering
\includegraphics[width=\linewidth]{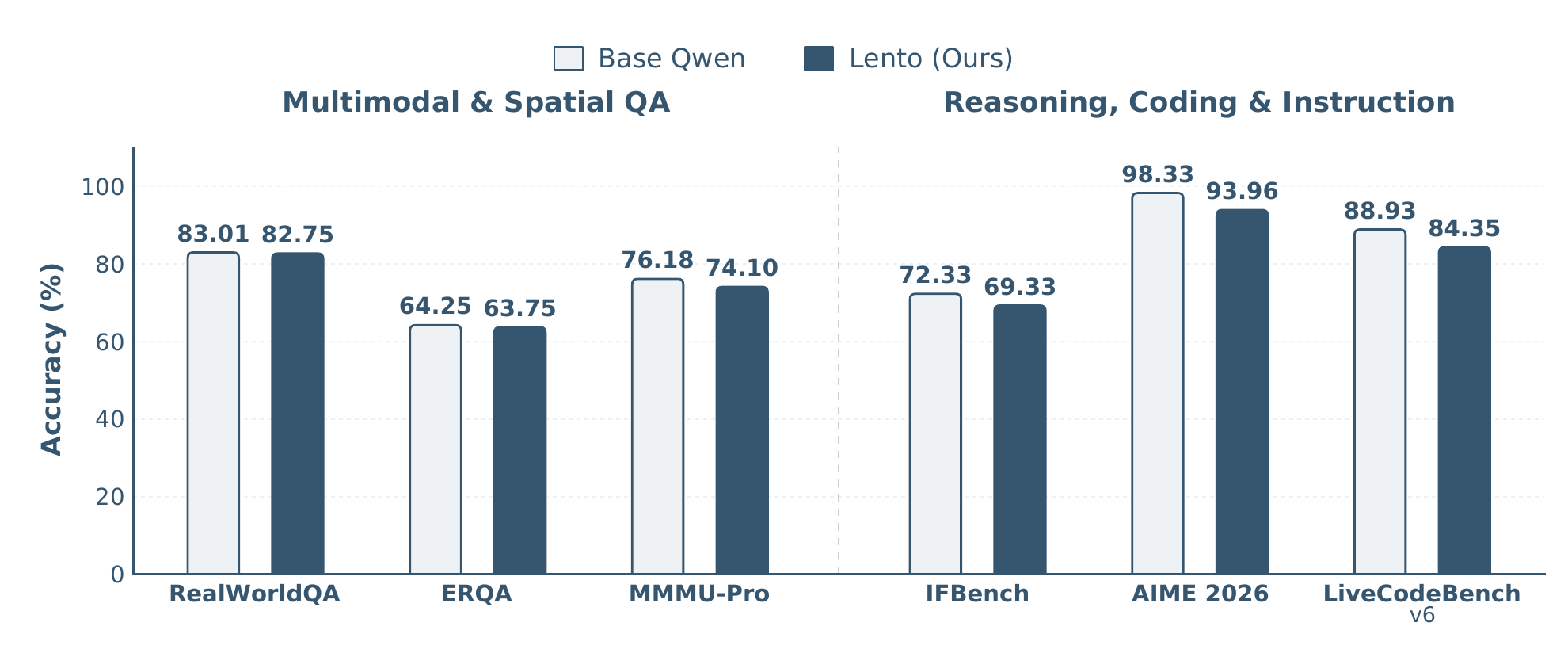}
\caption{\textbf{General multimodal and reasoning capability retention.} Comparison of Base Qwen and Lento across multimodal/spatial QA and reasoning, coding, and instruction-following benchmarks under standard thinking mode across all six suites. All scores report accuracy in \%, with evaluation protocols in Appendix~\ref{app:eval}.}
\label{fig:general_caps}
\end{figure}

While Lento closes much of the manipulation gap in simulation, fine-tuning a general-purpose VLM for robot control risks eroding its pretrained visual and world knowledge. To check for forgetting, Figure~\ref{fig:general_caps} compares Lento against Base Qwen across six general foundation benchmarks under Base Qwen's standard thinking mode, with protocol details in Appendix~\ref{app:eval}. Even though Lento is post-trained exclusively on CoT-free robot control trajectories, re-enabling thinking mode preserves its pretrained capabilities. On multimodal and spatial understanding benchmarks, namely RealWorldQA, ERQA, and MMMU-Pro, Lento nearly matches Base Qwen with negligible degradation. On reasoning, coding, and instruction-following suites, namely IFBench, AIME 2026, and LiveCodeBench v6, Lento retains strong thinking-mode reasoning, reaching 93.96\% on AIME 2026, with only a modest dip from shifting robot-control outputs toward CoT-free canonical Python cells. Preserving Base Qwen's visual and world knowledge alongside newly acquired manipulation capabilities lets Lento handle knowledge-intensive tasks on real robots, such as physical Sudoku and letter-block spelling in Section~\ref{sec:exp_sim2real} (Figure~\ref{fig:real_world_knowledge}).

\subsection{Real-Time Zero-Shot Physical Deployment}
\label{sec:exp_sim2real}

\begin{figure}[t]
\centering
\includegraphics[width=\linewidth]{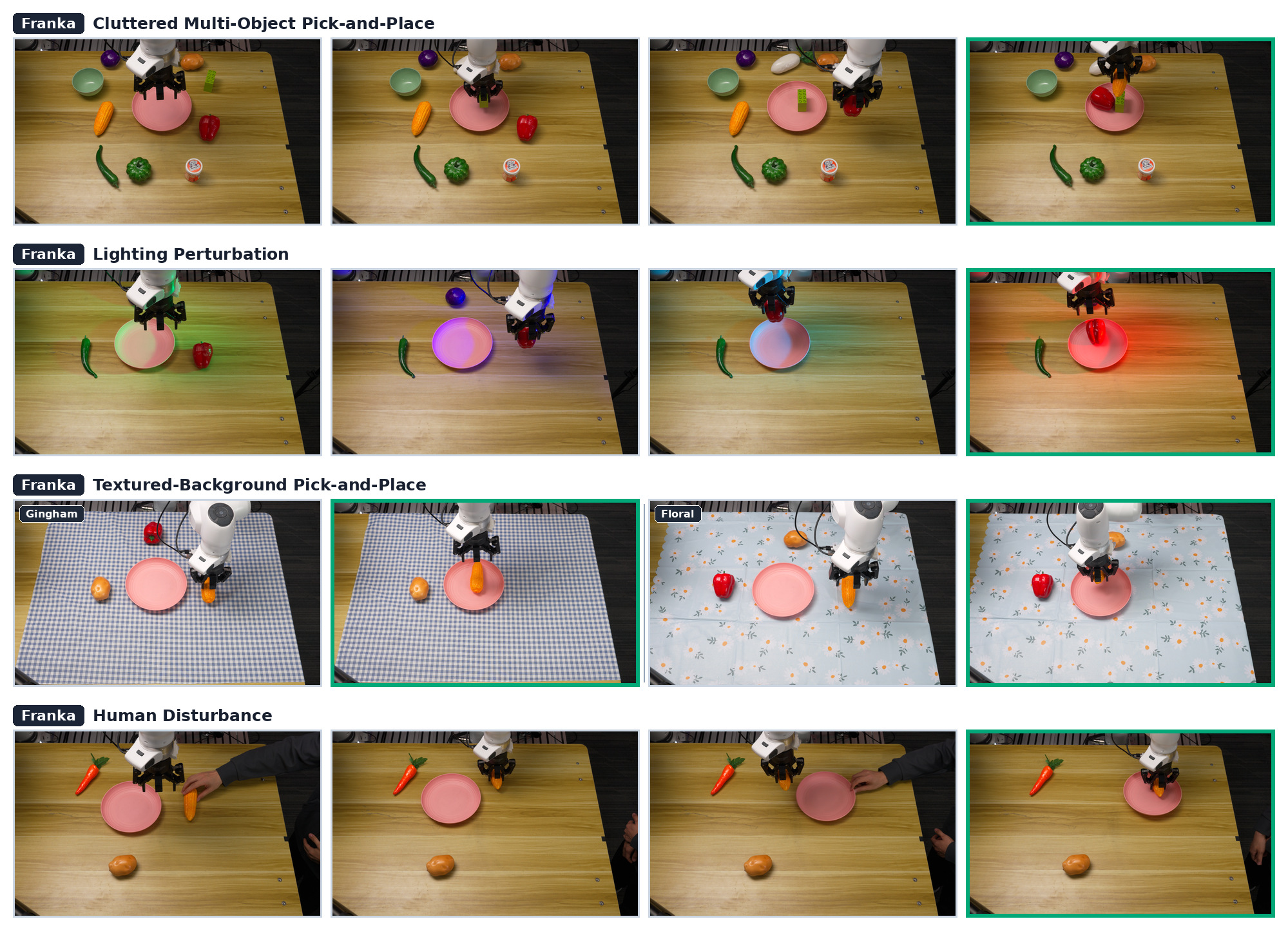}
\caption{\textbf{Zero-shot physical manipulation rollouts on Franka.} Overhead episodes executed strictly zero-shot from simulation weights under $\mathcal{I}^\star$, from top to bottom: (1)~cluttered multi-object pick-and-place extracting three target items onto the central plate, (2)~pick-and-place across dynamic green, purple, cyan, and red lighting perturbations, (3)~textured-background pick-and-place across two distinct surfaces, pairing gingham (left two frames) and floral-patterned (right two frames) tablecloths, and (4)~live human disturbance recovery as an operator relocates both the corn cob and the target plate mid-episode. Time progresses left to right within each rollout, with green borders marking task completion.}
\label{fig:real_zero_shot}
\end{figure}

Having verified simulation generalization and general knowledge retention, we deploy simulation-trained Lento directly zero-shot onto physical hardware without real-robot demonstrations or real-world fine-tuning. We conduct controlled quantitative benchmarks across four ten-episode tabletop suites on a single-arm Franka robot (Table~\ref{tab:real_world} and Figure~\ref{fig:real_zero_shot}), alongside zero-shot cross-embodiment rollouts on bimanual YAM ABC Box and bimanual ARX X5 (Appendix~\ref{app:real_world}). At runtime, Lento combines prefix context management, in-motion monitoring, and RUAInfer multi-model cloud serving, while cloud-edge overlap hides observation transport and perception behind arm settling as detailed in Section~\ref{sec:acceleration}.

\paragraph{Quantitative Physical Evaluation.} Table~\ref{tab:real_world} compares zero-shot Base Qwen and Lento at $\mathcal{I}^\star$ against unconstrained GPT-6 Astra on physical Franka across ten episodes per task. The benchmark spans four tabletop pick-and-place suites, with complete object layouts and command protocols detailed in Appendix~\ref{app:real_world}: Multi-Object instructs the robot to place specified items from five surrounding objects onto a central plate; Lighting Perturbation evaluates picking under five colored lighting shifts; Tablecloth Perturbation varies the workspace surface across bare wood, linen, and floral-patterned tablecloths; and Instruction Following probes relational target selection and spatial placement across two identical blocks and two colored plates. To isolate policy and perception efficiency from laboratory network jitter, we report network-excluded steady-state end-to-end (E2E) latency per action alongside mean episode time, which includes all planning, perception, and robot motion.

\begin{table}[t]
\centering
\caption{Zero-shot physical evaluation on single-arm Franka across four tabletop suites with ten episodes per task. Average reports the unweighted mean success rate across all four suites. E2E Lat.\ reports mean steady-state per-action latency excluding network upload jitter and each episode's initial warmup action, and Episode Time measures mean full-episode duration including physical robot motion, with timing protocols detailed in Appendix~\ref{app:real_world}.}
\label{tab:real_world}
{\small
\setlength{\tabcolsep}{5.5pt}
\setlength{\extrarowheight}{1.5pt}
\renewcommand{\arraystretch}{1.16}
\setlength{\aboverulesep}{0pt}
\setlength{\belowrulesep}{0pt}
\begin{tabularx}{\textwidth}{l*{7}{>{\centering\arraybackslash}X}}
\toprule
\textbf{Model} & \begin{tabular}[c]{@{}c@{}}\textbf{Multi-}\\\textbf{Object}\end{tabular} & \begin{tabular}[c]{@{}c@{}}\textbf{Lighting}\\\textbf{Perturb.}\end{tabular} & \begin{tabular}[c]{@{}c@{}}\textbf{Tablecloth}\\\textbf{Perturb.}\end{tabular} & \begin{tabular}[c]{@{}c@{}}\textbf{Instruction}\\\textbf{Follow.}\end{tabular} & \begin{tabular}[c]{@{}c@{}}\textbf{Average}\\\textbf{(\%)}\end{tabular} & \begin{tabular}[c]{@{}c@{}}\textbf{E2E Lat.}\\\textbf{(s)}\end{tabular} & \begin{tabular}[c]{@{}c@{}}\textbf{Episode}\\\textbf{Time (s)}\end{tabular} \\
\midrule
Base Qwen & 7/10 & 2/10 & 2/10 & 1/10 & 30.0 & 2.53 & 83.4 \\
\rowcolor{diffnewrow}
\textbf{Lento (Ours)} & 10/10 & 7/10 & 8/10 & 8/10 & 82.5 & \textbf{0.89} & \textbf{70.8} \\
GPT-6 Astra & 10/10 & 10/10 & 10/10 & 9/10 & \textbf{97.5} & 11.10 & 165.9 \\
\bottomrule
\end{tabularx}%
}
\end{table}

Across the four suites, simulation-only closed-loop SFT raises real-world success from 30.0\% for zero-shot Base Qwen to 82.5\% for Lento, a gain of 52.5 percentage points. Lento matches GPT-6 Astra at 10/10 on Multi-Object and remains reliable under visual and language shifts, reaching 8/10 on both Tablecloth Perturbation and Instruction Following and 7/10 on Lighting Perturbation. The gap over Base Qwen is sharpest on Instruction Following at 8/10 versus 1/10, where Base Qwen struggles to ground language goals accurately. Although proprietary GPT-6 Astra attains 97.5\% accuracy, Lento offers major real-time speed advantages. Excluding network upload jitter, Lento averages 0.89\,s per steady-state action with a 0.97\,s median, achieving a 12.5$\times$ mean and 7.9$\times$ median speedup over GPT-6 Astra at 11.10\,s mean and 7.71\,s median, while running 2.8$\times$ faster than Base Qwen at 2.53\,s mean. Even including physical arm motion, Lento completes episodes in 70.8\,s on average versus 165.9\,s for GPT-6 Astra, cutting episode time by 2.3$\times$. GPT-6 Astra avoids an even larger episode-time gap because its higher per-step execution success rate reduces retries and lets it finish tasks in fewer turns despite much slower per-action E2E latency. By contrast, Base Qwen's moderate episode time of 83.4\,s does not reflect fast task completion; instead, across its 70\% failed trials, it frequently repeats unproductive actions until hitting the step limit and terminating without finishing the task.

\paragraph{Qualitative Physical Rollouts.} Figure~\ref{fig:real_zero_shot} illustrates representative zero-shot rollouts on physical Franka under cluttered scenes, visual perturbations, and live human interference. Lento sequentially extracts multiple target objects onto the central plate in clutter, sustains pick-and-place across dynamic green, purple, cyan, and red illumination shifts, generalizes cleanly across both gingham and floral-patterned tablecloths, and adapts online when a human relocates both the corn cob and the target plate mid-episode.

\begin{figure}[!htbp]
\centering
\includegraphics[width=\linewidth]{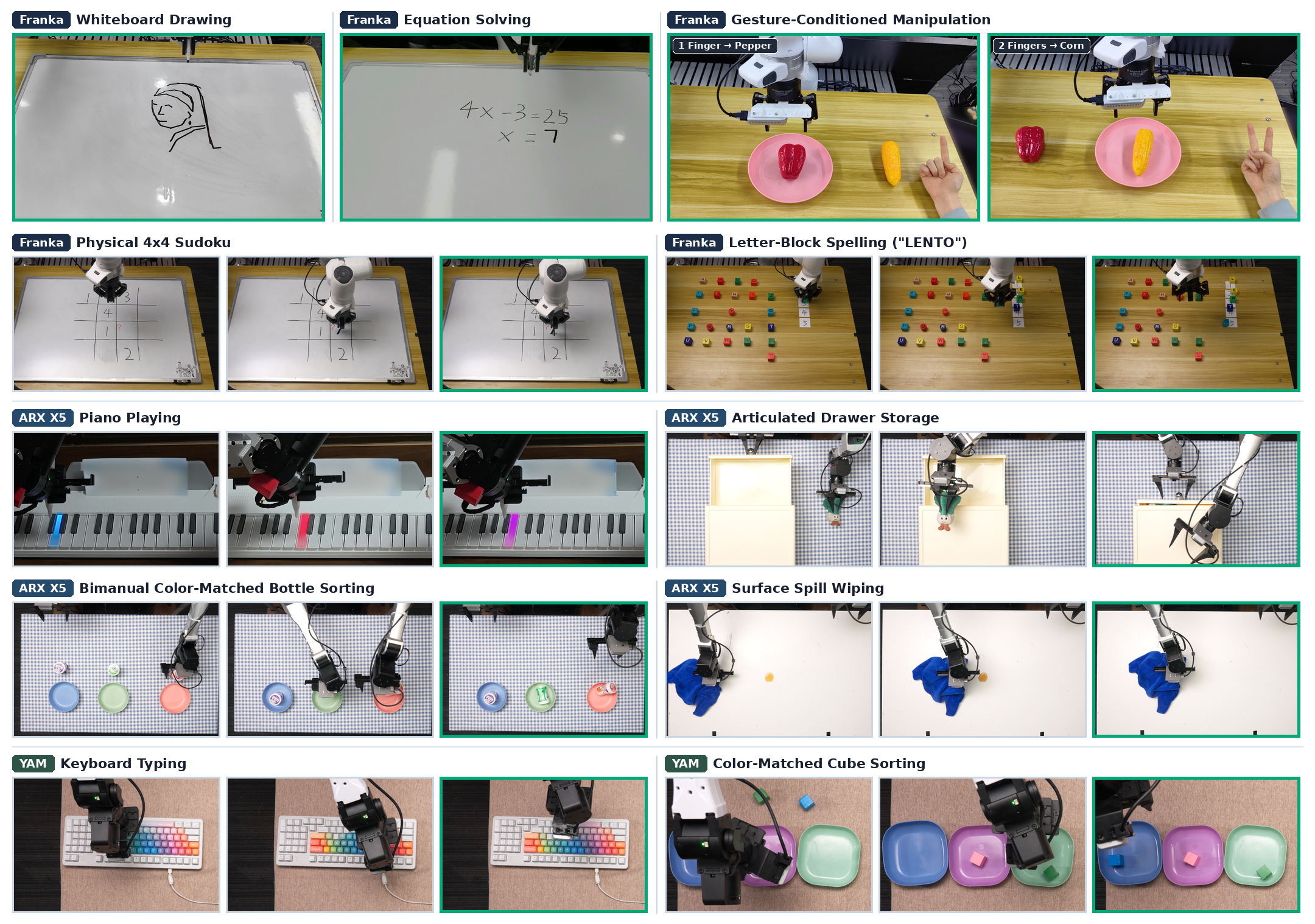}
\caption{\textbf{Open-ended world-knowledge and cross-embodiment zero-shot deployment across Franka, ARX X5, and YAM.} All eleven tasks run strictly zero-shot from simulation weights under $\mathcal{I}^\star$. \textbf{Franka (rows 1--2):} freehand whiteboard drawing (\textit{Girl with a Pearl Earring}), linear equation solving ($4x - 3 = 25 \rightarrow x = 7$), gesture-conditioned manipulation (counting extended human fingers to place the red bell pepper for one finger or the corn for two fingers once the hand exits the workspace), physical $4\times 4$ Sudoku, and letter-block spelling (\texttt{LENTO}). \textbf{ARX X5 (rows 3--4):} sequential piano playing, articulated drawer storage, bimanual color-matched bottle sorting, and deformable cloth spill wiping. \textbf{YAM (row 5):} mechanical keyboard typing and color-matched cube sorting. Time progresses left to right within each multi-frame rollout, with green borders marking task completion.}
\label{fig:real_world_knowledge}
\end{figure}

\paragraph{Open-Ended World-Knowledge and Cross-Embodiment Manipulation.} Lento's zero-shot transfer extends beyond tabletop pick-and-place to open-ended world-knowledge tasks and unseen bimanual embodiments absent from simulation training (Figure~\ref{fig:real_world_knowledge}). Combining continuous 3D stroke control from RoboPainter with Base Qwen's retained multimodal reasoning in Figure~\ref{fig:general_caps}, Lento sketches \textit{Girl with a Pearl Earring} on a whiteboard, solves handwritten linear equations ($4x - 3 = 25$) and physical $4\times 4$ Sudoku by writing the missing answers, spells \texttt{LENTO} from an \texttt{A}--\texttt{Z} block pool, and performs gesture-conditioned interaction by reading the extended human finger count (one finger for the red pepper, two for the corn) before executing the pick-and-place once the hand clears the workspace. Without any real-robot fine-tuning, the same checkpoint transfers directly to bimanual ARX X5 for piano playing, articulated drawer storage, color-matched bottle sorting, and cloth spill wiping, as well as to bimanual YAM for mechanical keyboard typing and color-matched cube sorting, with hardware details in Appendix~\ref{app:real_world}. In this way, a base model that previously could not control hardware turns general visual understanding directly into grounded closed-loop physical action. Next, Sections~\ref{sec:training} and~\ref{sec:acceleration} detail the simulation training pipeline and real-time serving architecture behind these results.

\section{Training Lento 1.0: Pure-Simulation Closed-Loop Trajectory SFT}
\label{sec:training}

Building on the three-capability diagnosis in Section~\ref{sec:anatomy}, this section details how we curate capability-aligned closed-loop supervision at the Min ARI $\mathcal{I}^\star$, train Lento's CoT-free Qwen3.8-27B policy purely in simulation, and validate each design choice through controlled ablations.

\subsection{Capability-Aligned Data Curation at the Min ARI}
\label{sec:online_sft}

Rather than training on idealized offline demonstrations or unconstrained coding scripts that suffer high learning variance in Eq.~\eqref{eq:approx_est}, we curate our training dataset $\mathcal{D}$ of roughly 6.6k simulator-verified closed-loop interaction trajectories in $\mathcal{I}^\star$ across the four seen benchmark sources, canonicalized from multi-turn simulation interactions of proprietary VLMs such as GPT-6 Astra~\citep{gpt6astra} and Claude Opus 5.5~\citep{claudeopus55} (detailed in Appendix~\ref{app:dataset}). To target each of the three core capabilities diagnosed in Section~\ref{sec:gap}, we structure supervision in $\mathcal{D}$ along three capability-aligned designs:

\paragraph{Semantic Query Parameterization for Grounding.} As diagnosed in Section~\ref{sec:gap}, general-purpose VLMs recognize scene objects yet struggle to map the current manipulation stage directly to precise pixel coordinates $\langle u, v \rangle$. For Lento, we decouple stage-level target selection from pixel regression by parameterizing grounded targets in $\mathcal{I}^\star$ as natural-language semantic queries routed through a frozen open-weight pointing model, MolmoPoint~\citep{deitke2025molmo} (detailed in Appendix~\ref{app:interface}):

\begin{tcbraster}[lentoraster]
  \begin{tcolorbox}[lentodiffold, title={Direct Pixel Supervision\hfill\extbadge{diffoldbg}{diffoldfg}{{\tiny\faTimes}~Naive SFT}}]
    \coderow{r = \robocall{move\_pose}(target=\{}
    \coderowold{\cind\cstr{\textbf{"point"}}: [u, v],}
    \coderow{\cind\cstr{"camera"}: \cstr{"agentview"}, ...}
    \coderow{\})}
  \end{tcolorbox}
  \begin{tcolorbox}[lentodiffnew, title={Semantic Query via MolmoPoint\hfill\extbadge{diffnewbg}{diffnewfg}{{\tiny\faCheck}~Lento}}]
    \coderow{r = \robocall{move\_pose}(target=\{}
    \coderownew{\cind\cstr{\textbf{"query"}}: \cstr{\textbf{"open top of yellow-white mug"}},}
    \coderow{\cind\cstr{"camera"}: \cstr{"agentview"}, ...}
    \coderow{\})}
    \coderow{\textcolor{codecmt}{\# internally: [u, v] = MolmoPoint(img, query)}}
  \end{tcolorbox}
\end{tcbraster}

This factorization lets Lento's 27B policy focus on deciding which object part or placement region the arm should move to next in natural language while delegating sub-object pixel pinpointing to MolmoPoint, eliminating the distractor and grasp-region mislocalizations shown in Figure~\ref{fig:grounding_qual}.

\paragraph{Canonicalized Relative Primitives for 3D Motion.} Behaviors such as contact-rich insertion, articulated pulling, and continuous stroke following admit no pointing shortcut. Instead, they require predicting physical 3D displacements directly from multi-view 2D RGB images and robot state, a capability that depends heavily on large-scale multimodal spatial pretraining~\citep{chen2024spatialvlm,yang2025thinkinginspace}. For SFT on a few thousand trajectories, we maximize 3D motion learnability by canonicalizing single-arm, bimanual, mobile base-torso, and continuous brush actions across $\mathcal{D}$ into uniform $\mathcal{I}^\star$ relative primitives (\texttt{move\_delta}, \texttt{move\_base}, and \texttt{move\_torso}), supporting coordinated bimanual stacking and mobile navigation as shown in Figure~\ref{fig:rel_motion_qual}. Stripping away unconstrained coding coordinate math curbs learning variance so finite data directly calibrates pretrained 2D visual representations into metric Cartesian displacements, while the remaining gap in Table~\ref{tab:capability_gap} reflects foundation-level spatial pretraining differences relative to large proprietary models such as GPT-6 Astra.

\paragraph{Supervising Closed-Loop Verification and Self-Correction.} As shown in Section~\ref{sec:gap}, zero-shot VLMs often assume scripted actions succeeded or repeat failed commands because standard demonstrations record only error-free executions. Even when offline demonstrations are compiled into $\mathcal{I}^\star$ primitives, they form nominal open-loop sequences without failure transitions. By contrast, our curated trajectories in $\mathcal{D}$ supervise how cells inspect structured execution receipts to verify step outcomes and trigger immediate recovery (such as advancing to grasp only upon verified motion completion or retracting when execution stalls), as contrasted below:

\begin{tcbraster}[lentoraster]
  \begin{tcolorbox}[lentodiffold, title={Open-Loop Offline Trajectory\hfill\extbadge{diffoldbg}{diffoldfg}{{\tiny\faTimes}~Naive SFT}}]
    \coderow{\robocall{ground}(query=\cstr{"rim of bowl"}, camera=\cstr{"wrist"})}
    \coderow{\robocall{move\_delta}(dxyz=[0.03, 0.00, -0.03], ...)}
    \coderow{\robocall{set\_gripper}(gripper=1, steps=30)}
    \coderow{\robocall{move\_delta}(dxyz=[0.00, 0.00, 0.10], ...)}
  \end{tcolorbox}
  \begin{tcolorbox}[lentodiffnew, title={Closed-Loop Trajectory\hfill\extbadge{diffnewbg}{diffnewfg}{{\tiny\faCheck}~Lento}}]
    \coderow{r = \robocall{move\_delta}(dxyz=[0.03, 0.00, -0.03])}
    \coderownew{\ckw{if} r[\cstr{"result"}][\cstr{"status"}] == \cstr{"completed"}:}
    \coderow{\cind r = \robocall{set\_gripper}(gripper=1, steps=30)}
    \coderownew{\ckw{else}:}
    \coderownew{\cind\robocall{move\_delta}(dxyz=[0.00, 0.00, 0.10])}
  \end{tcolorbox}
\end{tcbraster}

Unlike pipelines that train only on nominal demonstrations or mask out failed turns~\citep{fan2026captain}, retaining authentic failure-to-recovery transitions teaches Lento to detect execution discrepancies and self-correct across turns via SFT, as illustrated on zero-shot VLABench and physical Franka hardware in Figure~\ref{fig:recovery_qual}.

\subsection{Direct CoT-Free Training Objective and Recipe}
\label{sec:sft_recipe}

Prior RUAs emit verbose chain-of-thought deliberation before acting~\citep{tang2026pear,fan2026captain}, inflating output variance and turn-to-turn latency. While explicit CoT reasoning can aid open-ended long-horizon planning, semantic-spatial grounding, 3D relative motion, and feedback-driven recovery under $\mathcal{I}^\star$ can be internalized directly into forward passes for low-latency control while keeping the policy compatible with future RL and adaptive reasoning. Every turn in $\mathcal{D}$ therefore supervises only short, canonical Python cells with no prose commentary, and explicit CoT reasoning is disabled throughout training and deployment for direct CoT-free inference. Using the causal input context $h_t$ from Eq.~\eqref{eq:causal_context} and denoting the token sequence of the canonical Python cell as $a_t = (a_{t,1}, \dots, a_{t,\lvert a_t \rvert})$, we optimize $\pi_\theta$ over $\mathcal{D}$ by minimizing the per-cell normalized negative log-likelihood strictly over current Python cell tokens while masking system, observation, and history tokens:
\begin{equation}
\mathcal{L}_{\mathrm{SFT}}(\theta) = -\frac{1}{|\mathcal{D}|} \sum_{(h_t, a_t) \in \mathcal{D}} \frac{1}{|a_t|} \sum_{j=1}^{|a_t|} \log \pi_{\theta}\big(a_{t,j} \mid h_t, a_{t,<j}\big),
\label{eq:sft_loss}
\end{equation}
where $|\cdot|$ denotes the number of elements in a set or sequence. To preserve pretrained visual representations and general world knowledge (Figure~\ref{fig:general_caps}), we keep the vision encoder frozen and update Low-Rank Adaptation (LoRA) modules~\citep{hu2022lora} attached to language-model attention projections using AdamW with a linear-warmup cosine schedule. Full training hyperparameters and optimization details are provided in Appendix~\ref{app:training}.

\subsection{Controlled Training Ablations}
\label{sec:exp_analysis}

\begin{table}[t]
\centering
\caption{Controlled three-seed ablations on semantic query grounding, ARI complexity around $\mathcal{I}^\star$, and closed-loop supervision. All SFT rows train the Qwen backbone on matched LIBERO-only trajectories, while GPT-6 Astra's unconstrained coding reference rows reproduce Table~\ref{tab:main_results} and Single-Turn Open-Loop follows the Figure~\ref{fig:ari_ablation}a protocol over $\mathcal{I}^\star$ primitives with no multi-turn interaction.}
\label{tab:ablations}
{\small
\setlength{\tabcolsep}{6.5pt}
\setlength{\extrarowheight}{1.5pt}
\renewcommand{\arraystretch}{1.16}
\setlength{\aboverulesep}{0pt}
\setlength{\belowrulesep}{0pt}
\resizebox{\textwidth}{!}{%
\begin{tabular}{llccccc}
\toprule
\textbf{Model} & \textbf{Variant} & \textbf{LIBERO-130} & \textbf{LIBERO-Pro} & \textbf{RoboLab} & \textbf{VLABench} & \textbf{Avg.} \\
\midrule
\rowcolor{codehdrbg}
\multicolumn{7}{l}{\textbf{1. Semantic Query Grounding} {\footnotesize\textcolor{codecmt}{(Direct Pixel vs.\ Semantic Query at $\mathcal{I}^\star$)}}} \\
Lento & Direct Pixel $\langle u, v \rangle$ & 37.69 & 37.50 & 26.67 & 16.00 & 29.46 \\
\rowcolor{diffnewrow}
Lento (Ours) & Semantic Query + MolmoPoint & 76.80 & 76.20 & 35.00 & 16.00 & 51.00 \\
\midrule
\rowcolor{codehdrbg}
\multicolumn{7}{l}{\textbf{2. Minimal-Complete ARI Complexity} {\footnotesize\textcolor{codecmt}{(Unconstrained Coding vs.\ Minimal-Complete ARI $\mathcal{I}^\star$)}}} \\
GPT-6 Astra & Unconstrained Coding & 80.00 & 84.00 & 63.89 & 79.80 & 76.92 \\
GPT-6 Astra & Min ARI ($\mathcal{I}^\star$) & 77.00 & 81.25 & 61.00 & 80.00 & 74.81 \\
Qwen SFT & Unconstrained Coding & 31.54 & 23.75 & 20.00 & 22.50 & 24.45 \\
\rowcolor{diffnewrow}
Lento (Ours) & Min ARI ($\mathcal{I}^\star$) & 76.80 & 76.20 & 35.00 & 16.00 & 51.00 \\
\midrule
\rowcolor{codehdrbg}
\multicolumn{7}{l}{\textbf{3. Closed-Loop Data \& Interaction} {\footnotesize\textcolor{codecmt}{(Open-Loop vs.\ Closed-Loop Supervision)}}} \\
GPT-6 Astra & Single-Turn Open-Loop & 67.95 & 33.75 & 14.17 & 26.00 & 35.47 \\
GPT-6 Astra & Multi-Turn Closed-Loop & 80.00 & 84.00 & 63.89 & 79.80 & 76.92 \\
Lento & Offline Compiled Cells & 30.00 & 21.30 & 2.50 & 2.50 & 14.08 \\
\rowcolor{diffnewrow}
Lento (Ours) & Closed-Loop Trajectory SFT & 76.80 & 76.20 & 35.00 & 16.00 & 51.00 \\
\bottomrule
\end{tabular}%
}
}
\end{table}

Table~\ref{tab:ablations} isolates how our three training choices drive Lento's generalization and empirically verifies the inverted-U effect predicted by Eq.~\eqref{eq:approx_est}. To keep every ablation strictly controlled across grounding, interface complexity, and trajectory supervision, all Lento and Qwen SFT variants in Table~\ref{tab:ablations} are fine-tuned solely on matched LIBERO data rather than the full multi-environment corpus used in Table~\ref{tab:main_results}.

\paragraph{Ablation 1: Semantic Query Grounding.} Predicting raw 2D pixel coordinates directly from a VLM conflates high-level target selection with low-level spatial regression. Group~1 of Table~\ref{tab:ablations} compares direct pixel supervision against routing natural-language queries through MolmoPoint under the same $\mathcal{I}^\star$ interface. Decoupling semantic intent from pixel localization raises the four-suite average from 29.46\% to 51.00\%, with consistent gains across in-distribution, perturbed, and unseen scenes. This confirms that semantic target abstraction is key to robust semantic-spatial grounding under finite SFT data.

\paragraph{Ablation 2: Operating at the Min ARI $\mathcal{I}^\star$.} Beyond grounding, interface expressivity directly governs finite-data learnability on the right side of the inverted-U curve in Figure~\ref{fig:intro_inverted_u}. Group~2 compares unconstrained coding against the Min ARI $\mathcal{I}^\star$ across both zero-shot GPT-6 Astra and compact Qwen SFT trained on matched LIBERO trajectories. While GPT-6 Astra performs similarly under both interfaces at 76.92\% versus 74.81\% on average, unconstrained coding severely hurts compact-model SFT at 24.45\% because competing code realizations inflate learning variance. Canonicalizing the exact same supervision into $\mathcal{I}^\star$ more than doubles the four-suite average to 51.00\%, validating that minimal-complete interfaces unlock finite-data generalization for compact VLMs. Notably, all LIBERO-only SFT variants remain at or below 22.50\% on four-camera VLABench, whereas training on our full four-source multi-embodiment corpus raises Lento to 71.00\% in Table~\ref{tab:main_results}, highlighting the role of multi-embodiment diversity in cross-simulator 3D transfer.

\paragraph{Ablation 3: Closed-Loop Self-Correction Supervision.} Even with strong grounding and a Min ARI, real manipulation routinely deviates from nominal trajectories, making closed-loop self-correction indispensable. Group~3 examines this from both inference and supervision angles. At inference time, restricting GPT-6 Astra to a single open-loop output over $\mathcal{I}^\star$ cuts its four-suite average from 76.92\% to 35.47\%, showing that multi-turn feedback is essential even for frontier models. At training time, compiling official simulator demonstrations into nominal open-loop $\mathcal{I}^\star$ cells (Offline Compiled Cells), detailed in Appendix~\ref{app:offline_baseline}, leaves Lento at just 14.08\% on average and nearly eliminates zero-shot transfer. Supervising authentic failure-to-recovery transitions lifts the four-suite average to 51.00\%, confirming that policies must practice recovery during SFT to handle execution errors online.

\section{Serving Lento 1.0: Real-Time Closed-Loop Execution with RUAInfer}
\label{sec:acceleration}

\begin{figure}[!htbp]
\centering
\includegraphics[width=\linewidth]{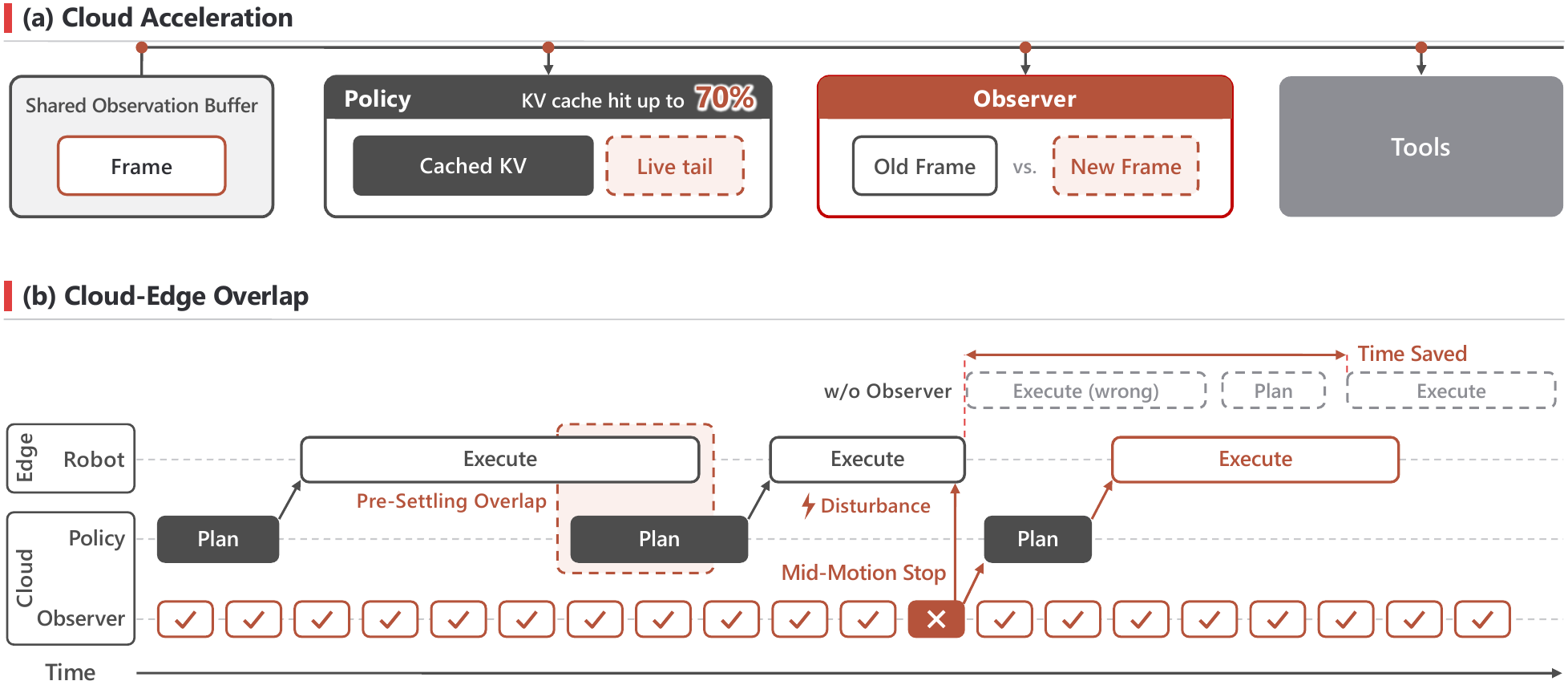}
\caption{\textbf{Overview of RUAInfer.}
\textbf{(a) Cloud Acceleration:} each incoming camera frame enters a shared observation buffer once and is read in place across three co-located cloud components. The VLM \textbf{Policy} pairs a reusable cached KV prefix with a replaceable live tail for up to a $70\%$ KV cache hit rate. Meanwhile, the weight-sharing \textbf{Observer} contrasts an old frame against a new frame without episode history, and perception \textbf{Tools} execute co-located on the cloud.
\textbf{(b) Cloud-Edge Overlap:} across the robot \textbf{Edge} and \textbf{Cloud}, pre-settling overlap runs the next \textbf{Policy} planning step concurrently with ongoing robot execution. In parallel, continuous \textbf{Observer} checks for in-motion monitoring catch physical disturbances and trigger an immediate mid-motion stop for fast replanning, saving recovery time over blind execution without the Observer.}
\label{fig:async_arch}
\end{figure}

Lento internalizes semantic-spatial grounding, 3D relative motion, and closed-loop self-correction at $\mathcal{I}^\star$ without explicit CoT, emitting canonical Python cells with a median length of 54 to 97 tokens per turn on discrete manipulation and 80 tokens overall (Appendix~\ref{app:dataset}). Turning these short outputs into real-time physical control still requires a low-latency runtime. We therefore build \textbf{RUAInfer}, an embodied serving and execution system illustrated in Figure~\ref{fig:async_arch}.

On real hardware, responsive closed-loop control faces two runtime demands. Between actions, the system must minimize inter-action latency from the end of one motion to the start of the next. During execution, it must also react promptly to unexpected physical disturbances. RUAInfer addresses both demands across two coordinated layers. First, cloud acceleration in Section~\ref{sec:multi_role} jointly accelerates policy generation, in-motion monitoring, and visual perception on the cloud through mid-motion stops, prefix context management, and multi-model co-acceleration. Second, cloud-edge overlap in Section~\ref{sec:cloud_edge} streamlines robot-cloud communication via pre-settling overlap to reduce waiting time between actions.

\subsection{Cloud Acceleration}
\label{sec:multi_role}

As shown in Figure~\ref{fig:async_arch}(a), closed-loop execution involves three cloud components: the \textbf{Policy}, namely Lento's VLM policy for action generation; the \textbf{Observer}, which reuses the same VLM weights to monitor ongoing motion; and \textbf{Tools} for visual perception~\citep{deitke2025molmo,zhai2023siglip,tschannen2025siglip2}. RUAInfer jointly accelerates these three components on the cloud through in-motion monitoring, prefix context management, and multi-model co-acceleration.

\subsubsection{Observer Co-Execution and Mid-Motion Stops}
\label{sec:observer}

While the Policy plans between actions, physical disturbances such as object slip or target shifts can occur mid-trajectory. To monitor execution without deploying a separate model, the Observer runs concurrently during arm motion by sharing Lento's resident 27B VLM weights and reading live frames from the shared observation buffer. Active checks finish in \textbf{172.4\,ms} in simulation and \textbf{416.8\,ms} on physical Franka hardware, hiding over \textbf{98\%} of monitoring compute behind robot motion (Table~\ref{tab:observer_ablation}, Appendix~\ref{app:observer_details}). When a disturbance is detected, RUAInfer triggers an immediate mid-motion stop as shown in Figure~\ref{fig:async_arch}(b), halting the active motion and returning an interrupted receipt so the Policy can replan right away.

We evaluate this design under continuous physical drift on LIBERO-Dynamic~\citep{ren2026liberodynamic}, where objects move at $0.03\,\text{m/s}$ while physics advances in real time during inference. Table~\ref{tab:libero_dynamic} reports results across all 40 tasks. Even without the Observer, accelerating Lento with RUAInfer cuts cumulative LLM time by roughly an order of magnitude over GPT-6 Astra and long-CoT PEAR-27B, raising overall success from 36.7\% and 41.3\% to 44.2\% because targets drift far less during planning. Enabling the Observer adds another 5.0 percentage points to reach \textbf{49.2\%} overall, led by Goal tasks rising from 50.0\% to 63.3\%, as mid-motion stops cut off stale trajectories early and reduce episode time to 194.9\,s.

\begin{table}[t]
\centering
\caption{Closed-loop evaluation of in-motion monitoring on LIBERO-Dynamic~\citep{ren2026liberodynamic} across 40 tasks with continuous $0.03\,\text{m/s}$ object drift, where simulated physics keeps advancing in real time while the policy runs inference. Local 27B systems run on a single NVIDIA B300.}
\label{tab:libero_dynamic}
{\small
\setlength{\tabcolsep}{5.2pt}
\setlength{\extrarowheight}{1.5pt}
\renewcommand{\arraystretch}{1.16}
\setlength{\aboverulesep}{0pt}
\setlength{\belowrulesep}{0pt}
\resizebox{\textwidth}{!}{%
\begin{tabular}{lccccccc}
\toprule
 & \multicolumn{5}{c}{\textbf{Dynamic Task Success Rate (\%)}} &
 \multicolumn{2}{c}{\textbf{Episode Efficiency}} \\
\cmidrule(lr){2-6}\cmidrule(lr){7-8}
\textbf{System} & Spatial & Object & Goal & Long &
  Overall & LLM Time (s) & Episode Time (s) \\
\midrule
PEAR-27B (No Observer) & \textbf{40.0} & 46.7 & 43.3 & 16.7 &
  $36.7 \pm 9.5$ & 249.8 & 468.8 \\
GPT-6 Astra (No Observer) & 25.0 & 65.0 & 50.0 & 25.0 &
  $41.3 \pm 8.8$ & 199.3 & 1,336.2 \\
Lento + RUAInfer (No Observer) & 26.7 & 66.7 & 50.0 & \textbf{33.3} &
  $44.2 \pm 2.9$ & 23.5 & 207.6 \\
\rowcolor{diffnewrow}
\textbf{Lento + RUAInfer (w/ Observer)} & 30.0 & \textbf{70.0} &
  \textbf{63.3} & \textbf{33.3} & \textbf{49.2 $\pm$ 5.8} &
  \textbf{22.6} & \textbf{194.9} \\
\bottomrule
\end{tabular}%
}
}
\end{table}

We further validate in-motion monitoring on physical Franka hardware under live human disturbances across ten episodes (Table~\ref{tab:real_dynamic}). In each trial, the robot picks a corn cob placed to the left of a red plate and places it inside the plate while an operator applies five mid-episode disturbances twice each, namely shifting the corn backward or forward during approach, shifting the plate left or backward during transport, and removing the placed corn back to the left of the plate, with complete setup details and motion telemetry in Appendix~\ref{app:observer_details}. Both configurations recover to 8/10 success via closed-loop replanning, while enabling the Observer and mid-motion stops cuts edge-to-action median E2E latency (including robot-cloud network transport) from 2.03\,s to \textbf{1.74\,s} and reduces mean episode time from 88.3\,s to \textbf{78.9\,s} by aborting stale trajectories early and trimming wasted arm travel.

\begin{table}[t]
\centering
\caption{Physical Franka evaluation under live human disturbances across ten episodes spanning five mid-episode perturbation types. We compare Lento under RUAInfer without versus with the Observer (in-motion monitoring) and mid-motion stops, reporting task success rate, median per-action edge-to-action E2E latency (including robot-cloud network transport) across steady-state actions, and mean episode time, with complete protocol and motion telemetry in Appendix~\ref{app:observer_details}.}
\label{tab:real_dynamic}
{\small
\setlength{\tabcolsep}{8.0pt}
\setlength{\extrarowheight}{1.5pt}
\renewcommand{\arraystretch}{1.16}
\setlength{\aboverulesep}{0pt}
\setlength{\belowrulesep}{0pt}
\begin{tabularx}{\textwidth}{l>{\centering\arraybackslash}X>{\centering\arraybackslash}X>{\centering\arraybackslash}X}
\toprule
\textbf{Configuration} & \textbf{Success Rate} & \textbf{Median Edge-to-Action E2E (s)} & \textbf{Episode Time (s)} \\
\midrule
Lento + RUAInfer (No Observer) & 8/10 (80.0\%) & 2.03 & 88.3 \\
\rowcolor{diffnewrow}
\textbf{Lento + RUAInfer (w/ Observer)} & 8/10 (80.0\%) & \textbf{1.74} & \textbf{78.9} \\
\bottomrule
\end{tabularx}%
}
\end{table}

\subsubsection{Prefix Context Management}
\label{sec:context}

Co-executing the Policy and Observer on shared VLM weights requires distinct context structures. Conventional multi-turn agents interleave past images, states, Python cells, and execution receipts across turns~\citep{yao2023react,qin2025uitars}, causing visual tokens and KV cache memory to grow linearly with episode horizon. Feeding that growing history into mid-motion checks would both slow down the Observer and pollute the Policy's KV cache. RUAInfer therefore decouples their context layouts in Figure~\ref{fig:async_arch}(a).

\paragraph{Policy: Historical Frame Pruning and Prefix Context Management.}
In closed-loop manipulation, historical images and intermediate states become redundant once live camera views are available. Lento keeps only the latest images $o_t^{\mathrm{img}}$ and current state $s_t$, pairing canonical prior Python cells and execution receipts $\{(a_k, r_k)\}_{k=1}^{t-1}$ with a compact semantic map maintained by FastSAM-x + SigLIP2~\citep{zhai2023siglip,tschannen2025siglip2} (Appendix~\ref{app:context_details}). To drop old frames without breaking KV cache reuse, RUAInfer splits the policy context $h_t$ into an append-only cached KV prefix and a replaceable live tail~\citep{kwon2023vllm,zheng2024sglang,gim2024promptcache}:
\begin{equation}
h_t = \Big[\; \underbrace{\ell \;\|\; (a_1, r_1) \;\|\; \cdots \;\|\; (a_{t-1},
r_{t-1})}_{\text{cached KV}} \;\Big\|\; \underbrace{s_t \;\|\;
o_t^{\mathrm{img}}}_{\text{live tail}} \;\Big].
\label{eq:context_split}
\end{equation}
Each turn appends only the latest cell and execution receipt to the cached KV prefix while replacing the live tail with $(s_t, o_t^{\mathrm{img}})$~\citep{zheng2024sglang,gao2024cachedattention}, sustaining up to a $70\%$ KV cache hit rate within a bounded context (Appendix~\ref{app:context_details}).

\paragraph{Observer: History-Free Pairwise Contrast.}
Judging whether an ongoing motion has encountered a physical disturbance requires no trajectory history. The Observer drops episode history altogether and contrasts only a pre-motion reference old frame against the live new frame (Figure~\ref{fig:async_arch}(a); Appendix~\ref{app:context_details}), keeping per-check cost constant without touching the Policy's KV cache.

\subsubsection{Multi-Model Co-Acceleration}
\label{sec:serving}

With role execution and context layouts decoupled, each closed-loop turn still spans the 27B VLM alongside perception tools such as MolmoPoint~\citep{deitke2025molmo} and FastSAM-x + SigLIP2. Serving these models as isolated endpoints repeatedly serializes camera frames across processes and causes GPU contention. RUAInfer jointly accelerates all three cloud components through four mechanisms, with hardware details in Appendix~\ref{app:gpu_details}:
\begin{itemize}
\item \textbf{Shared Observation.} Incoming camera frames enter a shared observation buffer once (Figure~\ref{fig:async_arch}(a)), allowing the Policy, Observer, and perception tools to read the same observation in place without repeated decoding or serialization.
\item \textbf{Pooled, Contention-Free Co-Residence.} The Observer shares the Policy's resident VLM weights while lightweight perception modules are pooled into a unified vLLM~\citep{kwon2023vllm} runtime, avoiding duplicate memory overhead and multi-process GPU contention.
\item \textbf{Vision-Preserving Short-Action Decoding.} RUAInfer preserves full vision encoder precision for accurate 3D grounding while accelerating language decoding with low-bit quantization and early termination once a Python code block closes.
\item \textbf{Structured Speculation over Bounded Context.} Canonical Python cells and fixed coordinate schemas enable high-acceptance speculative decoding~\citep{leviathan2023fast}, while prefix context management from Section~\ref{sec:context} keeps prefill and KV bandwidth tightly bounded.
\end{itemize}

\begin{figure}[t]
\centering
\includegraphics[width=\linewidth]{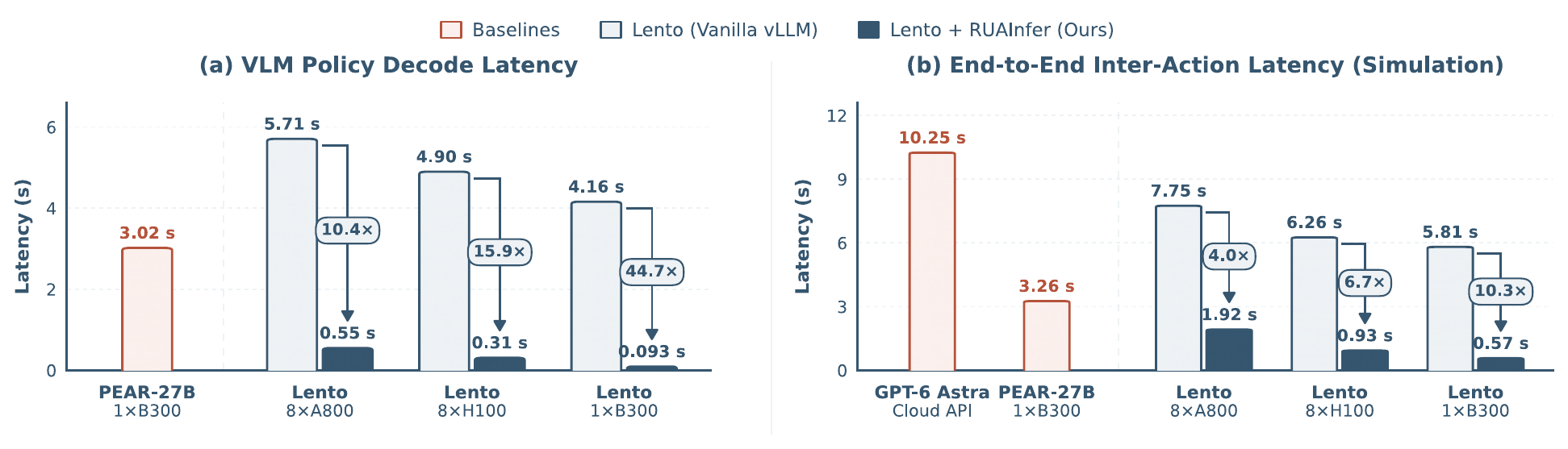}
\caption{\textbf{VLM Policy Decode and Simulation End-to-End Inter-Action Latency Across Serving Stacks.} Evaluated on multi-turn closed-loop LIBERO-10 episodes across $8\times\text{A800}$, $8\times\text{H100}$, and $1\times\text{B300}$, excluding simulated robot motion time. (a)~Median per-turn VLM policy decode latency comparing Lento under RUAInfer against vanilla vLLM serving and long-CoT PEAR-27B~\citep{tang2026pear} on the same Qwen3.8-27B backbone. (b)~Median end-to-end inter-action latency from the completion of one action to the start of the next across Lento, PEAR-27B, and GPT-6 Astra~\citep{gpt6astra}.}
\label{fig:serving_perf}
\end{figure}

Figure~\ref{fig:serving_perf} compares median VLM policy decode time and simulation inter-action latency across $8\times\text{A800}$, $8\times\text{H100}$, and $1\times\text{B300}$ GPUs prior to the cloud-edge overlap in Section~\ref{sec:cloud_edge}. RUAInfer reaches sub-second inter-action latency at $0.93\,\text{s}$ on $8\times\text{H100}$ and $0.57\,\text{s}$ on $1\times\text{B300}$, highlighting two advantages over prior RUAs. First, unlike cloud-hosted GPT-6 Astra~\citep{gpt6astra}, co-locating policy and perception cuts end-to-end latency from $10.25\,\text{s}$ to $0.57\,\text{s}$ for an \textbf{18.1$\times$} speedup, while outperforming vanilla vLLM at $5.81\,\text{s}$ by \textbf{10.3$\times$}. Second, even when PEAR-27B~\citep{tang2026pear} is locally accelerated on the same Qwen3.8-27B backbone, its long CoT traces and unpruned visual histories still bottleneck decoding and KV bandwidth at $3.26\,\text{s}$. Pairing short structured outputs and a bounded context with multi-model co-acceleration cuts median end-to-end latency by \textbf{5.7$\times$} on a single B300.

\subsection{Cloud-Edge Acceleration}
\label{sec:cloud_edge}

Sub-second cloud acceleration from Section~\ref{sec:multi_role} removes the server-side compute bottleneck, yet physical deployment spans a robot edge workstation and a remote cloud GPU cluster. Waiting for the arm to stop completely before uploading camera frames and running cloud perception adds a $1{,}380\,\text{ms}$ ($1.38\,\text{s}$) pause between consecutive actions on physical Franka hardware.

To hide this transport and perception delay, RUAInfer pairs compact binary framing with pre-settling overlap and pre-warmed perception, as shown in Figure~\ref{fig:async_arch}(b) and detailed in Appendix~\ref{app:cloud_edge_details}. As an active motion enters its terminal settling phase, the robot edge streams an early camera preview to the cloud. Upon preview arrival, RUAInfer pre-encodes visual features and pre-warms perception tools in the background while the arm finishes settling. Once the arm stops, the edge sends only its compact final pose, so target localization and policy planning run immediately on pre-warmed features without waiting on image encoding. As summarized in Table~\ref{tab:cloud_edge}, this cloud-edge overlap cuts observation-to-policy wait on physical Franka hardware from $1{,}380\,\text{ms}$ to \textbf{97\,ms}, delivering a \textbf{14.2$\times$} speedup.

\begin{table}[t]
\centering
\caption{Physical Franka cloud-edge transport comparison between synchronous post-stop uploads and pre-settling overlap. We report when observation upload and perception run alongside the resulting observation-to-policy wait before cloud policy inference begins.}
\label{tab:cloud_edge}
{\small
\setlength{\tabcolsep}{10.0pt}
\setlength{\extrarowheight}{1.5pt}
\renewcommand{\arraystretch}{1.16}
\setlength{\aboverulesep}{0pt}
\setlength{\belowrulesep}{0pt}
\resizebox{\textwidth}{!}{%
\begin{tabular}{lcc}
\toprule
\textbf{Transport Mode} & \textbf{Observation Upload \& Perception} & \textbf{Observation-to-Policy Wait (ms)} \\
\midrule
Synchronous Post-Stop & After arm stops (serial) & 1,380 \\
\rowcolor{diffnewrow}
\textbf{Pre-Settling Overlap (Ours)} & \textbf{During arm settling (overlapped)} & \textbf{97} \\
\bottomrule
\end{tabular}%
}
}
\end{table}

\section{Limitations and Future Outlook}
\label{sec:limitations}

We have presented Lento, an open-weight real-time RUA built by balancing
approximation bias and learning variance at a Minimal-Complete ARI (Min ARI,
$\mathcal{I}^\star$), internalizing semantic-spatial grounding, 3D relative
motion, and closed-loop self-correction without explicit
CoT, and co-designing prefix context management with RUAInfer
multi-model cloud serving and cloud-edge overlap. While Lento
establishes the first RUA meeting both the generalization and latency demands of
practical physical deployment, several important limitations point toward future
research:

\paragraph{Dexterous, Deformable, and Force-Sensitive Manipulation.} Our Min ARI
$\mathcal{I}^\star$ targets parallel-jaw gripper embodiments
across single-arm, bimanual, and mobile platforms using kinematic pose and
displacement primitives. Tasks involving multi-fingered dexterous hands,
high-speed dynamic catching, deformable cloth or cable shaping, and compliant
force-feedback assembly would re-introduce approximation bias under purely
kinematic primitives, motivating extending our bias--variance interface
contraction methodology to hybrid impedance or tactile-conditioned interfaces.

\paragraph{Fine-Grained 3D Contact Alignment and Autonomous Self-Improvement.}
As shown by our capability-level evaluation in Table~\ref{tab:capability_gap}
and ablations, CoT-free closed-loop trajectory SFT brings semantic-spatial grounding and
closed-loop self-correction close to cloud frontier agents, whereas 3D relative motion
and fine-grained contact alignment remain the primary residual gap. Because
$\mathcal{I}^\star$ already bounds the action space and accelerates closed-loop
rollouts by over an order of magnitude, pairing Lento initialization with
lightweight outcome-driven online RL inside $\mathcal{I}^\star$ is a natural
next step. More broadly, as model scale, data volume $N$, or online RL budgets
grow, the learning-variance constraint in Eq.~\eqref{eq:approx_est} relaxes,
allowing future systems to revisit richer interfaces along the bias-variance
spectrum.

\paragraph{Global Cross-Role Scheduling and On-Robot Compute.} Finally, our
current deployment hosts Lento's RUAInfer inference roles on cloud GPUs linked
to the robot workstation via cloud-edge overlap. Although
pre-settling overlap hides wide-area
transport and perception overhead over wired or stable wireless links, operating
in bandwidth-constrained field environments or pairing VLM policies with
high-frequency reactive VLA controllers motivates bringing inference closer to
the robot. Because RUAInfer already decouples logical inference roles (including
reserved reactive VLA actor slots) across cloud backends (vLLM, SGLang) and
on-robot inference engines (Strata9) over a shared session and telemetry plane,
extending RUAInfer to SLO-aware cross-role priority preemption (reactive VLA
actor $>$ Observer $>$ MolmoPoint $>$ VLM policy) and compressing
$\mathcal{I}^\star$'s capabilities onto onboard robot compute are natural next
steps.

\section{Related Work}
\label{sec:related_work}

Lento builds on recent progress in agentic robot control, multimodal agent training, and low-latency LLM serving. Below, we situate our work relative to RUA frameworks, RUA training paradigms, and multi-model embodied inference serving.

\paragraph{Robot-Use Agent Frameworks.}
RUAs leverage VLMs to interpret visual scenes and command robots through structured tools and code~\citep{isola2026rua}, complementing end-to-end VLAs that map observations directly to low-level actions~\citep{zitkovich2023rt2,kim2025openvla,zawalski2025ecot,black2025pi05}. Early systems explored code generation and visual prompting for manipulation, exemplified by Code as Policies~\citep{liang2023code} and PIVOT~\citep{nasiriany2024pivot}. Recent frameworks equip frontier or general VLMs such as GPT-6 Astra~\citep{gpt6astra} with perception modules, motion primitives, action rehearsal, native ROS 2 workspaces, and reusable skill libraries, including Harness VLA~\citep{zhang2026harnessvla}, PyRUA-Lean~\citep{si2026pyrualean}, ASPIRE~\citep{lu2026aspire}, GaP~\citep{chen2026gap}, ENPIRE~\citep{xiao2026enpire}, WAA~\citep{zhang2026waa}, MotorMind~\citep{li2026motormind}, and OpenRUA~\citep{chu2026openrua}. These expressive toolkits, skill libraries, and coding workspaces are well suited to frontier-scale models or online RL regimes. Viewed through our bias-variance analysis in Section~\ref{sec:anatomy}, however, under our target setting of training a compact, CoT-free open-weight model from fixed data for low-latency control, expanding interfaces beyond $\mathcal{I}^\star$ adds negligible ceiling gain while inflating learning variance and runtime latency.

\paragraph{Training Robot-Use Agents.}
Training open-weight RUAs has recently emerged alongside harness engineering, drawing inspiration from SFT and RL pipelines developed for computer-use agents (CUAs)~\citep{wu2025osatlas,qin2025uitars,bai2024digirl,qi2025webrl,wang2025uitars2}. Recent robotics efforts investigate supervised learning over textual action formats~\citep{yi2026vlmsnativeactionmodels}, trajectory SFT followed by RL on frontier harness rollouts~\citep{liu2026guava,fan2026captain,pikus2026zap}, and multi-turn RL directly from simulated or synthesized environment rewards~\citep{tang2026pear,hu2026roma}. These works reflect distinct bias-variance trade-offs across the interface and training design space, often pairing pre-specified interfaces with explicit CoT or multi-turn RL. Complementary to these efforts, Lento operates directly at the Min ARI ($\mathcal{I}^\star$), internalizing all three core manipulation capabilities without explicit CoT at high sample efficiency, and pairs this concise policy with RUAInfer's cloud and cloud-edge acceleration for real-time physical deployment.

\paragraph{Multi-Model and Embodied Inference Serving.}
High-throughput LLM engines such as vLLM~\citep{kwon2023vllm} and SGLang~\citep{zheng2024sglang}, paired with prefix KV caching~\citep{gim2024promptcache,gao2024cachedattention} and speculative decoding~\citep{leviathan2023fast}, substantially accelerate standalone request-response generation. In robotics, PEAR~\citep{tang2026pear} speeds up single-model long-CoT decoding on Blackwell GPUs via a persistent decode megakernel and Four-Over-Six NVFP4 quantization~\citep{cook2025fouroversix}. Yet physical closed-loop RUAs face system-wide bottlenecks beyond single-model token decoding. On the cloud, each turn coordinates a VLM policy with auxiliary perception models over multi-turn histories while monitoring ongoing motion for unexpected physical disturbances~\citep{ren2026liberodynamic}. Across the robot-cloud link, synchronous post-stop frame uploads and image encoding further stall transitions between actions. RUAInfer addresses both layers jointly. On the cloud, it co-accelerates the VLM policy, a weight-sharing Observer for in-motion monitoring with mid-motion stops, and pooled perception tools over a shared observation buffer and prefix context management. Across the cloud-edge boundary, it hides observation transport and perception pre-warming behind terminal arm settling via pre-settling overlap.

\bibliographystyle{unsrtnat}
\bibliography{references}
\startappendix
\section{Lento 1.0 Model and System Card}
\label{app:model_card}

Table~\ref{tab:model_card} consolidates the Minimal-Complete Agent-Robot
Interface (Min ARI, $\mathcal{I}^\star$), compound model architecture, pure-simulation
post-training recipe, RUAInfer multi-model serving and cloud-edge overlap
runtime, headline benchmarks, and intended operational scope of Lento 1.0 in a
single release reference card.\footnote{We open-source our RUAInfer
multi-model inference serving infrastructure
(\url{https://github.com/RLinf/RUAInfer}) and our cloud-edge overlap
communication runtime in RLark (\url{https://github.com/RLinf/RLark}).}

\begin{table}[!htbp]
\centering
\caption{Lento 1.0 Model and System Card. Consolidated release specification
covering the Minimal-Complete Agent-Robot Interface (Min ARI, $\mathcal{I}^\star$),
compound model stack, pure-simulation closed-loop trajectory SFT recipe, RUAInfer
serving and cloud-edge overlap runtime, headline evaluation metrics, and
intended scope.}
\label{tab:model_card}
{\footnotesize
\setlength{\tabcolsep}{5.0pt}
\setlength{\extrarowheight}{1.5pt}
\renewcommand{\arraystretch}{1.16}
\setlength{\aboverulesep}{0pt}
\setlength{\belowrulesep}{0pt}
\resizebox{\textwidth}{!}{%
\begin{tabular}{p{0.25\textwidth}p{0.72\textwidth}}
\toprule
\textbf{Attribute} & \textbf{Specification} \\
\midrule
\rowcolor{codehdrbg}
\multicolumn{2}{l}{\textbf{1. Architecture \& Agent-Robot Interface (ARI)}} \\
\textbf{Release Identity} & Lento 1.0, a real-time generalist open-weight
  Robot-Use Agent (merged \texttt{BF16} dense checkpoint and quantized serving
  builds) \\
\textbf{Agent-Robot Interface ($\mathcal{I}^\star$)} & Min ARI ($\mathcal{I}^\star$)
  regime instantiation near expressivity saturation: 5 core primitives (\texttt{ground},
  \texttt{move\_pose}, \texttt{move\_delta}, \texttt{set\_gripper},
  \texttt{finish}) plus mobile (\texttt{navigate\_to}, \texttt{move\_base},
  \texttt{move\_torso}) and bimanual (\texttt{arm}) extensions \\
\textbf{Compound Model Stack} & 27B VLM policy (\texttt{Qwen3.8-27B}, CoT-free,
  reused by the Observer) + frozen MolmoPoint
  (\texttt{Molmo2-8B}) + FastSAM-x + SigLIP2 (default) or SAM~3 \\
\textbf{Supported Embodiments} & Single-arm tabletop (Franka Panda, FR3, DROID),
  dual-arm bimanual (RoboTwin, AgiBot G1, ARX X5, YAM ABC Box), wheeled mobile
  manipulator (RoboCasa), and 3D brush control (RoboPainter) \\
\midrule
\rowcolor{codehdrbg}
\multicolumn{2}{l}{\textbf{2. Pure-Simulation Post-Training Recipe}} \\
\textbf{Training Paradigm} & Pure-simulation closed-loop trajectory SFT
  with direct CoT-free inference (zero real-robot data; compatible
  with future RL and adaptive reasoning) \\
\textbf{Training Corpus ($\mathcal{D}$)} & Roughly 6.6k ($6{,}584$)
  curated closed-loop trajectories ($108{,}251$ supervised Python cells)
  retaining conditional verification and recovery branches across 4 seen
  simulation sources (Appendix~\ref{app:dataset}) \\
\textbf{Adaptation \& Retention} & Frozen pretrained ViT + rank-64 LoRA
  ($r=64$, $\alpha=64$, 5 epochs, peak LR $2\times 10^{-5}$) on language-model
  attention projections (\texttt{q/k/v/o\_proj}), merged offline in
  \texttt{FP32} to preserve pretrained multimodal world knowledge \\
\textbf{Supervision Format} & Canonical Python cells at
  $\mathcal{I}^\star$ with natural-language semantic queries and assistant-only
  per-cell NLL loss (up to $262\text{k}$-token context, zero truncation) \\
\midrule
\rowcolor{codehdrbg}
\multicolumn{2}{l}{\textbf{3. RUAInfer Serving \& Cloud-Edge Overlap Runtime}} \\
\textbf{RUAInfer Control \& Data Plane} & Unified role-discovery manifest,
  shared observation buffer with shared frame references,
  supersede-group session abort and KV cache eviction, and YAML-validated GPU/MPS
  orchestration (Section~\ref{sec:acceleration}) \\
\textbf{In-Motion Monitoring} & History-free visual disturbance
  Observer reusing Lento's VLM policy in the same GPU memory ($172.4\,\text{ms}$
  sim / $416.8\,\text{ms}$ Franka; $>98\%$ compute overlapped with motion) with
  mid-motion stops (Section~\ref{sec:observer}) \\
\textbf{Prefix Context Management} & Prefix context management with append-only
  cell/receipt cached KV and live tail, historical frame pruning with a compact semantic map,
  and monotonic-watermark chunking (Section~\ref{sec:context}) \\
\textbf{Multi-Model Acceleration} & Cross-architecture vLLM stack reaching
  median simulation end-to-end inter-action latencies of $1.92\,\text{s}$ on
  $8\times\text{A800}$, $0.93\,\text{s}$ on $8\times\text{H100}$, and
  $0.57\,\text{s}$ on $1\times\text{B300}$ under CUDA MPS
  (Section~\ref{sec:serving}) \\
\textbf{Cloud-Edge Overlap} & NAT-free userspace virtual tunnels ($0$
  drops), lock-free snapshot sidecar, $0.41$ to $0.50\,\text{MB}$/step binary
  framing, and pre-settling overlap cutting observation-to-policy wait to
  $97\,\text{ms}$ ($14.2\times$; Section~\ref{sec:cloud_edge}) \\
\midrule
\rowcolor{codehdrbg}
\multicolumn{2}{l}{\textbf{4. Headline Performance \& Operational Scope}} \\
\textbf{Simulation Generalization} & $85.38\%$ LIBERO-130 and $81.25\%$
  strict 8-cell zero-shot LIBERO-Pro ($95.16\%$ retention, $-4.13$\,pts shift),
  outperforming open-weight RUAs and surpassing GPT-6 Astra on average
  ($56.71\%$ vs.\ $54.40\%$) across 4 seen and 6 unseen suites while retaining
  general multimodal capabilities (Section~\ref{sec:experiments}) \\
\textbf{Decision Speed} & $0.57\,\text{s}$ median simulation inter-action
  latency (on $1\times\text{B300}$) and $0.89\,\text{s}$ network-excluded
  real-world end-to-end latency (across the four static Franka suites,
  measured on $8\times\text{H100}$); $97\,\text{ms}$
  observation-to-policy wait; $>10\times$ speedup over proprietary models
  such as GPT-6 Astra \\
\textbf{Physical Capabilities} & Zero-shot single-arm Franka, bimanual ARX X5,
  and bimanual YAM ABC Box manipulation, disturbance recovery, writing, drawing,
  and unseen world-knowledge tasks such as Sudoku
  (Section~\ref{sec:exp_sim2real}) \\
\textbf{Intended Scope \& Limits} & Kinematic parallel-jaw control over wired or
  stable wireless robot-cloud links; dexterous hands, force-sensitive assembly,
  and fine 3D contact alignment remain future work
  (Section~\ref{sec:limitations}) \\
\bottomrule
\end{tabular}%
}
}
\end{table}

\section{Curated Closed-Loop Dataset and Offline Compiled Cells Baseline}
\label{app:dataset}

Our curated closed-loop training dataset $\mathcal{D}$ comprises $N = 6{,}584$
interaction episodes and $108{,}251$ retained supervised Python cells
($6{,}253$ episodes / $102{,}865$ cells in \texttt{train}; $331$ episodes /
$5{,}386$ cells in held-out \texttt{validation}) formatted inside the Min ARI
($\mathcal{I}^\star$) across four seen simulation benchmark
sources (visualized in Figure~\ref{fig:app_benchmarks}(a)):
LIBERO-130~\citep{liu2023libero}, RoboTwin~\citep{mu2025robotwin}, the Atomic
and Composite Seen splits of RoboCasa~\citep{nasiriany2024robocasa}, and four
seen art families of RoboPainter (acrylic, regular-script \emph{Kaishu},
running-script \emph{Xingshu}, and English lettering). Candidate episodes are
collected in simulation using proprietary VLMs such as GPT-6
Astra~\citep{gpt6astra} and Claude Opus 5.5~\citep{claudeopus55}, filtered by
simulator task-completion and execution audits, stripped of explicit CoT traces,
and canonicalized into canonical Python cells at $\mathcal{I}^\star$ without explicit CoT. All $5{,}815$ discrete
manipulation episodes across LIBERO-130 ($1{,}649$), RoboTwin ($2{,}296$), and
RoboCasa ($1{,}870$) pass native simulator binary task-success predicates,
whereas the $769$ RoboPainter episodes ($8{,}332$ cells) supervise continuous
3D brush trajectories evaluated by continuous canvas Mean IoU rather than a
binary completion predicate. Training episodes are strictly isolated from
held-out validation splits and contain zero trajectories from any unseen
generalization suite or physical robot deployment (all evaluation splits and
test benchmarks are detailed separately in Appendix~\ref{app:eval}).
Table~\ref{tab:app_dataset} and Figure~\ref{fig:app_dataset_offline}(a) report
the audited per-source episode counts, supervised cell counts, horizon lengths,
Python token lengths, and $\mathcal{I}^\star$ primitive distributions.

\begin{table}[!htbp]
\centering
\caption{Audited composition of the curated closed-loop training dataset
$\mathcal{D}$ ($N = 6{,}584$ episodes, $108{,}251$ supervised Python cells across
four seen simulation sources). Token counts measure assistant target Python
source under the local \texttt{Qwen3.8-27B} tokenizer
(\texttt{add\_special\_tokens=False}, excluding tool-JSON wrappers, inputs, and
reasoning tokens). Held-out test splits and unseen evaluation suites are
specified separately in Appendix~\ref{app:eval}.}
\label{tab:app_dataset}
{\small
\setlength{\tabcolsep}{4.8pt}
\setlength{\extrarowheight}{1.5pt}
\renewcommand{\arraystretch}{1.16}
\setlength{\aboverulesep}{0pt}
\setlength{\belowrulesep}{0pt}
\resizebox{\textwidth}{!}{%
\begin{tabular}{llrrrr}
\toprule
\textbf{Benchmark Source} & \textbf{Embodiment} & \textbf{Episodes (Share)} & \textbf{Cells} &
  \begin{tabular}[c]{@{}r@{}}\textbf{Cells / Ep}\\\textbf{(Med / Mean)}\end{tabular} &
  \begin{tabular}[c]{@{}r@{}}\textbf{Tok / Cell}\\\textbf{(Med [P10--P90])}\end{tabular} \\
\midrule
LIBERO-130~\citep{liu2023libero} & Single-arm tabletop & $1{,}649$ ($25.0\%$)
  & $20{,}632$ & $9.0$ / $12.51$ & $54$ [$25\text{--}124$] \\
RoboTwin~\citep{mu2025robotwin} & Dual-arm bimanual & $2{,}296$ ($34.9\%$) &
  $25{,}163$ & $8.0$ / $10.96$ & $97$ [$47\text{--}217$] \\
RoboCasa~\citep{nasiriany2024robocasa} & Wheeled mobile arm & $1{,}870$
  ($28.4\%$) & $54{,}124$ & $22.0$ / $28.94$ & $77$ [$33\text{--}176$] \\
RoboPainter~\citep{wang2026efe} & Single-arm 3D trajectory & $769$ ($11.7\%$) & $8{,}332$ &
  $12.0$ / $10.83$ & $609$ [$267\text{--}895$] \\
\midrule
\rowcolor{diffnewrow}
\textbf{Total Dataset $\mathcal{D}$} & \textbf{Multi-embodiment} &
  \textbf{$6{,}584$ ($100.0\%$)} & \textbf{$108{,}251$} &
  \textbf{$11.0$ / $16.44$} & \textbf{$80$ [$32\text{--}252$]} \\
\bottomrule
\end{tabular}%
}
}
\end{table}

\paragraph{Seen Training Source Breakdown.}
\begin{itemize}
\item \textbf{LIBERO-130 ($1{,}649$ trajectories, $20{,}632$ cells).}
  $\mathcal{D}$ includes closed-loop training episodes drawn from LIBERO-90 and
  the training splits of the four 10-task suites (Spatial, Object, Goal, and
  Long)~\citep{liu2023libero}. All perturbed LIBERO-Pro
  configurations~\citep{zhou2025liberopro} are excluded from training.
\item \textbf{RoboTwin ($2{,}296$ trajectories, $25{,}163$ cells).} To
  supervise coordinated bimanual primitives under
  \texttt{arm=<left|\allowbreak right|\allowbreak both>}, $\mathcal{D}$
  incorporates verified dual-arm episodes across seen RoboTwin manipulation
  tasks~\citep{mu2025robotwin}.
\item \textbf{RoboCasa Atomic and Composite Seen ($1{,}870$ trajectories,
  $54{,}124$ cells).} For wheeled mobile kitchen manipulation using
  \texttt{navigate\_to}, \texttt{move\_base}, and \texttt{move\_torso},
  $\mathcal{D}$ draws training episodes exclusively from the Atomic and
  Composite Seen splits~\citep{nasiriany2024robocasa}, leaving all Composite
  Unseen task templates untouched.
\item \textbf{RoboPainter Seen Families ($769$ trajectories, $8{,}332$ cells).}
  Adapted from the RoboPaint suite in Embodied First Exam~\citep{wang2026efe}
  to calibrate continuous 3D brush trajectory control over shared
  \texttt{move\_pose}, \texttt{move\_delta}, \texttt{ground}, and \texttt{finish}
  primitives without relying solely on semantic target pointing, $\mathcal{D}$
  includes closed-loop episodes exclusively from four seen art families ($26$
  tasks total): acrylic painting ($10$ tasks), regular-script calligraphy
  (\emph{Kaishu}, $2$ tasks), running-script calligraphy (\emph{Xingshu}, $8$
  tasks), and English round-hand lettering ($6$ tasks). Both cursive-script
  calligraphy (\emph{Caoshu}, $6$ tasks) and oil painting ($11$ tasks) are held
  out in their entirety ($0$ training trajectories) for unseen category-transfer
  evaluation.
\end{itemize}

\subsection{Construction of the Offline Compiled Cells Baseline}
\label{app:offline_baseline}

In Section~\ref{sec:exp_analysis} (Table~\ref{tab:ablations}, Ablation~3), we
compare our curated closed-loop LIBERO data against an Offline Compiled Cells
baseline constructed from all $6{,}500$ official LIBERO-130 HDF5 demonstrations
across $130$ tasks, compiled into the exact same $\mathcal{I}^\star$ primitive
vocabulary and Python cell format. The compilation pipeline enforces strict
interface and supervision parity across three sequential stages:

\begin{enumerate}
\item \textbf{Stage 1: Geometric Segmentation and Primitive Compilation
  ($6{,}500$ official HDF5 demonstrations, $130$ tasks).} Official state-action
  HDF5 logs (end-effector poses, joint states, and gripper signals) are
  segmented at gripper transitions, contact phases, and geometric
  velocity/curvature breakpoints, then fitted to canonical $\mathcal{I}^\star$
  primitives (\texttt{robo.ground}, \texttt{robo.move\_pose},
  \texttt{robo.move\_delta}, \texttt{robo.set\_gripper}, and
  \texttt{robo.finish}) matching Section~\ref{sec:interface}. For example, on
  ``pick up the cream cheese box and put it in the basket'', a $147$-timestep
  HDF5 demonstration maps to $391$ physics-replay control steps spanning
  multi-turn cells initialized by Cell~1
  (\texttt{r = robo.set\_gripper(gripper=-1.0, steps=10)};
  \texttt{print(r['result'])}) followed by wrist-camera grounding in Cell~2
  (\texttt{r = robo.ground(..., camera='wrist')}).
\item \textbf{Stage 2: Independent Live Replay Verification ($5{,}168 / 6{,}500 =
  79.51\%$).} To ensure compiled cells reflect authentic simulator physics
  rather than open-loop kinematics, every candidate program executes from a
  single initial simulator restore (\texttt{initial\_restore\_count=1}) with
  zero mid-episode state restores (\texttt{restores=0}) or privileged overrides.
  Only episodes achieving \texttt{episode\_replay\_verified} status that pass
  native \texttt{task\_success} with zero syntax, argument, or runtime errors
  are retained, yielding $5{,}168$ verified episodes.
\item \textbf{Stage 3: Matched Enriched Export ($5{,}139 / 5{,}168 = 99.44\%$,
  $88{,}984$ cells).} Verified episodes undergo enrichment, episode-level hash
  splitting ($4{,}097$ \texttt{train} episodes / $70{,}763$ cells; $533$
  \texttt{validation} / $9{,}367$ cells; $509$ \texttt{test} / $8{,}854$ cells),
  and identical prefix-context causal encoding, \texttt{enable\_thinking=False}
  chat formatting, and assistant-only NLL supervision (Eq.~\eqref{eq:sft_loss}).
\end{enumerate}

\begin{figure}[!htbp]
\centering
\includegraphics[width=\linewidth]{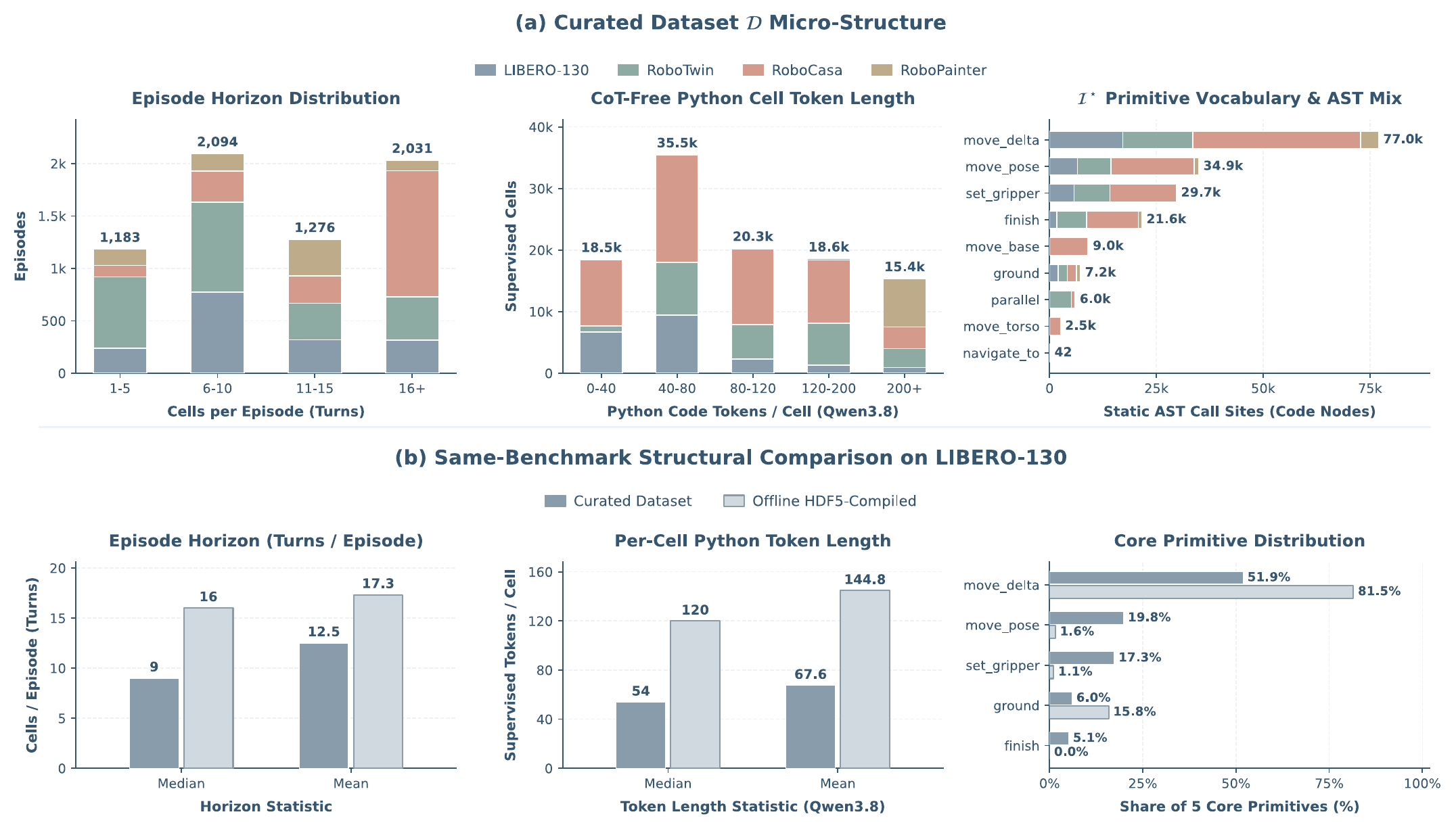}
\caption{\textbf{Curated Dataset $\mathcal{D}$ Micro-Structure and LIBERO-130
Structural Comparison.} (a)~Distribution of episode horizons (median $11.0$
cells/episode), Python cell token lengths under the \texttt{Qwen3.8-27B}
tokenizer (median $80$ tokens overall; $54$/$97$/$77$ across discrete
manipulation vs.\ $609$ in RoboPainter stroke programs), and static AST
\texttt{robo.*} call sites ($187{,}821$ total syntax nodes vs.\ $338{,}471$
executed receipts; $42.65\%$ of cells contain explicit AST
conditional branches). (b)~Same-benchmark structural comparison on LIBERO-130
between the curated subset $\mathcal{D}_{\mathrm{LIBERO}}$ ($1{,}649$ episodes,
$20{,}632$ cells) and Offline Compiled Cells ($5{,}139$ episodes,
$88{,}984$ cells; Appendix~\ref{app:offline_baseline}) across episode horizon
(median $9$ vs.\ $16$, mean $12.5$ vs.\ $17.3$ cells/episode), Python cell
token length (median $54$ vs.\ $120$, mean $67.6$ vs.\ $144.8$ tokens/cell), and
core primitive distribution (balanced core primitives vs.\ $81.5\%$
\texttt{move\_delta} dominance).}
\label{fig:app_dataset_offline}
\end{figure}

\paragraph{Same-Benchmark Structural Comparison on LIBERO-130.} Comparing the
curated LIBERO subset $\mathcal{D}_{\mathrm{LIBERO}}$ ($1{,}649$ episodes,
$20{,}632$ cells) against Offline Compiled Cells on LIBERO-130 ($5{,}139$ episodes,
$88{,}984$ cells) under identical tokenization reveals three structural contrasts.
First, in compactness and primitive balance (Figure~\ref{fig:app_dataset_offline}(b)),
episodes in $\mathcal{D}_{\mathrm{LIBERO}}$ are much shorter (median $9$ vs.\
$16$ cells/episode; median $54.0$ vs.\ $120.0$ tokens/cell; mean $67.58$ vs.\
$144.80$ tokens/cell) and balance core primitives across \texttt{move\_delta}
($51.88\%$), \texttt{move\_pose} ($19.80\%$), \texttt{set\_gripper} ($17.28\%$),
\texttt{ground} ($5.97\%$), and \texttt{finish} ($5.07\%$). By contrast, Offline
Compiled Cells rely heavily on relative segments (\texttt{move\_delta}
$81.49\%$, \texttt{ground} $15.84\%$, \texttt{move\_pose} $1.57\%$,
\texttt{set\_gripper} $1.10\%$, and \texttt{finish} $0.00\%$). Second,
executing with zero mid-episode restores does not imply zero controller errors:
cumulative offline input histories record at least $3{,}330 / 5{,}139$ episodes
($64.80\%$ lower bound across $6{,}832$ \texttt{execution\_failed} entries vs.\
$90.72\%$ or $1{,}496 / 1{,}649$ in $\mathcal{D}_{\mathrm{LIBERO}}$), and
$76.32\%$ of Offline Compiled Cells mention receipt keys solely through unconditional
printing (\texttt{print(r['result'])}, vs.\ $21.55\%$ in
$\mathcal{D}_{\mathrm{LIBERO}}$). Third, explicit AST conditional branching
drops from \textbf{$22.12\%$} ($4{,}564 / 20{,}632$) in
$\mathcal{D}_{\mathrm{LIBERO}}$ cells to \textbf{$0.00\%$} ($0 / 88{,}984$) in
Offline Compiled Cells. Thus, audited AST metrics confirm that programs in
$\mathcal{D}_{\mathrm{LIBERO}}$ actively condition actions on execution
receipts whereas Offline Compiled Cells are strictly unbranched, and Ablation~3
(Table~\ref{tab:ablations}) establishes the resulting task-level gain under
controlled SFT. Cross-comparing with Table~\ref{tab:app_rel_motion} further
shows that sparse \texttt{move\_pose} usage alone cannot explain the
$14.08\%$ collapse of Offline Compiled Cells: even when online-trained Lento
has \texttt{move\_pose} completely disabled at evaluation time
(Relative-Motion-Only), it still reaches $69.23\%$ on LIBERO, $63.33\%$ on
LIBERO-Pro, $30.83\%$ on RoboLab, and $22.00\%$ on VLABench ($46.35\%$
four-suite average), far surpassing Offline Compiled Cells ($30.00\%$,
$21.30\%$, $2.50\%$, and $2.50\%$) even though the offline baseline retains
both relative motion and grounded reaching at test time.

\section{Min ARI ($\mathcal{I}^\star$) Specification, Context Format, and Prompts}
\label{app:interface}

This section documents the complete $\mathcal{I}^\star$ primitive vocabulary,
two-phase synchronous cell execution loop, calibrated RGB-D deprojection
pipeline via MolmoPoint, structured execution receipt and compact semantic map schemas,
prefix context serialization, and system prompt templates.

\subsection{Primitive Signatures and Two-Phase Cell Execution}

Table~\ref{tab:app_primitives} details all core primitives and embodiment
extensions in $\mathcal{I}^\star$. All spatial coordinates use world meters,
rotations use either unit \texttt{xyzw} world-from-EEF quaternions / world-axis
rotation vectors in radians (or native controller \texttt{pitch}/\texttt{yaw} in
radians on LIBERO), and gripper commands follow a unified convention where $-1$
opens, $+1$ closes, and $0$ or \texttt{"hold"} preserves the active actuator
preload.

\begin{table}[!htbp]
\centering
\caption{Complete specification of the Min ARI ($\mathcal{I}^\star$) across
core primitives and embodiment extensions.}
\label{tab:app_primitives}
{\small
\setlength{\tabcolsep}{5.0pt}
\setlength{\extrarowheight}{1.5pt}
\renewcommand{\arraystretch}{1.16}
\setlength{\aboverulesep}{0pt}
\setlength{\belowrulesep}{0pt}
\resizebox{\textwidth}{!}{%
\begin{tabular}{llll}
\toprule
\textbf{Primitive} & \textbf{Scope} & \textbf{Key Arguments} & \textbf{Execution Semantics \& Default Bounds} \\
\midrule
\texttt{robo.ground} & Core & \texttt{query}, \texttt{camera} & Queries
  MolmoPoint on current RGB; lifts via depth to world XYZ (no motion). \\
\texttt{robo.move\_pose} & Core & \texttt{target=\{query,camera,offset\_xyz\}},
  & Absolute world target (MolmoPoint point + offset) and/or orientation; \\
 &  & \texttt{quaternion\_xyzw} / \texttt{target\_pitch,yaw}, & defaults:
   \texttt{tol=0.012}\,m, \texttt{ori\_tol=0.05}\,rad,
   \texttt{max\_steps=80/150}. \\
 &  & \texttt{gripper}, \texttt{tol}, \texttt{max\_steps}, \texttt{arm} &  \\
\texttt{robo.move\_delta} & Core & \texttt{dxyz},
  \texttt{rotation\_vector\_world} / & Relative world translation
  ($\|\Delta\mathbf{p}\|_2 \le 0.30$\,m) and/or world-axis \\
 &  & \texttt{delta\_pitch,yaw}, \texttt{gripper}, & rotation
   $\mathbf{R}_{\mathrm{goal}}=\mathrm{Exp}(\bm{\omega})\mathbf{R}_{\mathrm{%
   start}}$; \texttt{tol=0.003}\,m, \\
 &  & \texttt{step\_clip}, \texttt{tol}, \texttt{max\_steps}, \texttt{arm} &
   \texttt{step\_clip=0.008}\,m, \texttt{max\_steps=120}. \\
\texttt{robo.set\_gripper} & Core & \texttt{gripper}, \texttt{steps},
  \texttt{arm} & Holds TCP pose and drives gripper ($-1$ open, $+1$ close,
  $0$/\texttt{hold} keep); \\
 &  &  & defaults: \texttt{steps=5} (or \texttt{steps=20} for explicit release).
   \\
\texttt{robo.finish} & Core & \texttt{status} (\texttt{"success"|"stuck"}),
  \texttt{summary} & Terminates episode; \texttt{"success"} verified against
  native predicate. \\
\midrule
\texttt{robo.navigate\_to} & Mobile &
  \texttt{target=\{query,camera,offset\_xyz\}}, & Drives mobile base toward
  grounded free-floor XY waypoint; \\
 & (RoboCasa) & \texttt{tol}, \texttt{max\_steps}, \texttt{gripper} & defaults:
   \texttt{tol=0.20}\,m, \texttt{max\_steps=300}, \texttt{gripper="hold"}. \\
\texttt{robo.move\_base} & Mobile & \texttt{relative\_delta=[dx,dy,dyaw]}, &
  Local starting-base-frame displacement (forward, lateral, yaw rad) \\
 & (RoboCasa) & \texttt{steps}, \texttt{gripper} & with held grip; default
   \texttt{steps=80}. \\
\texttt{robo.move\_torso} & Mobile & \texttt{position\_m} or \texttt{delta\_m},
  & Prismatic torso joint target (m) within \texttt{robot.torso.limits\_m}; \\
 & (RoboCasa) & \texttt{tol}, \texttt{max\_steps} & defaults:
   \texttt{tol=0.003}\,m, \texttt{max\_steps=120}. \\
\midrule
\texttt{arm} binding & Bimanual & \texttt{arm="left"|"right"|"both"} & Selects
  active arm(s) on \texttt{move\_pose}, \texttt{move\_delta}, and
  \texttt{set\_gripper}. \\
\bottomrule
\end{tabular}%
}
}
\end{table}

\paragraph{Two-Phase Cell Execution Loop.} At each decision turn $t$, the agent
submits exactly one Python cell $a_t$ via the \texttt{python(code=...)} tool. In
Phase~1 (submission), the host validates strict Python syntax
(\texttt{compile(..., "exec")}) and size ($\le 64\text{ KiB}$), logs
\texttt{accepted=true}, and drains the model turn. In Phase~2 (execution), a
persistent task-local Python worker executes $a_t$ synchronously against the
robot runtime, where each \texttt{robo.*} call invokes the underlying low-level
controller and returns immediately with its structured execution receipt $r =
\{\texttt{"result"}: \dots, \texttt{"state"}: \dots\}$. Variables, helper
functions, and local bindings persist across turns within an episode, while
\texttt{stdout}/\texttt{stderr} are logged purely for auditing rather than fed
back to the policy. Cells are bounded at $32$ primitive calls and a $600\text{ s}$
execution timeout per decision, with up to $60$ cells per episode
(environment-specific limits override where noted). Ordinary motion or grounding
failures return structured execution receipts without raising exceptions, enabling
conditional recovery within the same cell or across turns.

\subsection{Semantic-Spatial Grounding via MolmoPoint and Calibrated RGB-D Deprojection}

When semantic query parameterization is active, direct world coordinate arguments
(\texttt{move\_pose.xyz} and \texttt{navigate\_to.xy}) are removed from the
public schema and rejected by runtime validation so all absolute target reaching
flows through semantic-spatial grounding. Given a semantic query $q$ and camera
view $c$ on the current observation $o_t$ (with unique identifier
\texttt{observation\_id}):
\begin{enumerate}
\item Frozen MolmoPoint (\texttt{Molmo2-8B}~\citep{deitke2025molmo})
  predicts an image pixel coordinate $(u, v)$ on the unannotated RGB frame
  $I_t^{(c)}$ (for example, $512 \times 512$ in simulation).
\item The runtime verifies observation freshness (\texttt{observation\_id}
  matches the current capture), in-bounds integer pixel coordinates
  $(c_{\mathrm{col}}, r_{\mathrm{row}})$, and positive finite metric depth $d =
  D_t^{(c)}[r_{\mathrm{row}}, c_{\mathrm{col}}] > 0$.
\item Using camera intrinsics $\mathbf{K}_c$ and calibrated camera-to-world
  extrinsics $\mathbf{T}_{\mathrm{world}\leftarrow c}$ (with
  $\mathbf{T}_{\mathrm{world}\leftarrow c} =
  \mathbf{T}_{\mathrm{world}\leftarrow
  \mathrm{tcp}}(q_t)\mathbf{T}_{\mathrm{tcp}\leftarrow c}$ for wrist-mounted
  cameras), the pixel lifts to a 3D surface point $\mathbf{p}_{\mathrm{surf}}$
  and target pose:
\begin{equation}
\mathbf{p}_{\mathrm{surf}} = \Big(\mathbf{T}_{\mathrm{world}\leftarrow c}
\big[\, d\,\mathbf{K}_c^{-1}[c_{\mathrm{col}}, r_{\mathrm{row}}, 1]^\top,\; 1
\,\big]^\top\Big)_{1:3}, \qquad
\mathbf{p}_{\mathrm{goal}} = \mathbf{p}_{\mathrm{surf}} +
\Delta\mathbf{p}_{\mathrm{offset}}.
\end{equation}
\end{enumerate}
If no target is found, the pixel falls outside image bounds, or measured depth
is invalid/non-positive, the runtime aborts without moving and returns
\texttt{status="localization\_failed"}. In the unconstrained GPT-6 Astra
baseline, the model supplies \texttt{pixel\_xy} directly and runs through the
exact same depth lookup and deprojection equation.

\subsection{Structured Execution Receipts, Compact Semantic Map, and Prefix
Context Management}

\paragraph{Structured Execution Receipts $r_t$.} Every primitive call returns a receipt
dictionary \texttt{r["result"]} and state snapshot \texttt{r["state"]}. The
receipt status field reports either nominal/terminal outcomes
(\texttt{completed}, \texttt{task\_\allowbreak not\_\allowbreak complete},
\texttt{environment\_\allowbreak terminal}) or explicit error categories
(\texttt{argument\_\allowbreak error}, \texttt{localization\_\allowbreak
failed}, \texttt{planning\_\allowbreak failed}, \texttt{execution\_\allowbreak
failed}, \texttt{infrastructure\_\allowbreak error}), accompanied by
\texttt{motion\_\allowbreak attempted}, achieved pose metrics
(\texttt{final\_\allowbreak dist\_m}, \texttt{orientation\_\allowbreak
error\_rad}, \texttt{steps\_used}), and diagnostic flags (e.g., IK limit
violations or contact stalls). \texttt{r["state"]} (also readable read-only via
\texttt{data.state()}) supplies the latest \texttt{observation\_id}, robot
proprioception (\texttt{eef\_\allowbreak position\_\allowbreak world\_m},
\texttt{eef\_\allowbreak quaternion\_\allowbreak xyzw},
\texttt{gripper\_\allowbreak qpos\_m}, and raw finger-pad contacts when
available), accumulated \texttt{measurements}, the current
\texttt{semantic\_map}, \texttt{actions\_executed}, and an environment
\texttt{terminated} flag indicating whether the episode remains active.

\paragraph{Compact Semantic Map ($m_t$).} Rather than retaining past camera
frames, each physical motion boundary refreshes a compact JSON
object-and-relation table (\texttt{lento.map\_table.v1}) using
FastSAM-x + SigLIP2~\citep{zhai2023siglip,tschannen2025siglip2} by
default (or optional SAM~3~\citep{carion2025sam3}) paired with current
RGB-D geometry~\citep{huang2023vlmaps}. Up to $64$ discovered regions are
tracked across turns by matching compatible coarse categories, $<0.06\text{ m}$
centroid proximity, and color consistency. Each region row encodes eight fields
\texttt{["id", "category", "status", "source", "center", "bounds", "views",
"verified"]} with coordinates rounded to $1\text{ mm}$, tracking
\texttt{current} vs.\ \texttt{historical} observation provenance and estimated
spatial relations (\texttt{near} for centroids within $0.25\text{ m}$;
\texttt{above} for horizontal separation $<0.08\text{ m}$ and height delta
$>0.03\text{ m}$).

\paragraph{Prefix Context Serialization.} Following
Eq.~\eqref{eq:context_split}, every multi-turn model input serializes prior
turns into an immutable append-only cached KV prefix preceding the replaceable
live tail:

\begin{codebox}{Prefix Context Serialization
(\texttt{full\_feedback.history\_first.v1})}
\begin{lstlisting}[language={}, columns=flexible,
basicstyle=\ttfamily\scriptsize\color{codeobj},
emph={FULL_FEEDBACK,CURRENT_CONTEXT}, emphstyle=\bfseries\color{codefn}]
FULL_FEEDBACK full_feedback.history_first.v1
Prior cells and their structured execution receipts, in execution order:
{"cell": {"cell_id": 1, "code": "r = robo.move_pose(...)"}, "act_feedback":
  [{"act": {...}, "result": {"status": "completed", "final_dist_m": 0.004}}]}
{"cell": {"cell_id": 2, "code": "r = robo.set_gripper(gripper=1)\nif not ..."},
  "act_feedback": [...]}
CURRENT_CONTEXT (latest state, map, limits and budget):
{"schema": "lento.current_state.v1", "observation_id": "obs_0004",
  "robot": {...}, "semantic_map": {...}, "terminated": false}
[Current multi-view RGB images o_t^img appended here]
\end{lstlisting}
\end{codebox}

\subsection{System and Environment Prompt Specifications}
\label{app:prompts}

Every benchmark and physical deployment uses a unified system prompt $\ell$
combining the shared Python closed-loop protocol, coordinate/feedback semantics,
environment-specific camera and kinematic profiles, task instruction, generated
JSON schema for $\mathcal{I}^\star$, and execution budgets. Below is the
canonical core prompt provided to Lento (without explicit CoT and with no
task-specific solution recipes):

\begin{codebox}{Shared Core System Prompt Template ($\ell$)}
\begin{lstlisting}[language={}, columns=flexible,
basicstyle=\ttfamily\scriptsize\color{codeobj},
emph={History,Map,Persistence,PYTHON,TOOL,FORMAT,ENVIRONMENT,SECTION,TASK,API,%
REFERENCE,EXECUTION,LIMITS}, emphstyle=\bfseries\color{codefn}]
Use the registered python(code=...) tool to submit exactly ONE complete Python
cell per decision for a persistent task-local session. Output only this tool
call, without surrounding prose or Markdown fences.
Within the cell, robo methods execute synchronously and return structured execution receipts
for subsequent statements and conditionals. stdout and stderr are audit-only
local logs and are NEVER included in model feedback. Variables, imports, and
functions persist between cells and ordinary Python exceptions.
robo exposes only the methods in the API reference. In Molmo mode with ground
enabled, absolute movement requires target={query, camera, offset_xyz}; direct
xyz is disabled. Results are dictionaries: r["result"] is the execution receipt;
r["state"] is the updated snapshot. Ordinary failures return dictionaries, not
exceptions. Check status, achieved pose, finger/contact feedback, and current
images after each action.
History & Map: step_feedback contains ALL earlier cells and detailed receipts
chronologically. Each request has fresh context with ONLY current camera images
and one current semantic_map snapshot. Coarse map regions and relations
(near/above) are estimates, not verified identities or grasp poses.
Persistence: Continue while the environment is not terminated until the task is
verified complete or task budget is exhausted. Ordinary execution_failed or localization_failed receipts are
feedback for recovery, not reasons to call finish(status="stuck").
PYTHON TOOL FORMAT: Use the native function-call format in the tool template.
The code parameter is raw Python source, with REAL line breaks and normal
indentation. Keep each cell short and inspect its actual receipts before
continuing.

[ENVIRONMENT SECTION]
Robot backend: {robot_embodiment}. Active cameras: {camera_list}. Default arm:
{default_arm}.
Motion & Gripper Conventions: {controller_frame_and_gripper_conventions}
TASK: {task_instruction}
API REFERENCE: {generated_I_star_json_schema}
EXECUTION LIMITS: {"timeout_s": 600.0, "max_act_calls": 32, "max_cells": 60}
\end{lstlisting}
\end{codebox}

Environment sections customize only hardware facts without injecting privileged
simulator state or task solutions. These include active camera names
(\texttt{agentview}, \texttt{wrist} on LIBERO and RoboLab; \texttt{head},
\texttt{left\_wrist}, \texttt{right\_wrist} on RoboTwin and RoboColiseum;
\texttt{agentview}, \texttt{wrist}, \texttt{navview} on RoboCasa;
\texttt{canvas\_cam}, \texttt{scene\_cam}, \texttt{side\_cam},
\texttt{practice\_cam} on RoboPainter; and \texttt{wrist\_1},
\texttt{third\_person} on physical Franka), quaternion versus LIBERO pitch/yaw
conventions, and gripper open/close mappings.

\section{Training Hyperparameters, Optimization Recipe, and Distributed
Infrastructure}
\label{app:training}

Lento adapts \texttt{Qwen3.8-27B}~\citep{qwen2026qwen35} via parameter-efficient
LoRA modules~\citep{hu2022lora} attached strictly to language-model attention
projections while freezing the pretrained vision tower, token embeddings,
normalization layers, and language modeling head. Explicit CoT
(\texttt{enable\_thinking=False}) is disabled throughout data encoding, SFT, and
serving, and loss is computed exclusively over the current Python cell
tokens (\texttt{labels=-100} on all system, prefix history, state, and image
tokens). Table~\ref{tab:app_hyperparams} summarizes the training configuration
shared across all three random seeds. In Table~\ref{tab:ablations} (Group~2),
the Qwen SFT Unconstrained Coding baseline uses the same CoT-free Qwen3.8-27B
backbone, LoRA configuration, and frozen MolmoPoint semantic grounding setup as
standard Lento, differing only in training on unconstrained coding trajectories
rather than canonicalized $\mathcal{I}^\star$ primitives.

\begin{table}[!htbp]
\centering
\caption{Training hyperparameters and distributed optimization configuration for
Lento (\texttt{Qwen3.8-27B}) over the curated $\sim$6.6k closed-loop dataset
$\mathcal{D}$.}
\label{tab:app_hyperparams}
{\small
\setlength{\tabcolsep}{6.0pt}
\setlength{\extrarowheight}{1.5pt}
\renewcommand{\arraystretch}{1.16}
\setlength{\aboverulesep}{0pt}
\setlength{\belowrulesep}{0pt}
\resizebox{\textwidth}{!}{%
\begin{tabular}{ll}
\toprule
\textbf{Configuration Item} & \textbf{Value / Setting} \\
\midrule
Policy Backbone & \texttt{Qwen3.8-27B} (64 decoder layers,
  \texttt{enable\_thinking=False}) \\
Pointing Module & MolmoPoint
  (\texttt{Molmo2-8B}~\citep{deitke2025molmo}, frozen) \\
Vision Encoder & Frozen pretrained ViT (\texttt{model.visual}, zero gradients)
  \\
LoRA Adaptation Targets & Language-model \texttt{q\_proj, k\_proj, v\_proj,
  o\_proj} ($r=64$, $\alpha=64$) \\
Training Epochs & 5 epochs with length-bucketed batching \\
Loss Objective & Per-cell normalized NLL over current Python cell tokens
  (Eq.~\eqref{eq:sft_loss}) \\
Maximum Context Length & $262{,}144$ tokens ($259{,}072$ input budget; zero
  truncation) \\
Optimizer & \texttt{AdamW} ($\beta_1=0.9$, $\beta_2=0.999$, gradient norm clip
  $1.0$) \\
Learning Rate Schedule & Linear warmup ($3\%$ steps) + cosine decay to $10\%$ of
  peak LR \\
Peak Learning Rate & $2\times 10^{-5}$ \\
Mixed Precision \& Sharding & PyTorch \texttt{FSDP2} (\texttt{BF16}
  params/compute, \texttt{FP32} gradient reduction) \\
Weight Merging \& Serving & Offline \texttt{FP32} LoRA merge cast back to
  \texttt{BF16} \\
Evaluation Protocol & 3 independent evaluation seeds on lowest-validation-NLL
  checkpoint \\
\bottomrule
\end{tabular}%
}
}
\end{table}

\paragraph{Lossless Encoding and Data Integrity Auditing.} Prior to distributed
training, our dataset verification pipeline audits export row counts, SHA-256
checksums of all current RGB images and projected Python target strings,
camera-count validity per benchmark, and strict non-truncation within the
$262{,}144$-token context window while preserving prefix-context image
alignment. Training samples are length-bucketed per epoch to minimize FSDP
barrier straggling across variable-length multi-turn histories, and held-out
episode validation splits evaluate \texttt{mean\_action\_nll} without consulting
test splits.

\paragraph{Long-Context Multi-Node Training Infrastructure.} Distributed
training runs across multi-node GPU clusters orchestrated with Ray and PyTorch
\texttt{FSDP2}, applying per-layer sharding (\texttt{fully\_shard} over each
decoder layer with \texttt{reshard\_after\_forward=True}) while placing frozen
ViT weights in \texttt{ignored\_params}. To accommodate multimodal sequences up
to $262\text{k}$ tokens efficiently, the trainer pairs grouped non-reentrant
activation checkpointing (group size~$2$) with chunked Gated DeltaNet
linear-attention kernels (chunk size~$16{,}384$), chunked MLP passes, row-wise
multimodal vision embedding scattering, and bounded CPU activation offloading
($32\text{ GiB}$ per rank). Whenever tail batches contain fewer real rows than
active FSDP ranks, trailing ranks execute an explicit zero-weight two-token
sequence so collective sharding remains deadlock-free without altering gradient
norms.

\section{Evaluation Benchmarks, Diagnostic Metrics, and Per-Suite Protocols}
\label{app:eval}

\subsection{Simulation Benchmark Specifications and Protocols}

\begin{figure}[!htbp]
\centering
\includegraphics[width=0.95\linewidth]{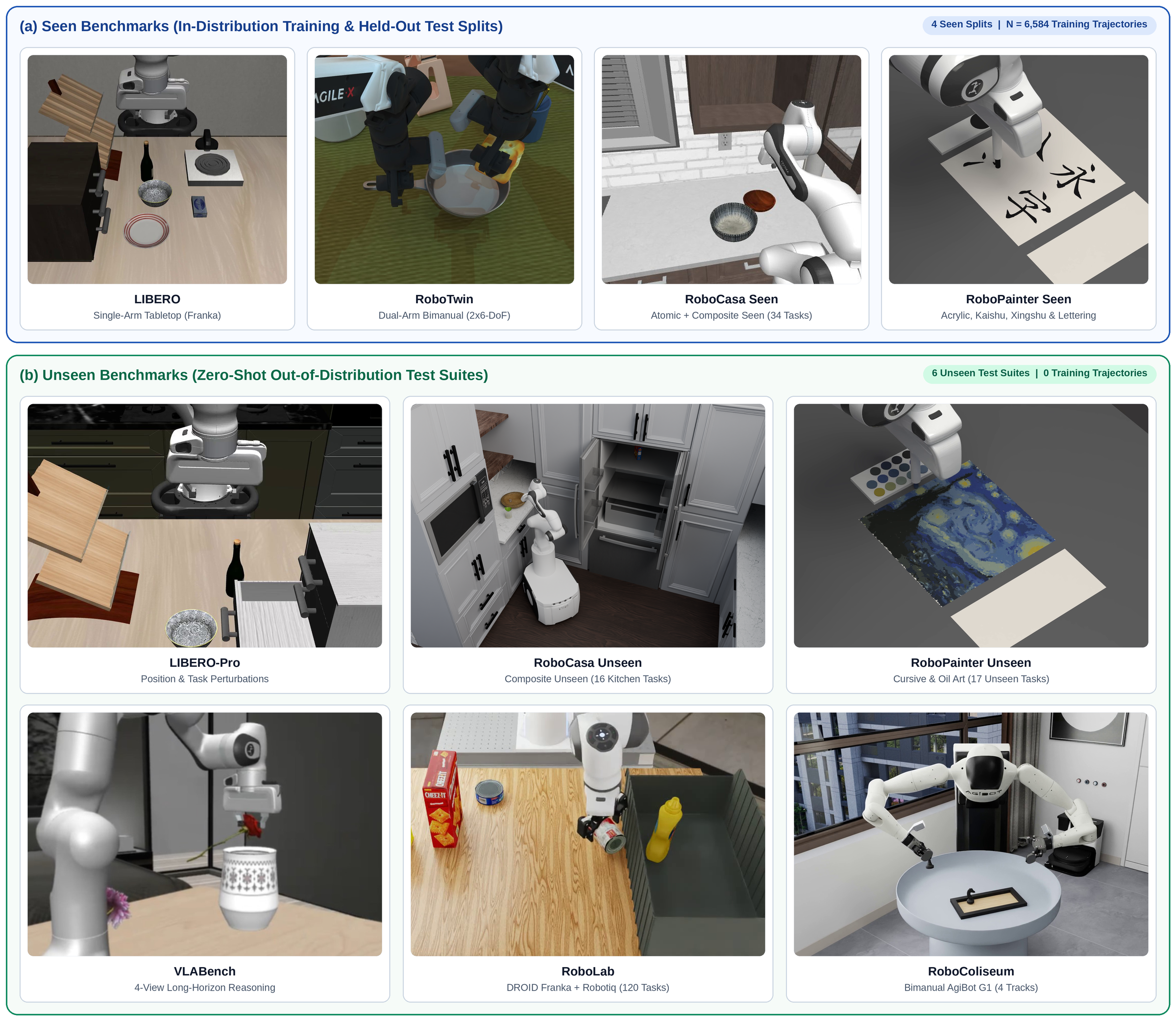}
\caption{\textbf{Overview of Simulation Evaluation Splits Across All Eight
Benchmarks.} (a) Four seen in-distribution splits contributing to our curated
closed-loop training dataset $\mathcal{D}$ ($N = 6{,}584$ trajectories) and
evaluated on strictly episode-disjoint test seeds: LIBERO, RoboTwin, RoboCasa
Seen (Atomic + Composite Seen), and RoboPainter Seen (acrylic, \emph{Kaishu},
\emph{Xingshu}, and English lettering). (b) Six zero-shot out-of-distribution
test suites with zero training exposure, spanning spatial/task perturbations
(LIBERO-Pro), unseen mobile kitchen layouts and multi-stage tasks (RoboCasa
Unseen), entirely held-out artistic media and stroke families (RoboPainter
Unseen: cursive \emph{Caoshu} and oil painting), and novel simulators, camera
rigs, and robot embodiments (VLABench, RoboLab, and RoboColiseum).}
\label{fig:app_benchmarks}
\end{figure}

Figure~\ref{fig:app_benchmarks} and Table~\ref{tab:app_benchmarks} present
visual overviews and specifications of the ten evaluation splits across all
eight simulation benchmarks spanning fixed single-arm tabletop manipulation,
bimanual coordination, wheeled mobile kitchen tasks, and continuous 3D
trajectory painting, separated into four held-out test splits on seen sources
(in-distribution) and six zero-shot unseen test suites (out-of-distribution).
Across the turn-based simulation benchmarks, where simulator physics pauses
during model inference, we evaluate over three random seeds under standard BF16
serving to isolate policy quality (RUAInfer preserves AST parity as verified in
Appendix~\ref{app:gpu_details}, and powers real-time LIBERO-Dynamic and all
physical robot trials). We report task success rate (SR) on all manipulation
suites (including RoboLab), canvas Mean IoU on RoboPainter, and composite 0--100
scores on RoboColiseum, while physical robot deployments additionally report
per-action E2E latency and episode time.

\begin{table}[!htbp]
\centering
\caption{Specifications of the ten simulation evaluation splits across all eight
benchmarks, separated into four held-out test splits on seen sources
(in-distribution) and six strictly zero-shot unseen suites
(out-of-distribution).}
\label{tab:app_benchmarks}
{\footnotesize
\setlength{\tabcolsep}{4.0pt}
\setlength{\extrarowheight}{1.5pt}
\renewcommand{\arraystretch}{1.16}
\setlength{\aboverulesep}{0pt}
\setlength{\belowrulesep}{0pt}
\resizebox{\textwidth}{!}{%
\begin{tabular}{>{\raggedright\arraybackslash}p{0.185\textwidth}>{\raggedright\arraybackslash}p{0.225\textwidth}>{\raggedright\arraybackslash}p{0.18\textwidth}>{\raggedright\arraybackslash}p{0.22\textwidth}l}
\toprule
\textbf{Benchmark} & \textbf{Embodiment \& Backend} &
  \textbf{Cameras ($512^2$)} & \textbf{Held-Out Evaluation Scope} &
  \textbf{Metric} \\
\midrule
\rowcolor{codehdrbg}
\multicolumn{5}{l}{\textbf{Seen Benchmarks (In-Distribution, Held-Out Test Splits)}} \\
LIBERO-130~\citep{liu2023libero} & Franka Panda (7-DoF); Native OSC &
  \texttt{agentview}, \texttt{wrist} & All 130 tasks: LIBERO-90 + 4 suites
  (held-out seeds) & Success (\%) \\
RoboTwin~\citep{mu2025robotwin} & Dual 6-DoF arms; Native \texttt{mplib} + qpos
  & \texttt{head}, \texttt{left\_wrist}, \texttt{right\_wrist} & Bimanual
  \texttt{demo\_randomized} test seeds & Success (\%) \\
RoboCasa Seen~\citep{nasiriany2024robocasa} & PandaOmron mobile; Native OSC +
  base/torso & \texttt{agentview}, \texttt{wrist}, \texttt{navview} & 18 Atomic
  + 16 Composite Seen test seeds & Success (\%) \\
RoboPainter Seen~\citep{wang2026efe} & Franka Panda (brush); 20\,Hz streamed TCP &
  \texttt{canvas}, \texttt{scene}, \texttt{side}, \texttt{practice} & 4 seen
  families (26 tasks, held-out seeds) & Mean IoU \\
\midrule
\rowcolor{codehdrbg}
\multicolumn{5}{l}{\textbf{Unseen Benchmarks (Zero-Shot Out-of-Distribution Generalization)}} \\
LIBERO-Pro~\citep{zhou2025liberopro} & Franka Panda (7-DoF); Native OSC &
  \texttt{agentview}, \texttt{wrist} & 8 cells (Pos+Task $\times$ 4 suites) &
  Success (\%) \\
RoboCasa Unseen~\citep{nasiriany2024robocasa} & PandaOmron mobile; Native OSC +
  base/torso & \texttt{agentview}, \texttt{wrist}, \texttt{navview} & 16
  Composite Unseen kitchen tasks & Success (\%) \\
RoboPainter Unseen~\citep{wang2026efe} & Franka Panda (brush); 20\,Hz streamed TCP &
  \texttt{canvas}, \texttt{scene}, \texttt{side}, \texttt{practice} & 6 cursive
  (\emph{Caoshu}) + 11 oil tasks & Mean IoU \\
VLABench~\citep{zhang2025vlabench} & Franka Panda (7-DoF); Native grav.-comp.\
  IK & \texttt{agentview}, \texttt{left}, \texttt{right}, \texttt{wrist} &
  Unseen long-horizon tasks & Success (\%) \\
RoboLab~\citep{yang2026robolab} & DROID Franka + Robotiq; Differential +
  nullspace IK & \texttt{agentview}, \texttt{wrist} & 120 unseen tasks (3
  tiers) & Success (\%) \\
RoboColiseum~\citep{yin2026robocoliseum,huang2026robocoliseum} & AgiBot G1 dual
  7-DoF; Native dual-arm IK & \texttt{head}, \texttt{left\_wrist},
  \texttt{right\_wrist} & 28 tasks + 5 pert.\ (4 tracks) & Score (0--100) \\
\bottomrule
\end{tabular}%
}
}
\end{table}

\paragraph{Key Cross-Benchmark Protocols.}
\begin{itemize}
\item \textbf{LIBERO-130 \& LIBERO-Pro.} LIBERO-130 evaluates held-out episode
  seeds disjoint from $\mathcal{D}$ across all 130 tasks, comprising LIBERO-90
  and the four 10-task suites Spatial, Object, Goal, and Long. LIBERO-Pro
  evaluates out-of-distribution robustness with zero training exposure under the
  strict 8-cell Position+Task evaluation, testing object swaps and redirected
  instructions across all four suites including Long. Prior open-weight RUAs in
  Table~\ref{tab:app_open_ruas} do not evaluate full LIBERO-130 and instead
  report 40-task or 30-task LIBERO subsets alongside their published LIBERO-Pro
  subsets.
\item \textbf{RoboCasa \& RoboTwin.} RoboCasa evaluates Atomic-Seen ($18$
  tasks), Composite-Seen ($16$ tasks), and zero-shot Composite-Unseen ($16$
  tasks) on held-out evaluation seeds disjoint from training, exposing
  \texttt{navigate\_to}, \texttt{move\_base}, and \texttt{move\_torso}. RoboTwin
  evaluates dual-arm manipulation on held-out test episodes under randomized
  object layouts and lighting (\texttt{demo\_randomized}) via joint-space
  \texttt{mplib} planning.
\item \textbf{Zero-Shot Unseen Simulators (VLABench, RoboLab, RoboColiseum).}
  Neither Lento nor its training corpus includes any episode from these three
  simulators. VLABench introduces 4-camera perception and gravity-compensated
  Franka IK, while RoboLab evaluates 120 DROID Franka + Robotiq tasks across
  simple, moderate, and complex tiers using 7-DoF nullspace differential IK.
  RoboColiseum (Season~I) evaluates bimanual humanoid manipulation on AgiBot G1
  across four foundational tracks: Instruction Following (10 tasks), Spatial
  Reasoning (8 tasks), General Manipulation (10 tasks), and Robustness (5
  perturbation categories spanning lighting, camera pose, image quality, robot
  initial pose, and instruction phrasing), scored equally across all four tracks
  on a 0--100 scale.
\item \textbf{RoboPainter Seen \& Unseen.} Adapted from the RoboPaint suite in
  Embodied First Exam~\citep{wang2026efe}, this benchmark streams 20\,Hz
  interpolated brush-tip poses (capped at $200$ steps per call, fixed brush
  with no gripper) evaluated via canvas Mean IoU against reference strokes and
  process rules.
  \textbf{RoboPainter Seen} evaluates episode-disjoint test instances across the
  four trained families ($26$ tasks: $10$ acrylic paintings, $2$ \emph{Kaishu}
  regular-script works, $8$ \emph{Xingshu} running-script characters/works, and
  $6$ English round-hand lettering copies). \textbf{RoboPainter Unseen}
  evaluates zero-shot transfer to two entirely unseen families ($17$ tasks, $0$
  training trajectories) with distinct brush mechanics and stroke topologies:
  (i) Cursive-Script Calligraphy (\emph{Caoshu}, $6$ tasks): \emph{Beique Lin
  Danshui}, \emph{Nangong}, \emph{Siwu Shaonian}, \emph{Wen}, \emph{Zhen}, and
  \emph{Zhongtian Ge Chuifen}; and (ii) Oil Painting ($11$ tasks):
  \emph{Bathers at Asni\`eres}, \emph{Caf\'e Terrace at Night}, \emph{Wheat
  Field with Cypresses}, \emph{Irises}, \emph{The Milkmaid}, \emph{Mona Lisa},
  \emph{Girl with a Pearl Earring}, \emph{Mont Sainte-Victoire}, \emph{The
  Starry Night}, \emph{The Fighting Temeraire}, and \emph{Wanderer above the Sea
  of Fog}.
\end{itemize}

\paragraph{Baselines and Cross-Paradigm Evaluation Protocols.} Across our
simulation and physical evaluations, we compare Lento against two baseline
groups:
\begin{itemize}
\item \textbf{Same-Harness Zero-Shot Baselines.} Zero-shot Base Qwen
  (\texttt{Qwen3.8-27B}~\citep{bai2025qwen3vl,qwen2026qwen35} without explicit
  CoT, \texttt{enable\_thinking=False}) is evaluated at the
  identical Min ARI ($\mathcal{I}^\star$), while proprietary GPT-6
  Astra~\citep{gpt6astra} (evaluated at \texttt{low} reasoning effort across
  all benchmarks) runs by default under its unconstrained coding interface
  (with its Min ARI ($\mathcal{I}^\star$) and restricted ARI ablations
  reported in Figure~\ref{fig:ari_ablation} and Table~\ref{tab:ablations}).
  All models share identical $512\times 512$ camera views and episode step
  budgets across seen splits, unseen suites, and physical platforms. In
  Figure~\ref{fig:intro_inverted_u} and Figure~\ref{fig:ari_ablation}, the
  overall success rate across LIBERO-Pro, RoboTwin, and RoboCasa is computed with
  benchmark weights $0.45$, $0.275$, and $0.275$, respectively.
\item \textbf{Prior Open-Weight SFT and RL RUAs.} Published open-weight RUA
  results summarized in Table~\ref{tab:main_results} and detailed individually in
  Table~\ref{tab:app_open_ruas} span PEAR-27B~\citep{tang2026pear} (multi-turn
  simulation RL with explicit CoT reasoning of $\sim$3.2k tokens per turn,
  reported on the 40-task LIBERO subset, LIBERO-Pro Position+Task, and RoboLab),
  CaPtain-4B~\citep{fan2026captain} (trajectory SFT followed by privileged 36-D
  simulator-state critic RL, reported on the 40-task LIBERO subset, 8-cell
  LIBERO-Pro, and zero-shot transfer from single-arm LIBERO to bimanual
  RoboTwin),
  RoMA-27B~\citep{hu2026roma} (multi-turn RL across 5,000 synthesized
  environments, reported on LIBERO-Pro and RoboLab),
  MotorMind~\citep{li2026motormind} (zero-shot general-VLM scaffolding
  evaluated on LIBERO and LIBERO-Pro), and Guava-4B~\citep{liu2026guava}
  (compact VLM trajectory SFT on custom MuJoCo manipulation trajectories,
  reported across three LIBERO-Pro suites: Spatial, Object, and Goal).
\end{itemize}

\begin{table}[!htbp]
\centering
\caption{Published simulation results of individual open-weight VLM scaffolds
and post-trained SFT/RL RUAs across LIBERO, LIBERO-Pro, and RoboLab, expanding
the \textbf{Prior Open RUAs (Best)} column in Table~\ref{tab:main_results}
alongside our same-harness evaluations of zero-shot Base Qwen and \textbf{Lento}
at the Min ARI ($\mathcal{I}^\star$). Prior open-weight RUAs report 40-task
four-suite LIBERO (without LIBERO-90) and eight-cell Position+Task LIBERO-Pro
across Spatial, Object, Goal, and Long, whereas our same-harness rows evaluate
full LIBERO-130; $^*$ denotes three-suite evaluations excluding LIBERO-Long,
$^\dagger$ denotes four-perturbation LIBERO-Pro averages (Position, Task,
Object, Semantic), and \texttt{--} denotes unreported evaluations. Beyond these
three suites, CaPtain-4B (SFT+RL) additionally reports $22.6\%$ zero-shot
transfer from single-arm LIBERO to bimanual RoboTwin
(Table~\ref{tab:main_results}), whereas RoboCasa, RoboPainter, VLABench, and
RoboColiseum are unsupported or unreported across prior open-weight RUAs.}
\label{tab:app_open_ruas}
{\footnotesize
\setlength{\tabcolsep}{4.5pt}
\setlength{\extrarowheight}{1.5pt}
\renewcommand{\arraystretch}{1.16}
\setlength{\aboverulesep}{0pt}
\setlength{\belowrulesep}{0pt}
\resizebox{\textwidth}{!}{%
\begin{tabular}{lllcccc}
\toprule
\textbf{Method} & \textbf{Backbone} & \textbf{Training Regime} & \textbf{CoT} &
  \textbf{LIBERO} & \textbf{LIBERO-Pro} & \textbf{RoboLab} \\
\midrule
\rowcolor{codehdrbg}
\multicolumn{7}{l}{\textbf{Prior Open-Weight RUAs (Published Results in Native Harnesses)}} \\
Guava-4B~\citep{liu2026guava} & \texttt{Qwen3.5-4B} & 2.3k custom MuJoCo traj.\ (SFT) & Yes & -- & 41.0$^*$ & -- \\
MotorMind~\citep{li2026motormind} & \texttt{Qwen3.8-Flash} & Zero-shot VLM scaffolding & Yes & 66.7$^*$ & 53.8$^\dagger$ & -- \\
CaPtain-4B (SFT)~\citep{fan2026captain} & \texttt{Qwen3.5-4B} & 40 LIBERO tasks (SFT) & Yes & 55.4 & 49.2\,(59.5$^*$) & -- \\
CaPtain-4B (SFT+RL)~\citep{fan2026captain} & \texttt{Qwen3.5-4B} & 40 LIBERO + priv.\ critic RL & Yes & 73.8 & 68.6\,(78.5$^*$) & -- \\
RoMA-27B~\citep{hu2026roma} & \texttt{Qwen3.8-27B} & 5,000 synth.\ envs (SFT+RL) & Yes & -- & 56.1$^\dagger$ & 39.3 \\
PEAR-27B (LIBERO RL)~\citep{tang2026pear} & \texttt{Qwen3.8-27B} & 40 LIBERO tasks (RL) & Yes (3.2k) & 74.4 & 57.4\,(62.1$^\dagger$) & 22.1 \\
PEAR-27B (Final RL)~\citep{tang2026pear} & \texttt{Qwen3.8-27B} & LIBERO + RoboDojo (RL) & Yes (3.2k) & -- & -- & 37.3 \\
\midrule
\rowcolor{codehdrbg}
\multicolumn{7}{l}{\textbf{Same Evaluation Harness at Min ARI ($\mathcal{I}^\star$) (LIBERO-130, 3 Seeds)}} \\
Base Qwen~\citep{bai2025qwen3vl,qwen2026qwen35} & \texttt{Qwen3.8-27B} & Zero-shot open VLM at $\mathcal{I}^\star$ & No & 5.38 & 6.41 & 10.56 \\
\rowcolor{diffnewrow}
\textbf{Lento (Ours)} & \texttt{Qwen3.8-27B} & $\sim$6.6k closed-loop traj.\ (SFT) & \textbf{No} & \textbf{85.38} & \textbf{81.25} & \textbf{63.30} \\
\bottomrule
\end{tabular}%
}
}
\end{table}

\subsection{Capability-Level Diagnostic Metrics and General VLM Evaluation}

To quantify capability-level performance in Table~\ref{tab:capability_gap}
(Section~\ref{sec:exp_capability_gap}):
\begin{enumerate}
\item \textbf{Target Grounding Accuracy (\%):} Evaluated exclusively on LIBERO
  and LIBERO-Pro, which focus primarily on pick-and-place manipulation where
  physical grasp-and-lift attempts can be cleanly segmented, we measure target
  grounding through target-tracked grasp-and-lift execution to verify whether
  localization and subsequent control support actual grasping and lifting. From
  physical replay snapshots of recorded trajectories, we identify each
  gripper-closing phase and locate the first motion before the gripper re-opens
  that explicitly requests an upward lift of at least $3\,\text{cm}$. The
  intended target object is resolved from the preceding target query, and an
  attempt enters the scorable set only when the target resolves uniquely and
  the trajectory replay passes alignment verification. Phases without an
  explicit upward lift command, without a uniquely resolvable target, or
  without verified replay alignment are excluded from the denominator; the
  current segmentation rule also excludes single actions that combine closing
  and lifting in one step. A scorable attempt succeeds if and only if three
  physical conditions hold simultaneously: (i)~the target object rises by at
  least $3\,\text{cm}$ relative to its pre-closure height, (ii)~the robot
  end-effector rises by at least $3\,\text{cm}$ relative to its pre-closure
  height, and (iii)~the target object's position in the gripper's local
  coordinate frame shifts by at most $2\,\text{cm}$ relative to its
  post-closure pose. Formally:
\begin{equation}
\mathrm{TargetGroundingAccuracy} = \frac{\text{Successful lift attempts}}{\text{Scorable lift attempts}} \times 100\%.
\label{eq:target_grounding_lift}
\end{equation}
  Because this metric evaluates end-to-end physical target lifting over the
  automatically parsed scorable subset, it reflects semantic-spatial grounding, gripper
  pose alignment, and motion control jointly rather than pure 2D visual
  pointing accuracy. Table~\ref{tab:capability_gap} reports Target Grounding
  Accuracy evaluated across LIBERO and LIBERO-Pro for all models.
\item \textbf{Relative-Motion-Only Success (\%):} Following the
  Relative-Motion-Only protocol in Figure~\ref{fig:ari_ablation}a, we disable
  \texttt{robo.move\_pose} while retaining \texttt{robo.ground}, requiring all
  physical motion to execute through relative primitives
  (\texttt{move\_delta}, \texttt{move\_base}, \texttt{move\_torso}) alongside
  \texttt{set\_gripper} and \texttt{finish} across multi-turn closed-loop
  episodes. Table~\ref{tab:capability_gap} reports the unweighted average
  across all eight simulation benchmarks, while Table~\ref{tab:app_rel_motion}
  provides the complete per-benchmark breakdown.
\item \textbf{Recovered Success Rate (\%):} Letting $N$ denote evaluated
  episodes, $S$ episodes achieving task success, and $F$ failure-free
  successful episodes with zero \texttt{execution\_failed} execution receipts,
  Recovered Success Rate is defined as:
\begin{equation}
\mathrm{RecoveredSuccessRate} = \frac{S - F}{N} \times 100\%,
\label{eq:recovery_proxy}
\end{equation}
  averaged across the seven discrete-success benchmarks in
  Table~\ref{tab:capability_gap} (excluding continuous-IoU RoboPainter), with
  Lento's per-benchmark Failure-Free Rate ($F / N$) and Recovered Success Rate
  ($(S - F) / N$) reported in Table~\ref{tab:app_recovery_proxy}. Because
  overall success decomposes as $S / N = F / N + (S - F) / N$, this metric
  measures the unconditional share of all episodes completed via closed-loop
  recovery rather than a conditional recovery probability given failure.
\end{enumerate}

\begin{table}[!htbp]
\centering
\caption{Per-benchmark Relative-Motion-Only performance across all eight
simulation benchmarks under $\mathcal{I}^\star$ with \texttt{robo.move\_pose}
disabled and \texttt{robo.ground} retained. Each benchmark is scored using its
native 0--100 metric from Table~\ref{tab:main_results}; the bottom row reports
the unweighted eight-benchmark average used in Table~\ref{tab:capability_gap}.}
\label{tab:app_rel_motion}
{\small
\setlength{\tabcolsep}{6.5pt}
\setlength{\extrarowheight}{1.5pt}
\renewcommand{\arraystretch}{1.16}
\setlength{\aboverulesep}{0pt}
\setlength{\belowrulesep}{0pt}
\resizebox{\textwidth}{!}{%
\begin{tabular}{lllcc>{\columncolor{diffnewrow}}c}
\toprule
\textbf{Benchmark} & \textbf{Embodiment} & \textbf{Metric} &
\begin{tabular}[c]{@{}c@{}}\textbf{Base Qwen}\\\textbf{(Zero-Shot)}\end{tabular} &
\textbf{GPT-6 Astra} &
\begin{tabular}[c]{@{}c@{}}\textbf{Lento}\\\textbf{(Ours)}\end{tabular} \\
\midrule
LIBERO-130 & Single-arm tabletop & SR (\%) & 1.28 & 65.38 & \textbf{69.23} \\
LIBERO-Pro & Single-arm perturbed & SR (\%) & 1.25 & 53.75 & \textbf{63.33} \\
RoboTwin & Bimanual tabletop & SR (\%) & 0.00 & \textbf{42.00} & 34.00 \\
RoboCasa & Wheeled mobile kitchen & SR (\%) & 0.00 & \textbf{20.00} & 15.33 \\
RoboPainter & 3D brush trajectory & Mean IoU & 0.00 & 22.53 & \textbf{34.82} \\
VLABench & 4-camera single-arm & SR (\%) & 1.50 & \textbf{81.00} & 22.00 \\
RoboLab & DROID single-arm & SR (\%) & 0.56 & \textbf{55.00} & 30.83 \\
RoboColiseum & Bimanual humanoid & Score & 1.71 & \textbf{70.00} & 45.25 \\
\midrule
\textbf{Average} & All eight benchmarks & Unified (\%) &
  0.79 & \textbf{51.21} & 39.35 \\
\bottomrule
\end{tabular}%
}
}
\end{table}

As detailed in Table~\ref{tab:app_rel_motion}, canonicalized 3D
relative-motion supervision lifts Lento from near-zero Base Qwen performance
($0.79\%$ average) to $39.35\%$, surpassing GPT-6 Astra on LIBERO-130
($69.23\%$ vs.\ $65.38\%$), perturbed LIBERO-Pro ($63.33\%$ vs.\ $53.75\%$),
and continuous 3D stroke following on RoboPainter ($34.82$ vs.\ $22.53$ Mean
IoU). The remaining overall gap to GPT-6 Astra ($39.35\%$ vs.\ $51.21\%$)
concentrates on zero-shot unseen simulators, namely four-camera VLABench
($22.00\%$ vs.\ $81.00\%$), DROID-configured RoboLab ($30.83\%$ vs.\
$55.00\%$), and bimanual humanoid RoboColiseum ($45.25$ vs.\ $70.00$), where
executing multi-step 3D displacements without \texttt{robo.move\_pose} directly
reflects foundation-level 3D spatial pretraining.

\begin{table}[!htbp]
\centering
\caption{Per-benchmark Failure-Free Rate ($F / N$) and Recovered Success Rate
($(S - F) / N$, Eq.~\eqref{eq:recovery_proxy}) for Lento.}
\label{tab:app_recovery_proxy}
{\small
\setlength{\tabcolsep}{9.0pt}
\setlength{\extrarowheight}{1.5pt}
\renewcommand{\arraystretch}{1.16}
\setlength{\aboverulesep}{0pt}
\setlength{\belowrulesep}{0pt}
\resizebox{\textwidth}{!}{%
\begin{tabular}{llcc}
\toprule
\textbf{Benchmark} & \textbf{Embodiment} & \textbf{Failure-Free Rate (\%)} &
  \textbf{Recovered Success Rate (\%)} \\
\midrule
LIBERO-130 & Single-arm tabletop & 12.56 & \textbf{72.82} \\
LIBERO-Pro & Single-arm perturbed & 17.08 & \textbf{64.17} \\
RoboTwin & Bimanual tabletop & 2.67 & \textbf{61.33} \\
RoboCasa & Wheeled mobile kitchen & 0.00 & \textbf{35.33} \\
VLABench & 4-camera single-arm & 40.12 & \textbf{30.88} \\
RoboLab & DROID single-arm & 1.67 & \textbf{61.63} \\
RoboColiseum & Bimanual humanoid & 42.57 & \textbf{19.79} \\
\midrule
\rowcolor{diffnewrow}
\textbf{Average} & Unweighted benchmark average & 16.67 &
  \textbf{49.42} \\
\bottomrule
\end{tabular}%
}
}
\end{table}

\paragraph{General Foundation-Model Benchmark Specifications.} For general
foundation-model retention (Figure~\ref{fig:general_caps},
Section~\ref{sec:exp_general}), we evaluate the merged BF16 dense Lento
checkpoint alongside Base Qwen3.8-27B under identical canonical benchmark
prompts with standard thinking mode enabled across all six suites spanning
multimodal/spatial perception and general reasoning, coding, and instruction
following:
\begin{itemize}
\item \textbf{RealWorldQA}~\citep{xai2024realworldqa}: Over $760$ real-world
  single-image visual question-answering problems assessing physical spatial
  relationships, object attributes, and everyday scene understanding, scored
  by exact-match accuracy.
\item \textbf{ERQA (Embodied Reasoning Question
  Answering)}~\citep{geminirobotics2025}: $400$ single- and multi-view
  multiple-choice questions grounded in real robot and everyday scenes testing
  spatial affordances, physical action consequences, trajectory outcomes, and
  cross-view correspondence.
\item \textbf{MMMU-Pro}~\citep{yue2025mmmupro}: A hardened multidisciplinary
  multimodal understanding suite extending MMMU~\citep{yue2024mmmu} by
  filtering out questions solvable from text alone, expanding candidate
  choices to ten options, and incorporating vision-only embedded-question
  evaluations across college-level disciplines.
\item \textbf{IFBench}~\citep{pyatkin2025ifbench}: An out-of-domain verifiable
  instruction-following benchmark measuring strict compliance with $58$ unseen
  compositional output and formatting constraints via deterministic rule
  verifiers.
\item \textbf{AIME 2026}: Competition-level mathematical problem solving on
  the $2026$ American Invitational Mathematics Examination problems requiring
  multi-step symbolic and numerical deduction.
\item \textbf{LiveCodeBench (v6)}~\citep{jain2025livecodebench}:
  Contamination-free algorithmic coding and competitive programming evaluated
  on time-windowed Release v6 problems scored by functional test-suite pass
  rate.
\end{itemize}

\section{RUAInfer: Cloud Acceleration and Cloud-Edge  Acceleration Details}
\label{app:system}

Mirroring Section~\ref{sec:acceleration}, this appendix details
\textbf{Cloud Acceleration} in Appendix~\ref{app:ruainfer} (covering the
RUAInfer control/data plane, Observer co-execution and mid-motion stops,
prefix context management, and per-architecture GPU serving configurations) and
\textbf{Cloud-Edge Acceleration} in Appendix~\ref{app:cloud_edge_details}
(covering cross-cluster virtual networking, edge hardware isolation, and
pre-settling wire framing).

\subsection{Cloud Acceleration}
\label{app:ruainfer}

\subsubsection{RUAInfer Control/Data Plane and Declarative Stack Orchestration}

Rather than launching isolated per-model servers via ad-hoc shell scripts,
RUAInfer interposes a lightweight multi-model control, data, and supervision
layer between robot runtimes and pluggable inference backends (vLLM, SGLang,
PyTorch, and on-robot edge engines such as Strata9) organized around five
architectural principles:
\begin{enumerate}
\item \textbf{Shared Observation Buffer:} Camera observations uploaded once to
  the stack observation ingress are decoded by a media pipeline, SHA-256
  deduplicated per session, and stored in a bounded per-session shared
  observation buffer returning lightweight frame-reference handles. Downstream
  model calls resolve frame references zero-copy into contiguous RGB arrays,
  POSIX shared-memory arenas, or resolution-parameterized views (e.g.,
  $336$-px JPEG thumbnails for the Observer), while a session-window query
  serves chronological or FPS-subsampled temporal windows without re-uploading
  frames.
\item \textbf{Shared Episode Lifecycle Control (Session-Scoped Interrupts,
  Stale-Drop, and KV Eviction):} A centralized session-control manager tracks
  in-flight requests by session, logical role, supersede group, and monotonic
  sequence number. Any request arriving with a sequence number older than the
  group watermark is dropped immediately as stale before consuming GPU compute,
  while newer observations automatically abort superseded in-flight streams.
  Stack-level session-abort and episode-eviction endpoints fan out cancellation
  callbacks and coordinated KV cache eviction across the VLM policy and Observer
  while purging expired session frames.
\item \textbf{Role-Process Decoupling:} Clients connect to a single stack
  gateway URL and discover active endpoints via a unified role manifest across
  six pure role contracts (VLM policy, Observer, MolmoPoint pointing, compact
  semantic map perception, plus extensible action-model actor and custom roles).
  Roles configured for endpoint sharing co-host transparently on the same engine
  process (such as the Observer sharing Lento's VLM policy weights).
\item \textbf{Declarative Hardware-Validated Orchestration:} Before launch, a
  declarative stack configuration validates role completeness, co-located GPU
  memory utilization sums ($0.45 + 0.16 + 0.06$ on $1\times\text{B300}$), and
  static hardware-profile constraints (enforcing BF16/FP16 on Ampere SM80 A800,
  BF16/FP8 on Hopper SM90 H100, and single-GPU NVFP4/FP8 with managed CUDA MPS
  on Blackwell SM103a B300), while a process supervisor manages short-path IPC
  sockets, health probes, and parent-death watchdogs across per-platform YAML
  profiles.
\item \textbf{Global Cross-Model Scheduling Hook:} Centralized session and load
  telemetry supports service-level priority scheduling across cloud GPU pods
  and future on-robot inference engines.
\end{enumerate}

\subsubsection{Observer Co-Execution and Mid-Motion Stops}
\label{app:observer_details}

\paragraph{Silent-Fault Interrupt Gating and Runtime Efficiency.}
In Section~\ref{sec:observer}, the Observer reuses Lento's VLM policy directly
in the same GPU memory without extra model weights and reuses resident KV
blocks for its static prompt $\ell_{\mathrm{obs}}$, while pixel-difference
gating skips over $95\%$ of static frames before VLM invocation and
fixed-schema JSON speculation ($60.6\%$ acceptance) emits concise CoT-free
verdicts ($\sim 6$ tokens). To eliminate false positives on robot trials, the
Observer skips pure perception calls and initial-motion warmup steps (first $4$
steps), suppresses benign open-gripper retreats and initial descents, runs
staggered $0.1\,\text{s}$ checks during policy generation as well as per-step
mid-action checks, requires consecutive confirmation (\texttt{confirm\_count=2}),
and fires its two-tier interrupt gate (immediate mid-motion stop on the
controller plus cancellation of in-flight policy turns) exclusively on silent
visual faults not already surfaced in $r_t$, injecting structured recovery
directives into the interrupted receipt for turn $t+1$.
Table~\ref{tab:observer_ablation} summarizes the resulting Observer check
latency and motion overlap across monitoring configurations.

\paragraph{Interrupt Scenarios and Coordinated Termination.}
To catch disturbances across the full control cycle, the Observer monitors
three stages: during active motion, confirming two consecutive positive frames
triggers an immediate mid-motion stop; right after a primitive finishes inside
a multi-action cell, visual verification catches silent failures such as an
empty grasp before later lines run; and while the arm is stationary during
policy generation, staggered $0.1\,\text{s}$ checks cancel stale VLM streams if
the scene shifts. Because each Python cell runs in a separate worker process
that dispatches actions sequentially to the robot controller, stopping only the
worker would leave the arm moving, whereas stopping only the arm would let
subsequent lines execute in empty air. Upon confirmation, the runtime therefore
terminates the active Python worker process and issues a controller mid-motion
stop simultaneously, returning an interrupted receipt $r_t$ so the Policy
replans on live observations in turn $t+1$.

\begin{table}[!htbp]
\centering
\caption{Runtime efficiency of the Observer for in-motion monitoring across
designs, reporting Observer context structure, per-check decision latency in
simulation and on physical Franka hardware, and compute overlap with robot
motion.}
\label{tab:observer_ablation}
{\small
\setlength{\tabcolsep}{4.5pt}
\setlength{\extrarowheight}{1.5pt}
\renewcommand{\arraystretch}{1.16}
\setlength{\aboverulesep}{0pt}
\setlength{\belowrulesep}{0pt}
\begin{tabularx}{\textwidth}{l>{\centering\arraybackslash}Xcc}
\toprule
\textbf{Monitoring Configuration} & \textbf{Observer Context} &
  \textbf{Check Latency (Sim / Real)} & \textbf{Motion Overlap} \\
\midrule
Synchronous Verification Only (No Observer) & Policy context only & -- & 0\% \\
Observer, Unpruned History & Full history (512\,px PNG) &
  $2{,}040\text{--}2{,}410\,\text{ms}$ / -- & -- \\
\rowcolor{diffnewrow}
\textbf{Observer, Dedicated Pairwise Context} & \textbf{Pairwise
  contrast (336\,px JPEG)} & \textbf{172.4\,ms / 416.8\,ms} &
  \textbf{$>$98\%} \\
\bottomrule
\end{tabularx}%
}
\end{table}

\paragraph{Physical Franka Dynamic Disturbance Protocol and Telemetry.}
For the real-world ablation in Table~\ref{tab:real_dynamic}, a red plate and a
corn cob placed to its left sit on the tabletop, and success requires placing
the corn inside the plate. Across ten episodes, an operator injects five
mid-episode disturbances twice each: (1)~shifting the corn backward as the arm
approaches, (2)~shifting the corn forward as the arm approaches, (3)~shifting
the plate left while carrying the corn toward it, (4)~shifting the plate
backward while carrying the corn toward it, and (5)~removing the corn after
placement and returning it to the left of the plate. Following
Table~\ref{tab:real_world}, each episode's initial warmup action is excluded
from steady-state latency aggregation ($110$ steady-state actions with the
Observer enabled versus $130$ without). Under this protocol, enabling the
Observer and mid-motion stops cuts mean episode time from $88.26\,\text{s}$ to
$78.91\,\text{s}$ (median $72.66\,\text{s}$ versus $73.49\,\text{s}$) and
lowers physical edge-to-action median E2E latency from $2.026\,\text{s}$ to
$1.742\,\text{s}$ (mean $2.098\,\text{s}$ to $1.816\,\text{s}$). Early
mid-motion stops also cut total control-call duration from $51.60\,\text{s}$ to
$34.16\,\text{s}$ (median $34.90\,\text{s}$ to $27.58\,\text{s}$), active arm
motion time from $21.92\,\text{s}$ to $18.26\,\text{s}$, cumulative TCP travel
distance from $1.609\,\text{m}$ to $1.438\,\text{m}$, and executed actions per
episode from $14.0$ to $12.0$ ($11.1$ to $9.0$ initiated arm motion segments).

\subsubsection{Prefix Context Management}
\label{app:context_details}

\paragraph{Policy Context: Compact Semantic Map and Prefix Eviction.}
In Section~\ref{sec:context}, foreground mask proposals from \texttt{FastSAM-x}
(or \texttt{SAM 3}) are matched via \texttt{SigLIP2} against an open-vocabulary
candidate list combining nouns parsed from the task instruction with a shared
generic tabletop object vocabulary (without querying privileged per-episode
simulator object lists), alongside explicit negative prompts (robot links,
table surfaces, walls, cabinets, and printed labels), and filtered by mask area
and IoU. Surviving masks are deprojected into millimeter-rounded
($0.001\,\text{m}$) world-frame surface centers and 3D bounds and serialized
into a schema-factored tabular projection (\texttt{[id, category, status,
source, center, bounds, views, verified]} plus \texttt{[source\_id, relation,
target\_id, estimated]}) with deduplicated observation provenance indices. At
turn end, a non-blocking gateway eviction endpoint reclaims transient live-tail
KV blocks $(s_{t-1}, o_{t-1}^{\mathrm{img}})$, while ultra-long episodes
compact oldest cells behind a monotonic chunk watermark to avoid per-step
sliding-window cache invalidation. Across closed-loop evaluations, prefix
context management sustains a $67.59\%$ KV cache hit rate on LIBERO and
$79.03\%$ on RoboTwin while keeping per-turn prompt length bounded. Under the
unified multi-GPU LIBERO-10 serving benchmark on $8\times\text{H100}$ with the
Observer enabled (Table~\ref{tab:app_h100_context}), replacing full visual
history with prefix context management cuts mean prefill latency by
$1.88\times$ ($0.521\,\text{s}$ to $0.277\,\text{s}$) and lowers mean
end-to-end turn latency from $1.705\,\text{s}$ to $1.444\,\text{s}$
($81.97\,\text{s}$ to $77.97\,\text{s}$ full episode time).

\begin{table}[!htbp]
\centering
\caption{Context-layout ablation on $8\times\text{H100}$ (LIBERO-10 closed-loop
serving with Observer enabled), comparing Full History against Prefix Context
Management.}
\label{tab:app_h100_context}
{\small
\setlength{\tabcolsep}{10.0pt}
\setlength{\extrarowheight}{1.5pt}
\renewcommand{\arraystretch}{1.16}
\setlength{\aboverulesep}{0pt}
\setlength{\belowrulesep}{0pt}
\begin{tabularx}{\textwidth}{>{\raggedright\arraybackslash}Xcccc}
\toprule
\textbf{Context Layout ($8\times\text{H100}$)} & \textbf{Prefill (s)} &
  \textbf{Decode (s)} & \textbf{Mean E2E (s)} & \textbf{Episode Time (s)} \\
\midrule
Full History (Observer On) & 0.521 & \textbf{0.287} & 1.705 & 81.97 \\
\rowcolor{diffnewrow}
\textbf{Prefix Context Management (Ours, Observer On)} & \textbf{0.277} & 0.309 &
  \textbf{1.444} & \textbf{77.97} \\
\bottomrule
\end{tabularx}%
}
\end{table}

\paragraph{Observer Context: History-Free Pairwise Contrast.}
Judging whether an active physical motion has encountered a dynamic disturbance
(such as an empty grasp, object slip, collision, or target displacement) is
formulated as a stateless, horizon-invariant pairwise contrast independent of
episode horizon $T$:
\begin{equation}
h_{t,m}^{\mathrm{obs}} = \Big[\; \underbrace{\ell_{\mathrm{obs}}}_{\text{cached
static prompt}} \;\Big\|\; \underbrace{\tilde{r}_{t,m} \;\|\;
o_{t,0}^{\mathrm{ref}} \;\|\; o_{t,m}^{\mathrm{cur}}}_{\text{bounded } O(1)
\text{ query}} \;\Big],
\label{eq:observer_context}
\end{equation}
whose context length $|h_{t,m}^{\mathrm{obs}}| = O(1)$ drops prior episode
history altogether. Each active check $(t, m)$ contrasts up to two pre-motion
reference views $o_{t,0}^{\mathrm{ref}}$ (primary and wrist cameras) against
two downsampled live camera views $o_{t,m}^{\mathrm{cur}}$ ($336$-px in-memory
\texttt{JPEG q80}, yielding $2.3\times$ fewer visual tokens) together with
compact commanded gripper intent and finger-gap scalars $\tilde{r}_{t,m}$,
keeping Observer checks lightweight without touching the Policy's KV cache
(Table~\ref{tab:observer_ablation}).

\subsubsection{Multi-Model Co-Acceleration}
\label{app:gpu_details}

Across all hardware tiers, Lento's RUAInfer deployment coordinates four
model-agnostic endpoints over OpenAI-compatible HTTP and MessagePack binary RPC
backed by POSIX \texttt{/dev/shm} zero-copy shared-memory arenas: Lento's
merged-LoRA \texttt{Qwen3.8-27B}~\citep{qwen2026qwen35} VLM policy, the
co-hosted Observer reusing the same \texttt{Qwen3.8-27B} endpoint,
MolmoPoint~\citep{deitke2025molmo} on \texttt{Molmo2-8B} for semantic
pointing, and FastSAM-x + SigLIP2~\citep{tschannen2025siglip2} by
default (or optional SAM~3~\citep{carion2025sam3}) for compact semantic map
perception. Complementing the multi-turn closed-loop median latencies in
Figure~\ref{fig:serving_perf} ($0.57\,\text{s}$ on $1\times\text{B300}$,
$0.93\,\text{s}$ on $8\times\text{H100}$, and $1.92\,\text{s}$ on
$8\times\text{A800}$, alongside $0.89\,\text{s}$ network-excluded real-world
end-to-end latency on physical Franka served by $8\times\text{H100}$),
Table~\ref{tab:app_role_serving} reports standalone per-role microbenchmark
latencies across all three GPU platforms.

\begin{table}[!htbp]
\centering
\caption{Standalone per-role microbenchmark latencies across $8\times\text{A800}$,
$8\times\text{H100}$, and $1\times\text{B300}$. Single-stream B300 policy
decoding incorporates PEAR's persistent Blackwell
megakernel~\citep{tang2026pear} and Four-Over-Six
NVFP4~\citep{cook2025fouroversix}. Slashed entries denote BF16 / FP8 on H100 and
short-call / extended-stream throughput on B300.}
\label{tab:app_role_serving}
{\small
\setlength{\tabcolsep}{5.0pt}
\setlength{\extrarowheight}{1.5pt}
\renewcommand{\arraystretch}{1.16}
\setlength{\aboverulesep}{0pt}
\setlength{\belowrulesep}{0pt}
\begin{tabularx}{\textwidth}{>{\raggedright\arraybackslash}Xcccc}
\toprule
\textbf{Configuration} &
  \begin{tabular}[c]{@{}c@{}}\textbf{VLM Policy}\\\textbf{Median (ms)}\end{tabular} &
  \begin{tabular}[c]{@{}c@{}}\textbf{Decode Speed}\\\textbf{(tok/s)}\end{tabular} &
  \begin{tabular}[c]{@{}c@{}}\textbf{MolmoPoint}\\\textbf{1-Query (ms)}\end{tabular} &
  \begin{tabular}[c]{@{}c@{}}\textbf{Semantic Map}\\\textbf{2-Cam (ms)}\end{tabular} \\
\midrule
\rowcolor{codehdrbg}
\multicolumn{5}{l}{\textbf{$8\times\text{A800}$ (Ampere \texttt{SM80}, BF16)}} \\
Baseline (TP8 + Eager/JSON Perception) & 422.7 & 428.2 & 303.9 & 52.4 \\
\rowcolor{diffnewrow}
\textbf{Ours (Adaptive Spec.\ + Pooled Vision CG)} & \textbf{344.3} & \textbf{574.5} & \textbf{145.6} & \textbf{21.9} \\
\midrule
\rowcolor{codehdrbg}
\multicolumn{5}{l}{\textbf{$8\times\text{H100}$ (Hopper \texttt{SM90a}, BF16 / FP8)}} \\
Baseline (Stock TP8 + Eager/JSON Perception) & 322.3 & 366.9 & 165.1 & 36.6 \\
\rowcolor{diffnewrow}
\textbf{Ours (Hopper Kernels + Pooled Vision CG)} & \textbf{293.8} & \textbf{430.6 / 522.1} & \textbf{90.8 / 77.4} & \textbf{14.5} \\
\midrule
\rowcolor{codehdrbg}
\multicolumn{5}{l}{\textbf{$1\times\text{B300}$ (Blackwell \texttt{SM103a}, NVFP4 + CUDA MPS)}} \\
Baseline (NVFP4 w/o Megakernel + Eager/JSON) & 219.1 & 579.7 & 149.9 & 37.2 \\
\rowcolor{diffnewrow}
\textbf{Ours (4/6 NVFP4 + Megakernel + MPS)} & \textbf{117.3} & \textbf{1,082 / 1,197} & \textbf{60.5} & \textbf{14.9} \\
\bottomrule
\end{tabularx}%
}
\end{table}

\paragraph{Single-GPU NVIDIA B300 (\texttt{SM103a}, 275\,GiB HBM3e).} To
co-locate the VLM policy, \texttt{MolmoPoint}, and semantic segmentation on a
single GPU ($175.2\,\text{GiB}$ active VRAM; Table~\ref{tab:app_role_serving}),
we combine three hardware-specific optimizations:
\begin{itemize}
\item \textbf{Mixed-Precision Policy Decoding and Prefill:} After offline FP32
  LoRA folding, multimodal calibration quantizes feed-forward and
  \texttt{lm\_head} projections in \texttt{Qwen3.8-27B} with Four-Over-Six
  adaptive NVFP4~\citep{cook2025fouroversix} and attention/GDN projections with
  static FP8, keeping the vision encoder, embeddings, norms, and GDN gates in
  BF16/FP32 ($55\,\text{GB} \to 21.1\,\text{GB}$ with lossless AST parity).
  Single-stream decoding pairs PEAR's persistent \texttt{SM103a}
  megakernel~\citep{tang2026pear} with block-diffusion drafting
  (\texttt{DFlash2}, $K=7$) and an in-kernel temperature-aware
  \texttt{SpecSampler} supporting both policy sampling and greedy Observer
  verdicts without host fallback, reaching $117.3\,\text{ms}$ median tool-call
  latency ($1{,}082\,\text{tok/s}$). On the prefill path, shared-memory frame
  staging and bucketed ViT CUDA Graphs with Mamba-aligned prefix caching reduce
  dual-image TTFT from $82.2\,\text{ms}$ to $51.7\,\text{ms}$.
\item \textbf{Pooled Perception and Grounding Acceleration:} Conv+BN-fused FP16
  \texttt{FastSAM-x} and BF16 \texttt{SigLIP2} run inside a single pooled vLLM
  engine ($4.1\,\text{GiB}$ VRAM) using static CUDA Graphs, pure-GPU ROI
  cropping, and GPU mask bit-packing, cutting dual-camera segmentation from
  $37.2\,\text{ms}$ to $14.9\,\text{ms}$ (with optional \texttt{SAM 3} also
  supported via CUDA Graphs). For \texttt{Molmo2-8B} (\texttt{W4A16-NVFP4}),
  TorchInductor ViT compilation, early coordinate-tag stopping, post-segmentation
  KV pre-warming, and lossless \texttt{point\_ngram} template
  speculation~\citep{leviathan2023fast} cut single-query latency from
  $149.9\,\text{ms}$ to $60.5\,\text{ms}$ with zero pixel drift.
\item \textbf{CUDA MPS Co-Location:} Running all three engines under an
  unthrottled CUDA MPS daemon overlaps policy, grounding, and segmentation
  kernels on one GPU, lowering the three-model LIBERO-Pro turn median from
  $701.3\,\text{ms}$ without MPS to $451.1\,\text{ms}$.
\end{itemize}

\paragraph{8-GPU NVIDIA H100 (\texttt{SM90a}, 80\,GiB HBM3).} Under 8-way tensor
parallelism (\texttt{TP=8}), the hybrid GDN and full-attention blocks in
\texttt{Qwen3.8-27B} exhibit value-head group imbalance (\texttt{HV/H=3}) and
cross-rank normalization overhead. Our JIT-compiled Hopper \texttt{SM90a} CUDA
kernels integrate four operator fusions into vLLM's V2 runner:
\begin{enumerate}
\item \texttt{cp.async}-fused GDN post-convolution multi-token prediction
  (\texttt{MTP}) and split-value (\texttt{split-V}) decode kernels that
  parallelize recurrent updates across value-head slices
  ($+10.8\%\text{--}18.7\%$ throughput, $+6.4\%$ decode median);
\item Fused QK-RMSNorm, multimodal rotary position embeddings (MRoPE), and
  sigmoid output gating across all 16 full-attention layers
  ($+2.0\%\text{--}6.5\%$);
\item Fused MTP dual-RMSNorm + concatenation with pre-all-gather local argmax
  reduction and cached FP32 norm views ($+5.1\%$ tool-call median with bit-exact
  BF16 AST parity);
\item One-shot NVLink AllReduce + RMSNorm fusion paired with BF16 GDN state
  caching, reaching $293.8\,\text{ms}$ BF16 tool-call median
  ($430.6\,\text{tok/s}$), $522.1\,\text{tok/s}$ in FP8 (\texttt{TP=8}), and
  $14{,}323.2\,\text{tok/s}$ aggregate output throughput at $c=128$ under
  NUMA-aligned \texttt{DP=2$\times$TP=4} FP8.
\end{enumerate}
Co-locating \texttt{Molmo2-8B} on GPU 6 (ViT CUDA Graphs + \texttt{point\_ngram}
+ \texttt{/dev/shm} MsgPack: $165.1 \to 90.8\,\text{ms}$ BF16 /
$77.4\,\text{ms}$ FP8 single-query) and pooled FastSAM-x + SigLIP2 on
GPU 7 (pinned anchor/stride buffers + FP16/BF16 CUDA Graphs: $36.6 \to
14.5\,\text{ms}$ dual-cam, $9.3\,\text{ms}$ single-cam) sustains a
$399.1\,\text{ms}$ concurrent 3-model short-context turn median.

\paragraph{8-GPU NVIDIA A800 (\texttt{SM80}, 80\,GiB SXM4).} Because Ampere
\texttt{SM80} lacks native FP8/NVFP4 Tensor Cores, all roles run in lossless
BF16. \texttt{Qwen3.8-27B} (\texttt{TP=8}) switches speculative strategies by
workload concurrency: block-diffusion drafting (\texttt{DFlash2}, $K=7$,
$7.50\,\text{tok/step}$ mean acceptance) for interactive robot control
($344.3\,\text{ms}$ tool-call median, $574.5\,\text{tok/s}$ stream decode),
\texttt{MTP3} + local argmax at medium concurrency ($1{,}300.7$ multimodal /
$2{,}410.4$ text $\text{tok/s}$ at $c=32$), and non-speculative continuous
batching at high concurrency ($3{,}184.2\,\text{tok/s}$ at $c=64$), alongside fast
prefix hashing, \texttt{/dev/shm} processor caching, and data-parallel ViT
encoding. Co-locating perception on GPUs 6 and 7 while disabling
Ampere-regressive TorchInductor ViT passes lowers \texttt{Molmo2-8B}
single-query latency from $303.9\,\text{ms}$ to $145.6\,\text{ms}$ warm ($326.6
\to 145.6\,\text{ms}$ on dual-view batches, $0.00\,\text{px}$ drift) and
dual-camera segmentation from $52.4\,\text{ms}$ to $21.9\,\text{ms}$.

\subsection{Cloud-Edge Acceleration}
\label{app:cloud_edge_details}

\paragraph{Virtual Overlay, Edge Isolation, and Pre-Settling Wire Framing.} In
Section~\ref{sec:cloud_edge}, each cloud and edge pod runs a userspace network
sidecar combining a \texttt{TUN} device and \texttt{gVisor} netstack that
forwards cross-cluster TCP streams through a per-node routing daemon over
dual-layer X.509 and SSH certificate-authenticated virtual tunnels with
multiplexed connection pooling and exponential-backoff single-handshake
recovery. On the robot workstation, a node-local device plugin attaches
dedicated \texttt{macvlan} interfaces for fixed-IP $1\,\text{kHz}$ arm
controllers and exposes local Unix-socket gRPC services for ROS and camera
lifecycles, alongside a lock-free latest-frame snapshot RPC for the cloud
Observer and an atomic motion-abort generation counter for out-of-band
mid-motion stops. For the external view, the Franka workstation encodes Femto
YUYV frames as JPEG and forwards the encoded bytes over the persistent binary
session. Each step also forwards lossless PNG for the wrist view and lossless
\texttt{zlib}-compressed $512\times 512$ depth grids alongside handshake-cached
camera ray tables (shrinking per-step wire payloads by $3\times$ from
$1.46\,\text{MB}$ to $0.41\text{--}0.50\,\text{MB}$ without degrading image
quality, while archiving raw frames on background threads). Cloud processing
includes decoding ($42\,\text{ms}$), 3D lifting ($35\text{--}44\,\text{ms}$),
and perception; once the arm stops, synchronizing only the compact final robot
pose takes $66\text{--}77\,\text{ms}$, cutting total observation-to-policy wait
from $1{,}380\,\text{ms}$ to $97\,\text{ms}$ (Table~\ref{tab:cloud_edge}).

\section{Physical Robot Hardware Setup and Real-World Evaluation}
\label{app:real_world}

All real-world experiments in Section~\ref{sec:exp_sim2real} evaluate Lento
strictly zero-shot, without any real-robot demonstrations, physical
fine-tuning, or target-environment reward tuning, using the exact same Min ARI
($\mathcal{I}^\star$) and cloud-served checkpoint trained exclusively in
simulation. Below, we summarize our three physical robot workstations
(single-arm Franka, bimanual ARX X5, and bimanual YAM ABC Box) together with
the reference Franka controller and safety configuration, followed by the
real-world evaluation protocol and failure auditing taxonomy.

\subsection{Physical Robot Platforms and Safety Controller}

\begin{figure}[!htbp]
\centering
\begin{subfigure}[b]{0.32\linewidth}
  \centering
  \includegraphics[height=0.78\linewidth,keepaspectratio]{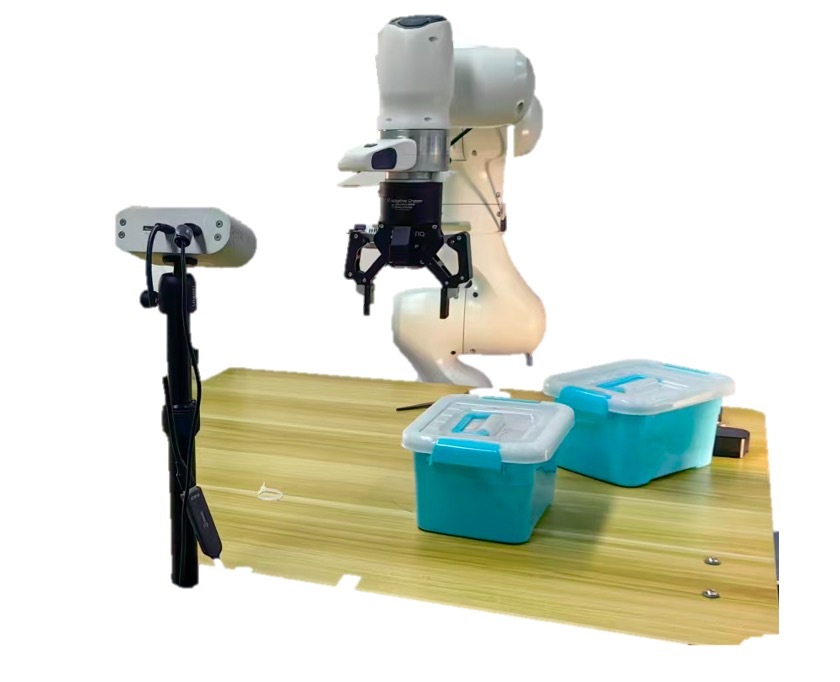}
  \caption{Single-Arm Franka}
  \label{fig:app_franka_sub}
\end{subfigure}\hfill
\begin{subfigure}[b]{0.32\linewidth}
  \centering
  \includegraphics[height=0.78\linewidth,keepaspectratio]{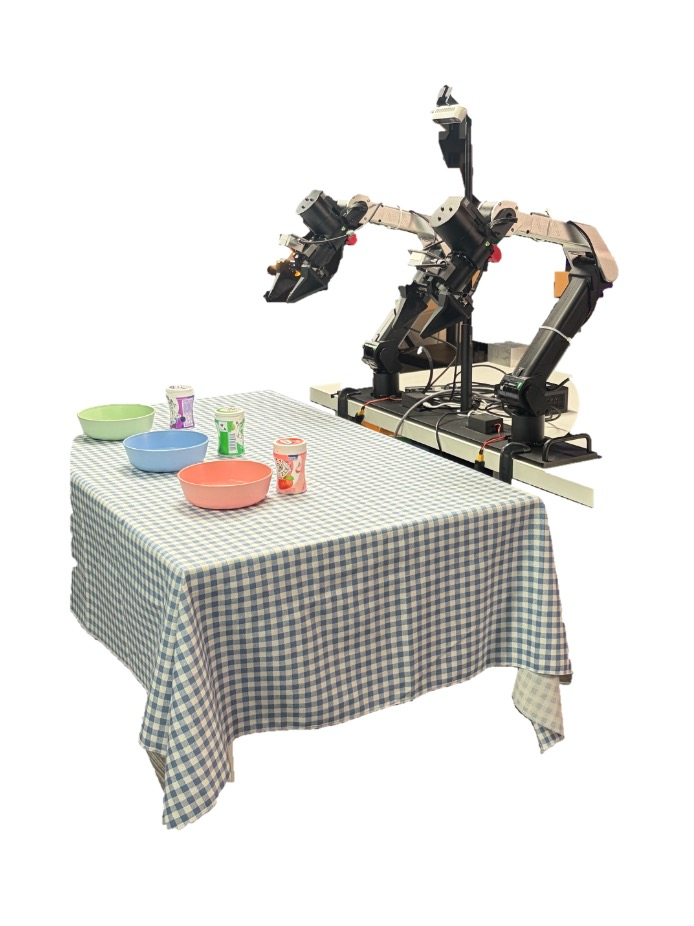}
  \caption{Bimanual ARX X5}
  \label{fig:app_arx_sub}
\end{subfigure}\hfill
\begin{subfigure}[b]{0.32\linewidth}
  \centering
  \includegraphics[height=0.78\linewidth,keepaspectratio]{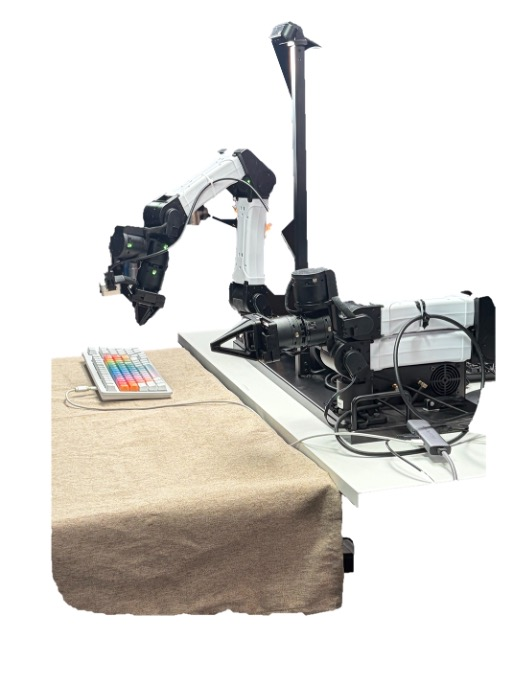}
  \caption{Bimanual YAM ABC Box}
  \label{fig:app_yam_sub}
\end{subfigure}
\caption{\textbf{Physical Robot Platforms for Zero-Shot Real-World
Deployment.} Hardware setups across all three physical embodiments evaluated
under the unified Min ARI ($\mathcal{I}^\star$): (a)~single-arm 7-DoF
Franka tabletop workstation with fixed external and eye-in-hand wrist RGB-D
cameras, (b)~bimanual ARX X5 dual-arm workstation with overhead and dual
wrist RGB-D cameras, and (c)~bimanual YAM ABC Box dual-arm workstation with
overhead and dual wrist RGB-D cameras.}
\label{fig:app_franka_setup}
\end{figure}

Figure~\ref{fig:app_franka_setup} shows the three physical robot workstations
evaluated in Section~\ref{sec:exp_sim2real}: a 7-DoF single-arm Franka
tabletop setup and two dual-arm bimanual tabletop platforms (ARX X5 and YAM
ABC Box), each equipped with external/overhead and wrist-mounted RGB-D cameras.
All three workstations communicate with the cloud serving stack over
SSH-authenticated virtual tunnels (Appendix~\ref{app:cloud_edge_details}) and
execute the unified $\mathcal{I}^\star$ primitives locally. Table~\ref{tab:app_franka_hw} details
the reference single-arm Franka Research 3 (FR3) hardware, RGB-D sensors,
Cartesian trajectory control, and workspace safety checks.

\begin{table}[!htbp]
\centering
\caption{Physical single-arm Franka Research 3 (FR3) hardware, RGB-D
perception, Cartesian trajectory control, and workspace safety configuration.}
\label{tab:app_franka_hw}
{\small
\setlength{\tabcolsep}{6.0pt}
\setlength{\extrarowheight}{1.5pt}
\renewcommand{\arraystretch}{1.18}
\setlength{\aboverulesep}{0pt}
\setlength{\belowrulesep}{0pt}
\begin{tabular}{p{0.24\textwidth}p{0.71\textwidth}}
\toprule
\textbf{Subsystem / Parameter} & \textbf{Physical Configuration} \\
\midrule
Manipulator & 7-DoF Franka Research 3 (FR3) \\
Parallel-Jaw Gripper & Robotiq parallel-jaw gripper ($85\text{ mm}$ maximum opening) \\
RGB-D Cameras & Fixed external (\texttt{third\_person}): Orbbec Femto; eye-in-hand wrist (\texttt{wrist\_1}): Intel RealSense D435 \\
Image Resolution & External RGB $1280\times 720$, wrist RGB $640\times 480$; resized to $512\times 512$ model input \\
Motion Control & Franky native Cartesian trajectory control; grasp TCP defined at finger-pad center \\
Completion Criteria & Trajectory finished, controller idle, and all joint velocities $\le 0.01\text{ rad/s}$ (pose error logged separately) \\
Workspace Limits & Validated against FR3 joint limits (operating grasp-TCP height up to $Z=0.606\text{ m}$ in the robot base frame) \\
\bottomrule
\end{tabular}
}
\end{table}

\paragraph{RGB-D Capture, Cartesian Trajectory Control, and Joint-Limit Safety.}
Across physical trials on the FR3 workstation, the fixed external Orbbec Femto
($1280\times 720$ RGB) and wrist-mounted Intel RealSense D435 ($640\times 480$
RGB) stream aligned color and metric depth frames for 3D target lifting during
\texttt{robo.ground} and grounded \texttt{robo.move\_pose}, while RGB inputs
are resized to $512\times 512$ for model inference. Motions execute through
Franky native Cartesian trajectories with the grasp TCP defined at the
finger-pad center of the Robotiq gripper ($85\text{ mm}$ maximum opening).
Workspace reachability and safety are validated against FR3 joint limits,
reaching grasp-TCP heights up to $Z=0.606\text{ m}$ in the robot base frame
during tabletop manipulation. Each primitive completes once the trajectory
finishes, the controller reports idle, and all joint velocities fall within
$0.01\text{ rad/s}$, with terminal pose errors logged separately.

\subsection{Real-World Evaluation Protocol and Failure Auditing}

Zero-shot Base Qwen and Lento at $\mathcal{I}^\star$, together with
unconstrained proprietary GPT-6 Astra, are evaluated under identical physical
initializations, camera placements, and 10 episodes per task across four
tabletop manipulation suites on single-arm Franka
(Table~\ref{tab:real_world}). Across platforms,
Figures~\ref{fig:real_zero_shot} and~\ref{fig:real_world_knowledge} illustrate
representative zero-shot physical deployment sequences:
\begin{itemize}
\item \textbf{Four Quantitative Franka Evaluation Suites (Table~\ref{tab:real_world}).}
  All three models are evaluated across ten episodes per suite under matched
  initializations. For the first three suites, six objects occupy the tabletop:
  a central plate surrounded by a corn cob, a purple gum container, a red bell
  pepper, a green bowl, and a white radish, with success requiring placing the
  specified target onto the central plate.
  (1)~\textbf{Multi-Object} ($5\text{ objects} \times 2\text{ layouts}$):
  each of the five surrounding objects is selected as the target twice across
  the ten episodes.
  (2)~\textbf{Lighting Perturbation} ($5\text{ colors} \times 2\text{ layouts}$):
  the robot repeatedly picks the purple gum container under red, green, blue,
  yellow, and purple lighting interference, with two episodes per color.
  (3)~\textbf{Tablecloth Perturbation} ($2 + 4 + 4\text{ layouts}$): the robot
  repeatedly picks the green bowl across three table surfaces, namely 2 episodes
  on the bare wooden table, 4 on a linen tablecloth, and 4 on a floral-patterned
  tablecloth.
  (4)~\textbf{Instruction Following} ($5\text{ commands} \times 2\text{ blocks}$):
  six objects are arranged with two identical red blocks flanked on the left by
  a red bell pepper and on the right by a potato, and with a red plate on the
  left and a green plate on the right in front. The first five episodes command
  grasping the red block closer to the bell pepper and placing it at five
  relational locations: left of the red plate, inside the red plate, between
  the two plates, inside the green plate, and right of the green plate; the
  remaining five episodes issue the same five target placements for the red
  block closer to the potato.
\item \textbf{Qualitative Perturbation and Cross-Platform Tasks.} Beyond the
  four quantitative Franka suites, Figures~\ref{fig:real_zero_shot}
  and~\ref{fig:real_world_knowledge} visualize online human disturbance recovery
  on Franka, where an operator relocates the object or target plate mid-episode,
  alongside zero-shot cross-embodiment rollouts on bimanual ARX X5 and YAM
  covering piano playing, articulated drawer storage, color-matched bottle and
  cube sorting, deformable cloth spill wiping, and mechanical keyboard typing.
\item \textbf{Zero-Shot World-Knowledge and Interactive Physical Tasks.} To
  verify retention of pretrained multimodal reasoning on physical hardware, we
  additionally evaluate open-ended tasks absent from simulation training on
  Franka (Figure~\ref{fig:real_world_knowledge}), including freehand whiteboard
  drawing (\textit{Girl with a Pearl Earring}), solving handwritten linear
  equations ($4x - 3 = 25$), solving physical $4\times 4$ Sudoku, spelling
  \texttt{LENTO} from an \texttt{A}--\texttt{Z} letter-block pool, and
  gesture-conditioned manipulation, where Lento counts extended human fingers
  in the overhead view (one finger selecting the red pepper, two fingers
  selecting the corn) and executes the placement once the hand exits the
  workspace.
\item \textbf{Latency Measurement Protocol and Failure Taxonomy.} For every
  physical trial in Table~\ref{tab:real_world}, steady-state per-action E2E
  latency excludes each episode's initial warmup action and aggregates across
  all valid executable actions in the four suites. To isolate policy and
  perception time from laboratory network upload jitter, Base Qwen and Lento
  (served on $8\times\text{H100}$ GPUs) are timed from cloud receipt of the
  complete observation until the action packet is ready, while GPT-6 Astra
  subtracts the measured 1.143\,s mean
  image-upload time per action while retaining its full model round-trip
  latency. Episode time measures total wall-clock duration from initial
  observation to episode termination, including planning, perception, and
  physical robot motion across both successful and failed trials. Alongside
  timing metrics, we audit standardized failure causes: (i) timeout or
  turn-budget exhaustion, (ii) grounding mislocalization or depth miss,
  (iii) grasp slip or insufficient lift, (iv) imprecise 3D placement or
  obstacle contact, and (v) premature \texttt{finish} termination.
\end{itemize}

\end{document}